\documentclass{article} 
\usepackage{iclr2027_conference,times}

\usepackage{amsmath,amsfonts,bm}

\def\eqref#1{equation~\ref{#1}}

\def\1{\bm{1}}

\DeclareMathAlphabet{\mathsfit}{\encodingdefault}{\sfdefault}{m}{sl}
\SetMathAlphabet{\mathsfit}{bold}{\encodingdefault}{\sfdefault}{bx}{n}

\usepackage{hyperref}
\usepackage{url}

\usepackage[utf8]{inputenc} 
\usepackage[T1]{fontenc}    
\usepackage{booktabs}       
\usepackage{amsfonts}       
\usepackage{nicefrac}       
\usepackage{microtype}      
\usepackage{xcolor}         

\usepackage{enumitem} 
\usepackage{amsmath}
\usepackage{multirow}
\usepackage{graphicx}
\usepackage{wrapfig}
\usepackage{booktabs, xcolor, colortbl, arydshln, tikz}
\usepackage{subcaption} 
\usepackage[most]{tcolorbox}
\definecolor{marineblue}{RGB}{3,78,162} 
\definecolor{BrickRed}{RGB}{203, 65, 84}
\usepackage{algorithm}
\usepackage{listings}
\usepackage{float}
\usepackage{tabularx}
\usepackage{amssymb}
\usepackage{fontawesome}

\usepackage{titletoc}

\usepackage{amsthm}
\theoremstyle{definition}

\usepackage[framemethod=TikZ]{mdframed}

\newmdenv[
  backgroundcolor=gray!8,
  linewidth=0pt,
  innertopmargin=6pt,
  innerbottommargin=6pt,
  innerleftmargin=10pt,
  innerrightmargin=10pt,
  skipabove=6pt,
  skipbelow=6pt,
]{mfbox}

\newmdtheoremenv[
  backgroundcolor=gray!8,
  linewidth=0pt,
  innertopmargin=6pt,
  innerbottommargin=6pt,
  innerleftmargin=5pt, innerrightmargin=5pt,
  leftmargin=-5pt, rightmargin=-5pt,
  skipabove=6pt,
  skipbelow=6pt,
]{definition}{Definition}
\newmdtheoremenv[
  backgroundcolor=gray!8,
  linewidth=0pt,
  innertopmargin=6pt, innerbottommargin=6pt,
  innerleftmargin=5pt, innerrightmargin=5pt,
  leftmargin=-5pt, rightmargin=-5pt,
  skipabove=6pt, skipbelow=6pt,
]{lemma}{Lemma}
\newmdtheoremenv[
  backgroundcolor=gray!8,
  linewidth=0pt,
  innertopmargin=6pt, innerbottommargin=6pt,
  innerleftmargin=5pt, innerrightmargin=5pt,
  leftmargin=-5pt, rightmargin=-5pt,
  skipabove=6pt, skipbelow=6pt,
]{theorem}{Theorem}
\newmdtheoremenv[
  backgroundcolor=gray!8,
  linewidth=0pt,
  innertopmargin=6pt, innerbottommargin=6pt,
  innerleftmargin=5pt, innerrightmargin=5pt,
  leftmargin=-5pt, rightmargin=-5pt,
  skipabove=6pt, skipbelow=6pt,
]{proposition}{Proposition}

\definecolor{codeblue}{rgb}{0.25,0.5,0.5}
\definecolor{codefunc}{rgb}{0.85, 0.18, 0.50}

\lstdefinelanguage{PythonFuncColor}{
  language=Python,
  keywordstyle=\color{blue}\bfseries,
  commentstyle=\color{codeblue},
  stringstyle=\color{orange},
  showstringspaces=false,
  basicstyle=\ttfamily\small,
  literate=
    {fn}{{\color{codefunc}fn}}{1}
    {sample_t_r}{{\color{codefunc}sample\_t\_r}}{1}
    {randn}{{\color{codefunc}randn}}{1}
    {randn_like}{{\color{codefunc}randn\_like}}{1}
    {stopgrad}{{\color{codefunc}stopgrad}}{1}
    {metric}{{\color{codefunc}metric}}{1}
}

\newtcolorbox{takeaway}{
  enhanced, breakable,
  colback=gray!8, colframe=gray!8,
  coltitle=black,
  boxrule=0pt, arc=2pt,
  left=5pt, right=5pt, top=3pt, bottom=3pt,
  before skip=4pt, after skip=4pt,
  fonttitle=\bfseries\sffamily,
  attach title to upper={},
  title={Takeaway:~~}, 
}

\hypersetup{
    colorlinks=true,
    citecolor=marineblue,
    linkcolor=BrickRed,
    urlcolor=marineblue
}
\definecolor{c1}{HTML}{F09B9A} 
\definecolor{c2}{HTML}{F4D8A2} 
\definecolor{c3}{HTML}{91CEEC}  
\definecolor{c4}{HTML}{BCD6AD}
\definecolor{darkgreen}{HTML}{006400}

\newcommand{\rkfirst}[1]{\cellcolor{c1!70!white}\textbf{#1}}
\newcommand{\rksecond}[1]{\cellcolor{c2!70!white}\underline{#1}}
\newcommand{\rkthird}[1]{\cellcolor{c3!70!white}#1}

\newcommand{\myparagraph}[1]{\vspace{0pt}\noindent{\bf{#1}}~~}

\title{One-Step Latent-free EEG Generation with Mean-Field Flow}

\author{%
\textbf{Yifan Wang}$^{1}$ \quad
\textbf{Yijia Ma}$^{2}$ \quad
\textbf{Yiwei Xu}$^{3}$ \quad
\textbf{Zhice Tang}$^{1,4}$ \quad
\textbf{Wen Li}$^{2}$ \quad
\textbf{Chenyu You}$^{1}$\thanks{Corresponding author: \texttt{chenyu.you@stonybrook.edu}} \\
$^{1}$ Stony Brook University \qquad
$^{2}$ UTHealth Houston \qquad
$^{3}$ UCLA \qquad
$^{4}$ UC Berkeley
}

\iclrfinalcopy 
\begin{document}

\maketitle

\begin{abstract}
EEG datasets remain limited in size and diversity, leaving substantial waveform variation across subjects, sessions, and recording conditions underrepresented in training.
Generative modeling offers a way to address this limitation, but the standard approaches for image or language generation may not transfer directly to EEG.
Latent compression may discard amplitude structure, phase relationships, and transient events. 
Standard self-attention provides no explicit prior for shared cortical sources underlying cross-electrode correlations.
Multi-step samplers require repeated inference, increasing the generation cost.
In this work, we propose \textit{Mean-Field Flow} (\textbf{MFF}), a one-step, latent-free method for raw EEG generation. 
MFF operates directly on raw EEG and uses mean-field token coupling to model channel and temporal interactions through separate shared low-dimensional fields.
We train MFF with an average-velocity objective via $\ell_1$ regression, reducing sampling to a single forward pass.
Across 14 public EEG benchmark datasets, MFF achieves the lowest average TS-FID, reducing it by 27.8\% relative to the strongest baseline. 
It also improves downstream brain-computer interface (BCI) classification accuracy by $2.80$ percentage points on average, and its generated samples more closely match real EEG in Hjorth parameters, skewness, and scalp topographies.
We hope that this study will motivate broader exploration of generative modeling for electrophysiological signals. Code is available at \href{https://github.com/Y-Research-SBU/Mean-Field-Flow}{https://github.com/Y-Research-SBU/Mean-Field-Flow}.
\end{abstract}

\section{Introduction}
Electroencephalography (EEG) modeling for brain-computer interface (BCI) and clinical tasks is constrained by the scale and diversity of labeled recordings~\citep{jiang2024large,wang2024eegpt,wang2024cbramod,yang2023biot,zhou2025csbrain}.
EEG recordings are distributed across acquisition devices, electrode montages, cohorts, sessions, experimental paradigms, and annotation schemes.
Large clinical EEG corpora emphasize abnormal activity such as epileptiform discharges and seizures under hospital-specific recording conditions~\citep{10.3389/fnins.2016.00196,shoeb2009application}, whereas motor imagery and affective datasets are typically collected under narrower but more controlled protocols~\citep{brunner2008bci,chen2023large,schalk2004bci2000,zheng2015investigating}. 
Labels are expensive to obtain, inter-subject variation is substantial, and clinically meaningful events are rare. 
The bottleneck in downstream EEG modeling is therefore not only network architecture or learning objective, but also the availability of labeled recordings that span the waveform diversity within each task.

\begin{figure*}[t] 
\centering
\includegraphics[width=0.95\linewidth]{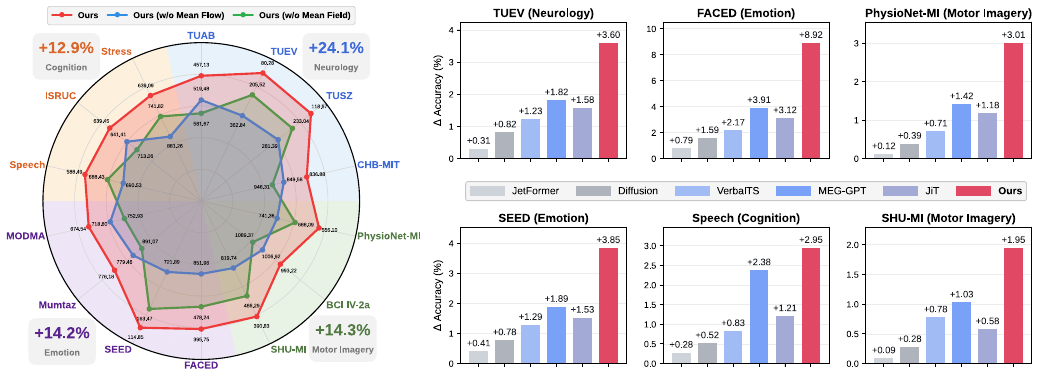}
\vspace{-3pt}
\caption{
\textbf{Mean-Field Flow enables one-step EEG generation across heterogeneous tasks.}
Left: TS-FID across 14 datasets; percentages show reductions in task-family means versus w/o Mean Field. Right: downstream classification gains from augmentation on six representative tasks.
}
\label{fig:teaser}
\vspace{-15pt}
\end{figure*}

Generative modeling offers a way to address this limitation, but the standard approaches for image or language generation may not transfer directly to EEG. 
In EEG, the waveform itself is often the signal of interest, and amplitude, phase relationships, and transient waveforms can all matter for downstream analysis. 
Latent autoencoders and tokenizers, which are standard in image and sequence generation~\citep{chang2022maskgit,rombach2021highresolution,oord2018neuraldiscreterepresentationlearning}, may discard this signal structure. 
EEG channels are not interchangeable tokens: signals at different electrodes are spatial mixtures of shared neural sources, and cross-electrode correlations are shaped in part by volume conduction~\citep{khanna2015microstates,nunez2006electric}.
Standard self-attention~\citep{vaswani2017attention} provides limited inductive bias for this structure. 
Multi-step samplers~\citep{ho2020denoising,lipman2022flow,liu2022flow} generate samples through repeated network evaluations, increasing sampling cost.
These observations suggest that EEG generation may benefit from \textit{operating directly on raw EEG waveforms, modeling cross-electrode structure explicitly, and avoiding multi-step sampling}.

In this work, we propose \textit{Mean-Field Flow} (\textbf{MFF}), a one-step, latent-free method for raw EEG generation. 
MFF is trained separately on each dataset and conditioned on its task labels.
It operates directly in raw signal space and models channel and temporal interactions through mean-field token coupling.
Channel and temporal tokens interact through separate shared low-dimensional fields, instead of pairwise self-attention. 
Standard flow matching learns instantaneous velocity, whereas MFF uses an average-velocity objective over a finite time interval~\citep{lipman2022flow,geng2025meanflowsonestepgenerative}.
This enables generation in a single forward pass from noise to an EEG sample.

We evaluate our MFF on 14 public EEG datasets spanning neurology, motor imagery, emotion, and cognition, as shown in Figure~\ref{fig:teaser}. 
MFF achieves the lowest TS-FID on all 14 datasets, with a $27.8\%$ reduction in mean TS-FID relative to the strongest external baseline.
Synthetic EEG from MFF also improves downstream BCI classification accuracy by $2.80$ percentage points on average.
Beyond TS-FID, MFF more closely matches real EEG in Hjorth parameters, per-channel skewness, and class-conditional scalp topographies. 
Its one-step sampler also reduces inference cost relative to multi-step generation. 
These results show that mean-field token coupling improves both signal fidelity and downstream utility in one-step raw EEG generation.
Our contributions are threefold:
\vspace{-1mm}

\begin{itemize}[leftmargin=1.2em,labelsep=0.4em]
    \item We propose \textit{Mean-Field Flow}, a one-step, latent-free method for raw EEG generation. 
    MFF combines separate shared fields for channel and temporal interactions with an $\ell_1$ average-velocity objective for one-step generation directly in EEG signal space.
    \vspace{-0.5mm}

    \item We evaluate MFF on 14 public EEG datasets spanning neurology, motor imagery, emotion, and cognition. Against seven baselines and two controlled variants, MFF achieves the lowest TS-FID on all 14 datasets and yields the largest average gain in downstream classification accuracy.
    \vspace{-0.5mm}

    \item 
    We assess generated EEG beyond TS-FID. Hjorth statistics, skewness, scalp maps, phase locking, and motor-imagery responses show MFF better matches real EEG signal structure.
    \vspace{-0.5mm}

\end{itemize}

\section{Related Work}
\label{sec:related}

\myparagraph{Generative Modeling.}Generative models for high-dimensional signals differ along three dimensions: whether generation occurs in raw signal space or compressed latent space, whether variables are continuous or discrete, and how many sampling steps they use. 
Early one-step models, including generative adversarial networks and non-adversarial moment-matching methods, generate raw continuous samples in a single pass~\citep{brock2018large,goodfellow2014generativeadversarialnetworks,gulrajani2017improvedtrainingwassersteingans,karras2019stylebasedgeneratorarchitecturegenerative,li2015generative}.
Diffusion and score-based models later established stable multi-step generation in raw signal space~\citep{bansal2023cold,daras2023soft,ho2020denoising,Karras2022edm,kingma2021on,nichol2021improved,song2021denoising,song2021scorebasedgenerativemodelingstochastic,lyu2019super,lyu2018super,you2018structurally,you2019ct,you2019low}. Flow matching, stochastic interpolants, and related continuous-time transport formulations extended this line with more flexible paths between source and target distributions~\citep{albergo2023stochastic,davis2024fisher,lipman2022flow,liu2022flow,ma2024sitexploringflowdiffusionbased,papamakarios2021normalizing}.

To scale these models to higher resolutions, recent work has moved generation to a compressed latent space~\citep{videoworldsimulators2024,peebles2023scalable,ramesh2022hierarchicaltextconditionalimagegeneration,rombach2021highresolution,zhang2023adding,zheng2025diffusion,you2022class,han2023medgen3d}. This reduces the dimensionality of the generative problem, but places more burden on the quality of the tokenizer or autoencoder. 
A parallel line of work discretizes the signal into tokens and models generation autoregressively or with masked decoding~\citep{chang2022maskgit,oord2018neuraldiscreterepresentationlearning}. 
These methods retain a multi-step generation process, while replacing continuous regression with discrete prediction. 
Recent work has begun to move away from these defaults. Consistency models and related one-step methods reduce sampling to one or a few steps~\citep{geng2025meanflowsonestepgenerative,liu2024instaflow,luo2023latent,song2023consistencymodels}. 
Latent-free transformers remove the tokenizer and generate directly in pixel space~\citep{li2025back}. 
For continuous multi-channel signals such as EEG, natural discretizations are unclear and strong domain-specific tokenizers are not readily available. 
We therefore focus on raw-space generation with continuous variables and one-step sampling.

\myparagraph{EEG Modeling.} 
Recent work on EEG modeling has focused mainly on representation learning rather than generation. 
EEG models pretrain large encoders on heterogeneous corpora of EEG recordings and transfer them to downstream brain--computer interface (BCI) tasks~\citep{chen2024eegformer,chen2025hear,cui2024neuro,jiang2024neurolm,jiang2024large,klein2025flexible,you2024calibrating,you2025uncovering,kostas2021bendr,wang2024eegpt,wang2024cbramod,wang2025eeg,wu2022neuro,liang2024rescuing,gao2026neurosonic,xiao2025brainomni,yang2023biot,zhou2025csbrain,sun2026learning,brown2026sensory}; related work on intracranial recordings applies the same strategy at finer spatial scales~\citep{wang2023brainbert,zhang2023brant}. 
Generative EEG modeling uses GANs~\citep{hartmann2018eeg}, VAEs, and diffusion models~\citep{fuhrmeister2025bridging,liang2021eegfusenet,puah2025eegdm,shu2024data}.
JET generates EEG using flow matching with signal-structure constraints~\citep{wang2026let}.
MFF combines mean-field token coupling with an average-velocity objective for one-step raw EEG generation, evaluating both signal fidelity and downstream utility across 14 public EEG datasets.
A separate line of work uses EEG as a condition to generate other modalities, including images~\citep{bai2023dreamdiffusion,chen2024visual,deng2025mind2matter,kavasidis2017brain2image,lan2023seeing,liu2025dynamind,liu2025mindcross,song2023decoding}, text~\citep{duan2023dewave}, and speech~\citep{lee2023towards}. 
These methods do not address the generative modeling of EEG itself.

\section{Method}
\label{sec:method}

We present Mean-Field Flow, a one-step, latent-free method for raw EEG generation, following flow matching and mean-flow extensions~\citep{geng2025meanflowsonestepgenerative,lipman2022flow,liu2022flow,lu2026one}. 
MFF uses mean-field token coupling in place of self-attention~\citep{vaswani2017attention} along the channel and temporal axes, so that all tokens interact through separate shared low-dimensional fields.
MFF is trained to predict an average velocity, defined as the displacement over a finite time interval divided by the interval length. 
This formulation reduces multi-step inference to a single forward pass.
We first review flow matching in Sec.~\ref{sec:prelim}, then introduce the mean-field approximation and the token coupling in Secs.~\ref{sec:mfa} and \ref{sec:layer}, and derive the Mean-Field Flow objective in Sec.~\ref{sec:mff}.

\subsection{Background: Flow Matching}
\label{sec:prelim}

We represent each EEG segment as a real-valued tensor $x\in\mathbb{R}^{C\times P\times S}$, where $C$ is the number of electrode channels, $P$ is the number of temporal patches, and $S$ is the number of raw samples per patch. 
Given a class label $y$, we aim to learn a transport from Gaussian noise $\epsilon\sim\mathcal{N}(0,I)$ to the conditional data distribution $p_{\mathrm{data}}(x\mid y)$. 
Following standard flow matching with a linear interpolant~\citep{lipman2022flow,liu2022flow}, we define: 
\begin{equation}
    z_t=(1-t)\,x+t\,\epsilon,\qquad t\in[0,1],
    \label{eq:interpolant}
\end{equation}
so that $z_0=x$ and $z_1=\epsilon$. The corresponding conditional velocity is:
\begin{equation}
    v_t:=\frac{d z_t}{d t}=\epsilon-x.
    \label{eq:fm-velocity}
\end{equation}
For this interpolant, the conditional velocity is constant along the path. 
A flow-matching network $v_\theta(z_t,t,y)$ is trained by minimizing the conditional regression loss:
\begin{equation}
\mathcal{L}_{\mathrm{FM}}(\theta)=\mathbb{E}_{x,y,\epsilon,t}\,\|v_\theta(z_t,t,y)-v_t\|_2^2.
\label{eq:fm-loss}
\end{equation}
As in standard flow matching, minimizing this loss is equivalent to fitting the marginal velocity field induced by the path~\citep{lipman2022flow}. 
At inference time, samples are generated by integrating the learned velocity field from $t=1$ to $t=0$, which requires multiple sampling steps. 
MFF keeps the interpolant in Eq.~\ref{eq:interpolant}. 
The change is in the prediction target. 
Instead of the instantaneous velocity, MFF models the average velocity over a finite time interval, which is derived in Sec.~\ref{sec:mff}.

\subsection{Mean-Field Approximation}
\label{sec:mfa}
EEG channels are coupled rather than independent. At a fixed time, scalp electrodes record spatial mixtures of shared neural sources through volume conduction~\citep{nunez2006electric}. 
EEG also exhibits recurring large-scale states, as studied in neural-mass models and microstate analysis~\citep{breakspear2017dynamic,friston2003dynamic,jansen1995electroencephalogram,kaplan2005nonstationary,khanna2015microstates,wilson1972excitatory}. 
The channel vector can therefore be viewed as a readout of a smaller set of latent population states. 
This motivates a token interaction that is mediated by a shared field rather than by dense pairwise interactions.
Here we formalize this intuition with a classical mean-field approximation. 
Consider $M$ interacting scalar units $\sigma_1,\dots,\sigma_M$ with Hamiltonian:
\begin{equation}
    H(\sigma) = -\frac{1}{2} \sum_{i \neq j} J_{ij}\, \sigma_i \sigma_j \,-\, \sum_{i=1}^{M} h_i\, \sigma_i, \qquad J_{ij} = J_{ji}, \quad J_{ii} = 0,
    \label{eq:hamiltonian}
\end{equation}
where $J_{ij}$ is the pairwise coupling and $h_i$ is an external field on unit $i$. Direct evaluation of $H$ requires all $\binom{M}{2}$ pairwise interactions.

\begin{definition}[Mean-field]
\label{def:mf}
Let $m_j = \mathbb{E}[\sigma_j]$ denote the mean of unit $j$. The mean field at $i$ is
\begin{equation}
    \eta_i(m) \;:=\; h_i \,+\, \sum_{j \neq i} J_{ij}\, m_j.
    \label{eq:mf-field}
\end{equation}
\end{definition}

We decouple Eq.~\ref{eq:hamiltonian} using the first-order mean-field approximation~\citep{parisi1988statistical},
\begin{equation}
    \sigma_i \sigma_j \;\approx\; \sigma_i m_j + m_i \sigma_j - m_i m_j.
    \label{eq:mf-replacement}
\end{equation}
Substituting Eq.~\ref{eq:mf-replacement} into Eq.~\ref{eq:hamiltonian} gives the following decoupled form.
\begin{lemma}[Mean-field factorization]
\label{lem:mf}
Under the substitution Eq.~\ref{eq:mf-replacement}, the Hamiltonian becomes
\begin{equation}
    H_{\mathrm{MF}}(\sigma; m) = -\sum_{i=1}^{M} \eta_i(m)\, \sigma_i \,+\, \frac{1}{2} \sum_{i \neq j} J_{ij}\, m_i\, m_j.
    \label{eq:mf-decouple}
\end{equation}
\end{lemma}
The first term in Eq.~\ref{eq:mf-decouple} is linear in each $\sigma_i$ and decoupled across units. The second term is constant with respect to $\sigma$. The Gibbs partition function therefore factorizes as:
\begin{equation}
    Z_{\mathrm{MF}}(m) = \exp\!\left(-\frac{\beta}{2} \sum_{i \neq j} J_{ij}\, m_i\, m_j\right) \cdot \prod_{i=1}^{M} Z_i(m), \quad
    Z_i(m) = \int \exp\!\left(\beta\, \eta_i(m)\, \sigma_i\right) d\mu(\sigma_i),
\label{eq:mf-factorization}
\end{equation}
where $\beta>0$ is the inverse temperature and $\mu$ is the single-unit base measure. The pairwise system is thus reduced to $M$ single-unit responses coupled only through the shared field $\eta(m)$. 
This factorization motivates shared-field architectures that combine global cross-token information with token-specific local responses:
\begingroup
\begin{proposition}[Mean-field decoupling]
\label{thm:mf}
Let $f: \mathbb{R}^{N \times D} \to \mathbb{R}^{N \times D}$ be a token-mixing layer given by
\begin{equation}
    f(\mathbf{X})_n \;=\; g\!\left(\mathbf{X}_n,\; c(\mathbf{X})\right), \qquad n = 1, \dots, N,
    \label{eq:thm-form}
\end{equation}
where $c:\mathbb{R}^{N \times D}\to\mathbb{R}^{D_{\mathrm{c}}}$ is permutation-invariant over the token dimension, and  $g:\mathbb{R}^{D}\times\mathbb{R}^{D_{\mathrm{c}}}\to\mathbb{R}^{D}$ is shared across tokens. Then, conditioned on the shared field $c(\mathbf{X})$, the layer is token-wise decoupled: each output $f(\mathbf{X})_n$ depends on other tokens only through $c(\mathbf{X})$. 
\end{proposition}
\endgroup
Proposition~\ref{thm:mf} shows that once the shared field $c(\mathbf{X})$ is computed, each token is updated independently by the same function $g$.
The shared field $c(\mathbf{X})$ summarizes cross-token information, and $g$ combines this summary with each token's local features.
The implementation in Sec.~\ref{sec:layer} scales linearly with token count for fixed feature and field dimensions.

\subsection{Mean-Field Token Coupling}
\label{sec:layer}
We now instantiate the mean-field form of Proposition~\ref{thm:mf} as a token-mixing layer, termed \textit{mean-field token coupling}. 
Eqs.~\ref{eq:mfa-proj}--\ref{eq:mfa-coupling} use the aggregation--redistribution operator of CoTAR~\citep{yu2026decentralized}. MFF embeds it in a conditional dual-axis architecture with patch-specific spatial fields, channel-specific temporal fields, and dense velocity decoding.
Consider the tokens along one axis of the EEG tensor, collected as $\mathbf{X}\in\mathbb{R}^{N\times D}$. After layer normalization~\citep{ba2016layer} and affine modulation by time and class embeddings, each token is projected to a $D_{\mathrm{c}}$-dimensional field coordinate:
\begin{equation}
    \mathbf{Z}_n \;=\; W_2\, \phi(W_1 \widetilde{\mathbf{X}}_n), \qquad n = 1, \dots, N,
    \label{eq:mfa-proj}
\end{equation}
where $\phi$ is the GELU activation~\citep{hendrycks2016gaussian}. The shared field is obtained by aggregating these coordinates across tokens. For each field dimension $k$, we define:
\begin{equation}
    \pi_{n,k} = \frac{\exp{(\mathbf{Z}_{n,k})}}{\sum_{n'=1}^{N}\exp{(\mathbf{Z}_{n',k})}},\quad \mathbf{c}_k \;=\; \sum_{n=1}^{N} \pi_{n,k}\, \mathbf{Z}_{n,k}, \qquad k = 1, \dots, D_{\mathrm{c}},
    \label{eq:mfa-field}
\end{equation}
which gives a field vector $\mathbf{c}\in\mathbb{R}^{D_{\mathrm{c}}}$ with each coordinate being a softmax-weighted summary across tokens. This aggregation is permutation-invariant in the token index. Each token is then updated using its own feature together with the shared field:
\begin{equation}
    \mathbf{Y}_n \;=\; W_4\, \phi\!\left(W_3 [\widetilde{\mathbf{X}}_n, \mathbf{c}]\right), \qquad n = 1, \dots, N,
    \label{eq:mfa-coupling}
\end{equation}
where $[\cdot,\cdot]$ denotes feature-wise concatenation. This layer has the form in Proposition~\ref{thm:mf}: once $\mathbf{c}$ is computed, each output $\mathbf{Y}_n$ depends on other tokens only through the shared field. 
We apply the same construction along both axes of the EEG tensor, following dual-axis designs for multivariate time-series modeling~\citep{liu2023itransformer,yu2026decentralized}. 
Along channels, the $C$ montage-ordered electrodes with 1-D channel embeddings are tokens within each patch; along time, the $P$ position-embedded patches are tokens within each channel.
\begin{wrapfigure}{r}{0.45\linewidth}
\vspace{-18pt}
\centering
\begin{minipage}{\linewidth}
\begin{algorithm}[H]
\caption{MFF training.}
\label{alg:mff_train}
\begin{lstlisting}
# fn(z, t, y): MFF network
# x: training batch; y: class label

t, r = sample_t_r()
e = randn_like(x)

z = (1 - t) * x + t * e
v = e - x

u_t = fn(z, t, y)
u_r = fn(z, r, y) if t > r else u_t

u_tgt = v - stopgrad(u_t - u_r)
loss = mean_abs(u_t - u_tgt)
\end{lstlisting}
\end{algorithm}
\vspace{-16pt}
\begin{algorithm}[H]
\caption{MFF one-step sampling.}
\label{alg:mff_sample}
\begin{lstlisting}
e = randn(x_shape)
x = e - fn(e, t=1, y)
\end{lstlisting}
\end{algorithm}
\end{minipage}
\vspace{-30pt}
\end{wrapfigure}
The two branches share the same form but use different parameters, and their outputs are summed before the prediction head.
Appendix~\ref{app:conditional_coupling_revision} gives the complete conditional block equations and the architectural comparison with CoTAR.

\subsection{Mean-Field Flow Objective}\label{sec:mff}

\myparagraph{Average velocity.}
Following mean-flow models and their raw-space extensions~\citep{geng2025meanflowsonestepgenerative,geng2025improved,lu2026one}, we replace the instantaneous velocity target in Eq.~\ref{eq:fm-loss} with an average-velocity target. 
For $0 \le r < t \le 1$, we define the average velocity from $t$ to $r$ as:
\begin{equation}
    \bar u^\star(z_t, t, r) \;:=\; \frac{1}{t-r}\int_r^t v(z_s, s)\, ds,
    \label{eq:meanvel-def}
\end{equation}
which gives:
\begin{equation}
    z_r \;=\; z_t - (t-r)\,\bar u^\star(z_t, t, r).
\end{equation}
At $(t,r)=(1,0)$, this yields one-step sampling from Gaussian noise to raw EEG:
\begin{equation}
    z_0 \;=\; \epsilon - \hat u_\theta(\epsilon, 1, y).
    \label{eq:one-step}
\end{equation}

\myparagraph{Material Identity.}
Differentiating Eq.~\ref{eq:meanvel-def} with respect to $t$, while keeping $r$ fixed, gives:
\begin{equation}
    v(z_t, t) \;=\; \bar u^\star(z_t, t, r) \,+\, (t-r)\, D_t\,\bar u^\star(z_t, t, r),
    \label{eq:material-identity}
\end{equation}
where $D_t := \partial_t + v(z_t,t)^{\!\top}\nabla_z$ is the material derivative along the path.
This identity relates the instantaneous velocity to the average velocity and its derivative along the flow.

\textbf{Training objective.} We train $\hat u_\theta(z,t,y)$ to predict the full-interval displacement used at deployment. Equation~\ref{eq:material-identity} motivates a fixed-state bootstrap: for a sampled $(t,r)$, let $u_t=\hat u_\theta(z_t,t,y)$ and $u_r=\hat u_\theta(z_t,r,y)$. Using the guided instantaneous-velocity target $v_g$ from Appendix~\ref{app:cfg}, we form
\begin{equation}
\begin{aligned}
u_{\mathrm{tgt}}=v_g-\operatorname{sg}[u_t-u_r].
\end{aligned}
\label{eq:u-tgt}
\end{equation}
Here $\operatorname{sg}$ denotes stop-gradient, and $r$ specifies the second query at the same state $z_t$. For per-example mean absolute errors $\ell_u=\operatorname{mean}|u_t-u_{\mathrm{tgt}}|$ and $\ell_v=\operatorname{mean}|\hat v_\theta(z_t,t,y)-v_g|$, the dual-head objective is
\begin{equation}
\begin{aligned}
\mathcal L_{\mathrm{MFF}}(\theta)=\mathbb E_{\xi}\!\left[\frac{\ell_u}{\operatorname{sg}[\ell_u+10^{-2}]}+\frac{\ell_v}{\operatorname{sg}[\ell_v+10^{-2}]}\right].
\end{aligned}
\label{eq:mff-loss}
\end{equation}
Here $\xi$ collects the data, noise, time-pair, label-dropout and guidance draws. The stop-gradient weights are applied separately to each example and head. Deployment evaluates Eq.~\ref{eq:one-step} at $(t,r)=(1,0)$. Appendix~\ref{app:endpoint_revision} relates the predicted displacement to an integrated auxiliary-velocity trajectory and compares against original MeanFlow with both endpoint inputs.

\myparagraph{Loss metric and sampling.}
We use $\ell_1$ rather than $\ell_2$. 
EEG amplitudes are often heavy-tailed, with sparse large excursions over a lower-amplitude background~\citep{buzsaki2014log,roberts2000extreme}. 
Compared with squared $\ell_2$, the $\ell_1$ loss is less dominated by large residuals.
Appendix~\ref{app:loss} explains the coordinatewise gradients of exact $\ell_1$ and Huber under adaptive weighting and reports matched loss comparisons across three datasets.
Half of the training examples use $r=t$, where the bootstrap correction vanishes and both heads are supervised by $v_g$; the remaining examples use $r<t$. Algorithms~\ref{alg:mff_train} and~\ref{alg:mff_sample} illustrate the core bootstrap with $v_t=\epsilon-x$ and one-step sampling, respectively; \texttt{fn} denotes the $\hat u_\theta$ predictor. Details of the time-pair sampler, the dual-head training scheme, and the sampled-guidance variant are deferred to Appendix~\ref{app:impl}. The resulting formulation keeps the flow-matching interpolant while requiring only one network evaluation at inference.

\section{Experiments}
\label{sec:exp}

We evaluate our MFF on 14 public EEG datasets spanning neurology, motor imagery, emotion, and cognition. 
We describe the benchmark, baselines, and evaluation protocol (Sec.~\ref{sec:setup}).
\begin{wraptable}{r}{0.36\linewidth}
\centering
\vspace{-5pt}
\setlength{\tabcolsep}{3pt}
\renewcommand{\arraystretch}{1.0}
\scriptsize
\resizebox{\linewidth}{!}{%
\begin{tabular}{@{}l c c r c@{}}
\toprule
\textbf{Dataset} & $C$ & $L$\,(s) & $N$ & $K$ \\
\midrule
TUAB~\citep{10.3389/fnins.2016.00196}       & 16  & 10 & 409\,K & 2 \\
TUEV~\citep{10.3389/fnins.2016.00196}       & 16  & 5  & 112\,K & 6 \\
TUSZ~\citep{10.3389/fnins.2016.00196}       & 16  & 5  & 92\,K  & 2 \\
CHB-MIT~\citep{shoeb2009application}       & 16  & 10 & 127\,K & 2 \\
\midrule
PhysioNet-MI~\citep{schalk2004bci2000}      & 64  & 4  & 9.8\,K & 4 \\
BCIC-IV-2a~\citep{brunner2008bci}          & 22  & 4  & 2.5\,K & 4 \\
SHU-MI~\citep{ma2022large}                 & 32  & 4  & 12\,K  & 2 \\
\midrule
FACED~\citep{chen2023large}                & 32  & 10 & 10\,K  & 9 \\
SEED~\citep{zheng2015investigating}        & 62  & 1  & 153\,K & 3 \\
Mumtaz~\citep{Mumtaz2016}                  & 19  & 5  & 7.1\,K & 2 \\
MODMA~\citep{cai2022multi}                 & 128 & 5  & 4.0\,K & 2 \\
\midrule
Speech~\citep{jeong20222020}               & 64  & 3  & 5.3\,K & 5 \\
ISRUC~\citep{khalighi2016isruc}            & 6   & 30 & 78\,K  & 5 \\
Stress~\citep{zyma2019electroencephalograms} & 20 & 5 & 1.7\,K & 2 \\
\bottomrule
\end{tabular}%
}
\caption{Summary of benchmarks. $C$: channels, $L$: segment length, $N$: sample size, $K$: classes.}
\label{tab:datasets}
\vspace{-35pt}
\end{wraptable}
We then report distributional fidelity via TS-FID (Sec.~\ref{sec:fid}), downstream classification gains from augmentation with synthetic EEG (Sec.~\ref{sec:downstream}), and EEG-specific statistics and scalp topographies (Sec.~\ref{sec:stat}).
Finally, we ablate the mean-field token coupling and the mean-flow objective (Sec.~\ref{sec:ablation}).

\subsection{Experimental Setup}
\label{sec:setup}
\myparagraph{Benchmarks.}We evaluate on 14 public EEG datasets across four task domains: neurology (4), 
motor imagery (3), emotion (4), and cognition (3).
As shown in Table~\ref{tab:datasets}, the datasets vary widely in channel, length, sample size, and number of classes.

\myparagraph{Baselines.}
We compare MFF against seven baselines: GAN and autoregressive models~\citep{hartmann2018eeg,tschannen2024jetformer}, diffusion-based models~\citep{gu2025verbalts,ho2020denoising}, autoregressive models developed for MEG~\citep{csaky2024gpt2meg,huang2025meg}, and a latent-free pixel-space model~\citep{li2025back}. All baselines are adapted to class-conditional EEG generation, retrained on the official train split, and evaluated with the same preprocessing and generated-sample budget for each dataset. We also include two controlled variants, Ours (w/o Mean Flow) and Ours (w/o Mean Field), to isolate the contributions of \textit{average-velocity objective} and \textit{mean-field token coupling}. 
See Appendix~\ref{app:preprocessing_capacity} for more details.

\myparagraph{Evaluation.}We evaluate generated EEG quality in three ways. 
We report TS-FID for distributional fidelity by measuring how close the synthetic distribution is to real EEG. 
To validate whether the synthetic data improves downstream classification, we augment CBraMod~\citep{wang2024cbramod}'s training set with synthetic samples and report the balanced accuracy change $\Delta\mathrm{Acc}$.
We also compare EEG-specific statistics and scalp topographies against real recordings. 
Metric definitions are in Appendix~\ref{app:metrics}.

\subsection{Distributional Fidelity}
\label{sec:fid}
We first validate the generation performance of MFF with TS-FID against seven baselines on all benchmarks, as illustrated in Table~\ref{tab:fid_main}. 
Across all 14 datasets, MFF achieves the lowest TS-FID, reducing the average TS-FID from $717.97$ with MEG-GPT~\citep{huang2025meg}, the strongest external baseline, to $518.60$, a $27.8\%$ relative reduction.
Appendix~\ref{app:evaluation_revision} reports real--real TS-FID references, variability across generator trainings, and nearest-neighbor analyses.

The pattern of the table suggests that the gain grows when the dataset requires more than broad spectral matching. 
On several coarse binary or low-variability settings, baselines remain closer, suggesting that broad spectral statistics already explain a substantial part of the distribution.
On settings whose labels reflect nonstationary events or global brain states, such as epileptiform discharges, motor imagery, and emotion regulation, the gap widens substantially. 
The hard cases are those where the generator needs to preserve sparse high-amplitude excursions, class-dependent spatial organization, and temporal dynamics with one network evaluation. Whether this feature-space fidelity corresponds to signal-level fidelity is the question we take up in Sec.~\ref{sec:stat}. 
Appendix~\ref{app:preprocessing_sensitivity} further compares
generators under matched filtering and rereferencing pipelines
on TUEV, ISRUC, and MODMA.

\begin{takeaway}
MFF achieves the lowest TS-FID on all 14 datasets, reducing average TS-FID by $27.8\%$ over the strongest external baseline while sampling in one step.
\end{takeaway}

\begin{table*}[t]
\centering
\setlength{\tabcolsep}{4pt}
\renewcommand{\arraystretch}{1.2}
\resizebox{.99\textwidth}{!}{%
\begin{tabular}{l l cc cc cc cccc}
\toprule
\multirow{2}{*}{\textbf{Task}} & \multirow{2}{*}{\textbf{Dataset}}
 & \multicolumn{2}{c}{\textit{GAN \& AR}}
 & \multicolumn{2}{c}{\textit{Diffusion}}
 & \multicolumn{2}{c}{\textit{MEG Transfer}}
 & \multicolumn{4}{c}{\textit{Flow Matching}} \\
\cmidrule(lr){3-4}\cmidrule(lr){5-6}\cmidrule(lr){7-8}\cmidrule(lr){9-12}
 & & EEG-GAN & JetFormer & Diffusion & VerbalTS & MEG-GPT & GPT2MEG & JiT & Ours (w/o Mean Flow) & Ours (w/o Mean Field) & \textbf{Ours} \\
\midrule
\multirow{4}{*}{\textit{Neurology}}
 & TUAB         & 670.82  & 658.74  & 647.19  & 544.36  & 538.41            & \rksecond{513.26} & 562.91  & \rkthird{519.48}  & 581.67            & \rkfirst{457.13} \\
 & TUEV         & 486.73  & 477.81  & 454.12  & 425.06  & 386.34            & \rkthird{346.09}  & 399.71  & 362.84            & \rksecond{205.52} & \rkfirst{80.28}  \\
 & TUSZ         & 376.14  & 366.93  & 339.72  & 297.08  & 294.51            & 301.17            & 304.86  & \rkthird{281.39}  & \rksecond{233.04} & \rkfirst{118.67} \\
 & CHB-MIT      & 1007.18 & 993.42  & 966.87  & 903.71  & \rksecond{846.19} & 889.72            & 921.04  & \rkthird{849.58}  & 946.31            & \rkfirst{836.88} \\
\midrule
\multirow{3}{*}{\textit{Motor Imagery}}
 & PhysioNet-MI & 954.83  & 946.72  & 906.24  & 921.58  & 768.91            & 756.43            & 798.67  & \rkthird{741.36}  & \rksecond{688.09} & \rkfirst{555.10} \\
 & BCI IV-2a    & 1127.05 & 1074.87 & 1101.74 & 1086.49 & \rkthird{1023.81} & 1041.29           & 1058.64 & \rksecond{1006.92}& 1089.37           & \rkfirst{993.22} \\
 & SHU-MI       & 1051.27 & 1038.45 & 1006.91 & 854.32  & 841.56            & \rkthird{809.48}  & 882.13  & 819.74            & \rksecond{486.29} & \rkfirst{390.83} \\
\midrule
\multirow{4}{*}{\textit{Emotion}}
 & FACED        & 1083.42 & 1081.16 & 1037.63 & 1026.03 & 894.71            & 866.25            & 917.48  & \rkthird{851.96}  & \rksecond{478.24} & \rkfirst{395.75} \\
 & SEED         & 931.28  & 913.56  & 881.36  & 856.14  & 754.03            & 746.89            & 776.23  & \rkthird{721.89}  & \rksecond{163.47} & \rkfirst{114.85} \\
 & Mumtaz       & 996.38  & 989.17  & 944.61  & 818.73  & \rkthird{802.39}  & 806.18            & 841.94  & \rksecond{779.46} & 891.07            & \rkfirst{776.18} \\
 & MODMA        & 924.73  & 916.94  & 879.52  & 871.63  & \rksecond{686.08} & \rkthird{714.87}  & 774.17  & 718.80            & 752.93            & \rkfirst{674.54} \\
\midrule
\multirow{3}{*}{\textit{Cognition}}
 & Speech       & 890.52  & 878.83  & 845.29  & 771.43  & \rksecond{683.47} & 696.31            & 745.09  & 690.53            & \rkthird{688.43}  & \rkfirst{588.49} \\
 & ISRUC        & 846.14  & 824.79  & 791.06  & 669.28  & 671.82            & \rkthird{656.47}  & 694.37  & \rksecond{641.41} & 713.06            & \rkfirst{639.45} \\
 & Stress       & 1131.26 & 1114.08 & 1074.92 & 1082.37 & \rkthird{859.31}  & 912.41            & 944.63  & 881.26            & \rksecond{741.82} & \rkfirst{639.09} \\
\midrule
\multicolumn{2}{l}{\textbf{Avg.\ TS-FID}}
              & 891.27 & 876.82 & 848.37 & 794.87 & 717.97 & 718.34 & 758.71 & \rkthird{704.76} & \rksecond{618.52} & \rkfirst{518.60} \\
\bottomrule
\end{tabular}%
}
\caption{
\textbf{Distributional fidelity across 14 EEG datasets.}
We report TS-FID ($\downarrow$) between generated and real EEG feature distributions. Methods are grouped by generative family; the final three columns are controlled variants of MFF. Lower is better. 
\colorbox{c1!70!white}{\textbf{Best}},
\colorbox{c2!70!white}{\underline{second}}, and
\colorbox{c3!70!white}{third} are highlighted.
}
\label{tab:fid_main}
\vspace{-15pt}
\end{table*}

\subsection{Synthetic EEG for Downstream Classification}
\label{sec:downstream}

We next ask whether this gain in TS-FID translates into downstream classification performance.
We adopt CBraMod~\citep{wang2024cbramod} as the BCI classifier backbone and fine-tune it under two conditions on each dataset: on the real training set, and on the real training set augmented with $20\%$ synthetic samples drawn from each generative model, then evaluate both on the official held-out real test set and report $\Delta\mathrm{Acc}$ with five seeds. 
Table~\ref{tab:downstream} reports representative downstream augmentation results, while the full 14-dataset comparison is provided in Appendix~\ref{app:downstream_full}.
MFF achieves the largest mean accuracy gain on all 14 datasets.
Its average improvement over real-only training is $2.80$ percentage points, exceeding the strongest external augmentation baseline, GPT2MEG~\citep{csaky2024gpt2meg}, by $1.18$ percentage points.
Equal-size controls with a fixed downstream update budget further show that MFF's gains are not explained by nominal data quantity alone and depend on correctly paired labels, as shown in Appendix~\ref{app:augmentation_controls}.

MFF's gain varies systematically with the structure of each dataset (Table~\ref{tab:datasets}). 
The largest gain appears on FACED ($+8.92\%$), whose 10\,K samples span 9 emotion classes: classification accuracy increases from $54.62\%$ to $63.54\%$. Compared with GPT2MEG's $+4.48$-point improvement, MFF provides greater augmentation benefits; permuting generated labels instead decreases accuracy by $2.21$ points, demonstrating the importance of class-consistent generated signals under a fixed training budget.
The neurology corpora (TUAB $+2.38\%$, TUEV $+3.60\%$, TUSZ $+2.42\%$) gain less because large real training sets reduce the marginal value of augmentation; here MFF's advantage comes from preserving sparse high-amplitude transients like epileptiform discharges that the labels depend on. 
The smallest gain appears on CHB-MIT ($+0.85\%$), where proportional augmentation does little to correct severe class imbalance and patient-specific seizure morphology.
Appendix~\ref{app:utility_revision} reports data-scaling, real-data substitution, target-subject calibration, data-quality, and transfer experiments, including evaluation with a classical decoder.

\begin{takeaway}
MFF gains 2.80 percentage points on average across 14 datasets; matched-budget controls show gains depend on correctly paired labels.
\end{takeaway}

\subsection{Statistical Analysis}
\label{sec:stat}

In this section, we next examine the statistical structure of the generated EEG.
We probe three statistics that capture temporal dynamics through Hjorth parameters, per-channel amplitude shape (skewness), and cross-channel spatial organization (scalp topographies).
Appendix~\ref{app:physiology_revision} adds task-specific physiological contrasts, fidelity--utility associations, and sample-level class-consistency analysis.

\begin{table*}[t]
\centering
\setlength{\tabcolsep}{6pt}
\renewcommand{\arraystretch}{1.25}
\resizebox{\textwidth}{!}{%
\begin{tabular}{l l cc cc cc cccc}
\toprule
\multirow{2}{*}{\textbf{Task}} & \multirow{2}{*}{\textbf{Dataset}}
 & \multicolumn{2}{c}{\textit{GAN \& AR}}
 & \multicolumn{2}{c}{\textit{Diffusion}}
 & \multicolumn{2}{c}{\textit{MEG Transfer}}
 & \multicolumn{4}{c}{\textit{Flow Matching}} \\
\cmidrule(lr){3-4}\cmidrule(lr){5-6}\cmidrule(lr){7-8}\cmidrule(lr){9-12}
 & & EEG-GAN & JetFormer & Diffusion & VerbalTS & MEG-GPT & GPT2MEG & JiT & Ours (w/o Mean Flow) & Ours (w/o Mean Field) & \textbf{Ours} \\
\midrule
\textit{Neurology}
 & TUAB
 & $-$0.28\scriptsize$\pm$0.43
 & $-$0.08\scriptsize$\pm$0.47
 & +0.21\scriptsize$\pm$0.39
 & +0.61\scriptsize$\pm$0.38
 & +1.04\scriptsize$\pm$0.41
 & \rkthird{+1.52\scriptsize$\pm$0.36}
 & +0.82\scriptsize$\pm$0.40
 & \rksecond{+1.73\scriptsize$\pm$0.37}
 & +1.38\scriptsize$\pm$0.35
 & \rkfirst{+2.38\scriptsize$\pm$0.36} \\

\textit{Motor Imagery}
 & BCI IV-2a
 & $-$0.73\scriptsize$\pm$0.71
 & $-$0.02\scriptsize$\pm$0.66
 & $-$0.18\scriptsize$\pm$0.63
 & +0.12\scriptsize$\pm$0.59
 & \rkthird{+0.93\scriptsize$\pm$0.54}
 & +0.61\scriptsize$\pm$0.57
 & +0.42\scriptsize$\pm$0.53
 & \rksecond{+1.12\scriptsize$\pm$0.49}
 & +0.38\scriptsize$\pm$0.56
 & \rkfirst{+1.55\scriptsize$\pm$0.52} \\

\textit{Emotion}
 & FACED
 & +0.41\scriptsize$\pm$1.03
 & +0.79\scriptsize$\pm$0.97
 & +1.59\scriptsize$\pm$0.94
 & +2.17\scriptsize$\pm$0.88
 & +3.91\scriptsize$\pm$0.86
 & +4.48\scriptsize$\pm$0.91
 & +3.12\scriptsize$\pm$0.84
 & \rkthird{+5.62\scriptsize$\pm$0.79}
 & \rksecond{+6.83\scriptsize$\pm$0.86}
 & \rkfirst{+8.92\scriptsize$\pm$0.83} \\

\textit{Cognition}
 & ISRUC
 & $-$0.13\scriptsize$\pm$0.63
 & +0.07\scriptsize$\pm$0.56
 & +0.31\scriptsize$\pm$0.54
 & +1.01\scriptsize$\pm$0.51
 & \rkthird{+1.57\scriptsize$\pm$0.52}
 & +1.34\scriptsize$\pm$0.49
 & +0.82\scriptsize$\pm$0.48
 & \rksecond{+1.71\scriptsize$\pm$0.46}
 & +1.18\scriptsize$\pm$0.45
 & \rkfirst{+2.28\scriptsize$\pm$0.48} \\
\bottomrule
\end{tabular}%
}
\caption{\textbf{Downstream utility via $\Delta$Acc (\%, $\uparrow$) on representative tasks.} We augment real training data with additional $20\%$ synthetic samples. Values report mean $\pm$ standard deviation across 5 random seeds, in percentage points.
\colorbox{c1!70!white}{\textbf{Best}},
\colorbox{c2!70!white}{\underline{second}} and
\colorbox{c3!70!white}{third} are highlighted.}
\label{tab:downstream}
\vspace{-15pt}
\end{table*}

\myparagraph{MFF best matches real EEG temporal dynamics across task families.}Table~\ref{tab:hjorth_main} reports the Wasserstein-1 distance between generated and real EEG on the three Hjorth parameters~\citep{HJORTH1970306}: activity, mobility, and complexity. We compute these statistics channel-wise on bandpass-filtered waveforms after independently normalizing real and generated trials by their median channel-wise temporal standard deviation. The empirical distributions are compared between real and generated EEG; Appendix~\ref{app:metrics} gives details.
\begin{wrapfigure}{r}{0.35\textwidth}
  \centering
  \vspace{-5pt}
  \includegraphics[width=\linewidth]{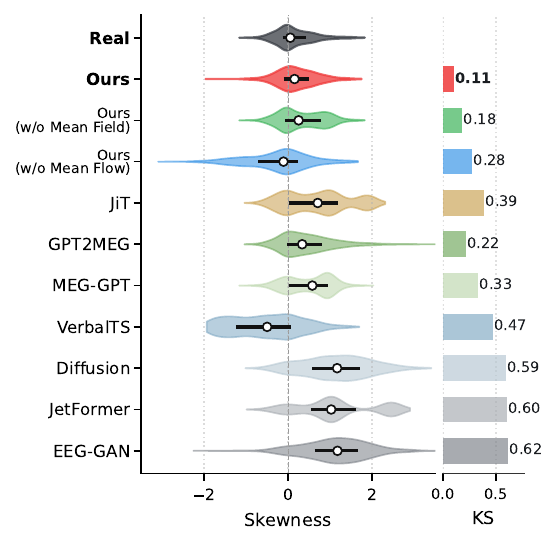}
  \vspace{-20pt}
  \caption{\textbf{Per-channel skewness on TUEV.} Left: skewness distributions. Right: KS distance.}
\label{fig:skewness_TUEV}
  \vspace{-15pt}
\end{wrapfigure}
We evaluate on one dataset per task family (TUEV, BCI~IV-2a, Mumtaz, Stress). 
MFF obtains the lowest distance in all reported comparisons. 
The margin is largest on TUEV, where the complexity distance drops to $0.806$ versus $3.390$ for the strongest baseline; this is the dataset whose signal is dominated by sparse epileptiform transients, and reproducing their bandwidth structure is where other methods remain substantially farther from real EEG. Full results across all 14 datasets are in Appendix~\ref{app:hjorth_full}.

\myparagraph{MFF better matches the per-channel skewness of real EEG.}
Real EEG amplitudes are heavy-tailed, while their per-channel skewness remains concentrated near zero after preprocessing.
Figure~\ref{fig:skewness_TUEV} compares the per-channel skewness distributions of real and generated TUEV samples; the right panel reports the Kolmogorov--Smirnov distance~\citep{massey1951kolmogorov} to real. MFF reaches KS $= 0.11$, $2{\times}$ closer to real than the strongest baseline (GPT2MEG, $0.22$) and substantially closer than the weakest baselines (EEG-GAN, $0.62$). 
The violins reveal two distinct failure modes among the baselines: some shift the tails positive (Diffusion, JetFormer, EEG-GAN), while others compress them toward a narrower range (VerbalTS, MEG-GPT); MFF comes closest to recovering the full real distribution. 

\begin{wrapfigure}{r}{0.45\textwidth}
  \centering
\includegraphics[width=0.45\textwidth]{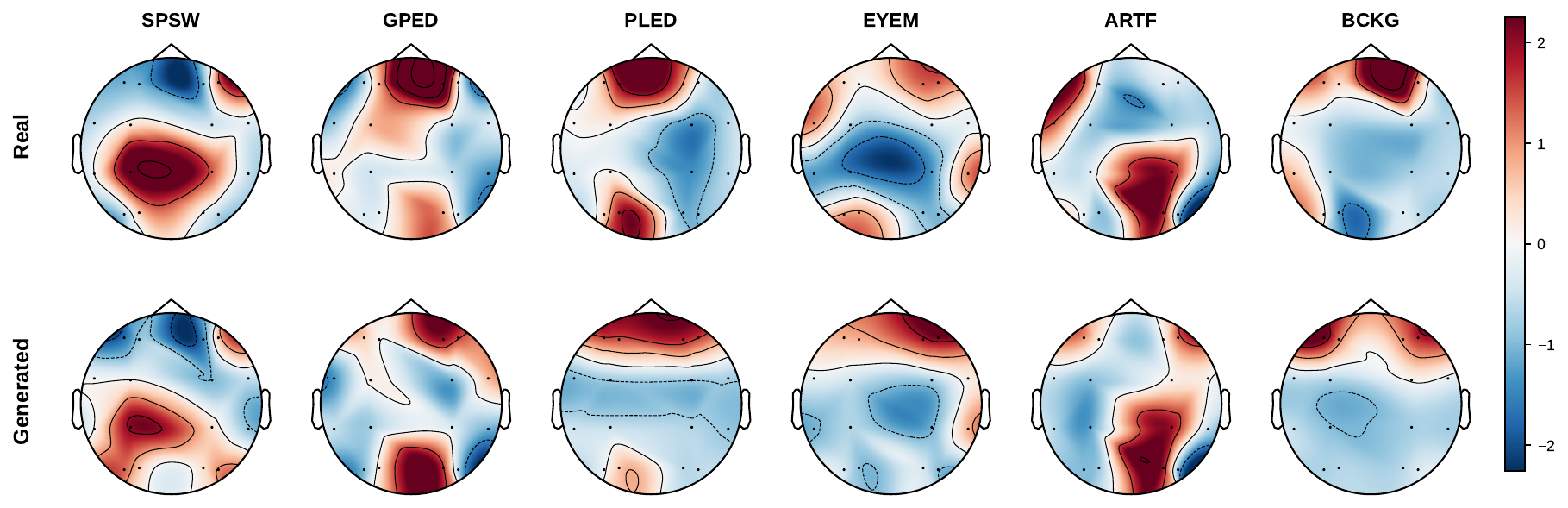}
  \caption{\textbf{Class-conditional scalp topography on TUEV.} Real (top) and MFF-generated (bottom) class-averaged topographies for the TUEV events.}
  \label{fig:topo_TUEV}
  \vspace{-10pt}
\end{wrapfigure}
\myparagraph{MFF reproduces class-conditional scalp topography.}EEG carries diagnostic information not only in per-channel statistics but also in the spatial patterns across channels.
Figure~\ref{fig:topo_TUEV} shows class-averaged topographies for the six TUEV event classes, comparing real (top row) and generated (bottom row). 
At the class-average level, the generated samples reproduce coarse class-distinguishing spatial patterns without explicit 2-D electrode coordinates: the central focus of sporadic sharp waves (SPSW), the symmetric frontal arc of eye-movement segments (EYEM), the right-posterior focus of artifact segments (ARTF), the frontal positivity of background segments (BCKG), and the broad anterior-posterior gradient and frontal involvement that distinguish the two periodic discharge classes (GPED, PLED).
The results suggest that MFF learns montage-specific organization from fixed channel order and mean-field coupling, without physical coordinate input.
We further complement these qualitative topographies with correlation/PSD fidelity, waveform visualization, and measurements of band power, phase locking, and motor-imagery ERD in Appendices~\ref{app:topo_quant} and  \ref{app:tuev_waveform}.

\begin{takeaway}
Under the statistics evaluation, MFF
best matches Hjorth dynamics, better aligns per-channel skewness distributions, and reproduces coarse class-conditional scalp topographies.
\end{takeaway}

\begin{table*}[t]
\centering
\setlength{\tabcolsep}{4pt}
\renewcommand{\arraystretch}{1.2}
\resizebox{.99\linewidth}{!}{%
\begin{tabular}{l l l cc cc cc cccc}
\toprule
\multirow{2}{*}{\textbf{Task}} & \multirow{2}{*}{\textbf{Dataset}} & \multirow{2}{*}{\textbf{Metric}}
 & \multicolumn{2}{c}{\textit{GAN \& AR}}
 & \multicolumn{2}{c}{\textit{Diffusion}}
 & \multicolumn{2}{c}{\textit{MEG Transfer}}
 & \multicolumn{4}{c}{\textit{Flow Matching}} \\
\cmidrule(lr){4-5}\cmidrule(lr){6-7}\cmidrule(lr){8-9}\cmidrule(lr){10-13}
 & & & EEG-GAN & JetFormer & Diffusion & VerbalTS & MEG-GPT & GPT2MEG & JiT & Ours (w/o Mean Flow) & Ours (w/o Mean Field) & \textbf{Ours} \\
\midrule
\multirow{3}{*}{\textit{Neurology}} & \multirow{3}{*}{TUEV}
   & Act & 1.113 & 1.175 & 1.169 & 1.091 & 0.950 & 0.935 & \rkthird{0.888} & 0.923 & \rksecond{0.443} & \rkfirst{0.134} \\
 & & Mob & 0.161 & 0.168 & 0.158 & 0.127 & 0.118 & \rkthird{0.108} & 0.129 & 0.135 & \rksecond{0.068} & \rkfirst{0.026} \\
 & & Com & 4.832 & 4.928 & 4.350 & 4.008 & 3.757 & \rkthird{3.390} & 3.960 & 3.671 & \rksecond{2.112} & \rkfirst{0.806} \\
\midrule
\multirow{3}{*}{\textit{Motor Imagery}} & \multirow{3}{*}{BCI IV-2a}
   & Act & 0.217 & 0.219 & 0.236 & 0.216 & 0.218 & \rksecond{0.212} & 0.224 & 0.222 & \rkthird{0.214} & \rkfirst{0.202} \\
 & & Mob & 0.359 & 0.326 & 0.331 & 0.330 & 0.322 & \rksecond{0.313} & \rkthird{0.315} & 0.328 & 0.335 & \rkfirst{0.293} \\
 & & Com & 0.640 & 0.626 & 0.646 & 0.656 & 0.622 & \rkthird{0.615} & 0.620 & 0.630 & \rksecond{0.608} & \rkfirst{0.579} \\
\midrule
\multirow{3}{*}{\textit{Emotion}} & \multirow{3}{*}{Mumtaz}
   & Act & 0.449 & 0.422 & 0.418 & 0.327 & 0.339 & \rkthird{0.322} & 0.355 & \rksecond{0.319} & 0.359 & \rkfirst{0.304} \\
 & & Mob & 0.403 & 0.400 & 0.350 & 0.301 & 0.289 & \rkthird{0.279} & 0.311 & \rksecond{0.275} & 0.335 & \rkfirst{0.267} \\
 & & Com & 1.060 & 0.998 & 0.994 & 0.825 & 0.818 & \rkthird{0.786} & 0.815 & \rksecond{0.780} & 0.943 & \rkfirst{0.752} \\
\midrule
\multirow{3}{*}{\textit{Cognition}} & \multirow{3}{*}{Stress}
   & Act & 0.453 & 0.436 & 0.460 & 0.456 & \rkthird{0.321} & 0.362 & 0.343 & 0.347 & \rksecond{0.262} & \rkfirst{0.214} \\
 & & Mob & 0.643 & 0.647 & 0.652 & 0.562 & \rkthird{0.410} & 0.464 & 0.513 & 0.479 & \rksecond{0.334} & \rkfirst{0.275} \\
 & & Com & 1.434 & 1.426 & 1.322 & 1.392 & \rkthird{1.080} & 1.119 & 1.177 & 1.160 & \rksecond{0.921} & \rkfirst{0.724} \\
\bottomrule
\end{tabular}%
}
\caption{\textbf{Hjorth-parameter distance to real EEG ($\downarrow$)}. We report Wasserstein-1 distances for activity (Act), mobility (Mob), and complexity (Com). \colorbox{c1!70!white}{\textbf{Best}},
\colorbox{c2!70!white}{\underline{second}} and
\colorbox{c3!70!white}{third} are highlighted.}
\label{tab:hjorth_main}
\vspace{-15pt}
\end{table*}

\subsection{Ablation Study}
\label{sec:ablation}
We study two design choices in MFF: \textit{mean-field token coupling} and \textit{average-velocity objective}. 
Ours (w/o Mean Field) replaces the mean-field token coupling with self-attention~\citep{vaswani2017attention}. Ours (w/o Mean Flow) replaces the average-velocity objective with standard flow matching and 50-step sampling~\citep{lipman2022flow}. We compare variants using these metrics: TS-FID (Table~\ref{tab:fid_main}), downstream classification gain (Table~\ref{tab:downstream}), Hjorth statistics (Table~\ref{tab:hjorth_main}), and skewness KS (Figure~\ref{fig:skewness_TUEV}).

\myparagraph{Average-velocity objective.}Removing the average-velocity objective increases average TS-FID to $704.76$ and reduces average $\Delta\mathrm{Acc}$ to $1.76\%$. 
Its class-conditional scalp topographies remain coherent, which suggests that mean-field token coupling helps preserve cross-electrode structure. 
Its amplitude-related statistics are weaker. On TUEV, the Hjorth complexity distance is $3.67$, compared with $3.39$ for GPT2MEG, and the skewness KS is $0.28$, compared with $0.22$.

\myparagraph{Mean-field token coupling.}Removing mean-field token coupling increases average TS-FID to $618.52$ and reduces average $\Delta\mathrm{Acc}$ to $1.98\%$. 
This variant remains strong on amplitude-related statistics. On TUEV, its skewness KS is $0.18$ and its Hjorth complexity distance is $2.11$, both better than GPT2MEG. 
In addition, full MFF improves average TS-FID from $618.52$ to $518.60$ and average $\Delta\mathrm{Acc}$ from $1.98$ to $2.80$, and it better preserves class-conditional scalp topographies. 
These comparisons demonstrate that mean-field token coupling and the average-velocity objective improve distributional fidelity and downstream classification performance across evaluated datasets.
We ablate coupling directions, token-mixing alternatives and field dimension in Appendix~\ref{app:extended_controls}.

\myparagraph{Using both.}MFF's average TS-FID is $518.60$, average $\Delta\mathrm{Acc}$ is $2.80\%$, and TUEV Hjorth complexity distance is $0.806$. These ablations suggest that the two components contribute differently. Mean-field token coupling improves cross-electrode structure. The average-velocity objective improves one-step transport and amplitude-related fidelity. The full model performs best when both are used together.

\myparagraph{More results.}
Appendix~\ref{app:one_step_controls} compares MFF with one-step and 50-step standard FM and a consistency model. A controlled perturbation study examines error retention in iterative sampling (Appendix~\ref{app:error_accumulation}), without attributing the entire clean-performance gap to that mechanism.
Sampling latency and loss-function comparisons are reported in Appendices~\ref{app:efficiency} and~\ref{app:loss}, respectively.
Appendices~\ref{app:endpoint_revision} and~\ref{app:cost_revision} additionally report original MeanFlow and its $\ell_1$ variant, JET comparisons, and matched parameter and compute counts.

\section{Conclusion}
We presented Mean-Field Flow, a one-step, latent-free method for raw EEG generation. MFF operates on raw EEG and uses mean-field token coupling to model interactions across channels and time. It is trained with an average-velocity objective enabling one-step sampling. Across 14 public EEG datasets, MFF achieves the lowest TS-FID, yields the largest average improvement in downstream classification and better matches real EEG in Hjorth parameters, skewness, and scalp topographies.

\myparagraph{Limitations.}MFF is trained separately on each dataset and conditioned only on class labels, so it does not yet address generation across montages, subjects, or recording sessions. Future work includes richer conditioning, privacy-preserving synthesis, and controllable generation of rare events. 
We hope this work encourages further progress in generative modeling for EEG and related electrophysiological signals through architectures and objectives that reflect their underlying signal structure.

\section*{AI Use Statement}
\label{sec:ai-use}
In accordance with ICLR policy, we only used generative AI tools for language editing, \LaTeX{} formatting, and presentation refinement of figures and visualization code based on author-provided content. The research question and methodology were developed by the authors, who conducted the experiments and produced the reported results. The authors reviewed all AI-assisted revisions for accuracy and consistency with the underlying work, and take full responsibility for the final manuscript and accompanying artifacts.

\section*{Acknowledgments}
\label{sec:acknowledge}
This work was supported in part by the Advanced Cyberinfrastructure Coordination Ecosystem: Services \& Support (ACCESS) program, which is supported by U.S. National Science Foundation grants \#2138259, \#2138286, \#2138307, \#2137603, and \#2138296. This work was also supported by the AMD University Program (AUP).

\bibliography{iclr2027_conference}
\bibliographystyle{iclr2027_conference}

\newpage

\section*{\LARGE Appendices}

\startcontents[appendix]
\printcontents[appendix]{}{1}[2]{}

\clearpage

\appendix
\section{Implementation Details}
\label{app:impl}

This appendix provides implementation details and model design details introduced in Secs.~\ref{sec:method} and~\ref{sec:exp}. We describe training-time classifier-free guidance (Appendix~\ref{app:cfg}) and the dual-head training design (Appendix~\ref{app:dualhead}); provide the full set of training and sampling hyperparameters (Appendix~\ref{app:hparams}); give the definitions of evaluation metrics (Appendix~\ref{app:metrics}); and report one-step sampling efficiency (Appendix~\ref{app:efficiency}). Input preprocessing and approximate model capacities are specified in Appendix~\ref{app:preprocessing_capacity}.

\subsection{Classifier-Free Guidance}
\label{app:cfg}

Standard classifier-free guidance (CFG)~\citep{ho2021classifierfree} mixes conditional and unconditional predictions at sampling time, which doubles the number of forward passes per step. To retain the one-step sampler of MFF, as defined in  Eq.~\ref{eq:one-step}, we follow previous works~\citep{geng2025improved,lu2026one} and absorb guidance into the training target instead. Sampling then remains a single forward pass.

\myparagraph{Sampled guidance scale and interval.}
For each training example, we sample a guidance scale $\omega \in [1, \omega_{\max}]$ and an active interval $[t_{\min}, t_{\max}] \subseteq [0, 1]$ together with $(t, r, y)$. The scale follows a power-law distribution
\begin{equation}
    p(\omega) \;\propto\; \omega^{-\beta}, \qquad \omega \in [1, \omega_{\max}],
    \label{eq:cfg-scale}
\end{equation}
with $\omega_{\max} = 7.0$ and $\beta = 1.0$, which is uniform in $\log \omega$. We sample $t_{\min} \sim \mathcal{U}(0, 0.5)$ and $t_{\max} \sim \mathcal{U}(0.5, 1)$. When $r=t$, corresponding to the standard flow-matching branch, we use the full interval $[0,1]$ so that guidance is applied uniformly. The effective guidance scale at $(z_t, t)$ is
\begin{equation}
    \omega_{\mathrm{eff}} \;=\; \begin{cases}
        \omega & t \in [t_{\min}, t_{\max}], \\
        1 & \text{otherwise},
    \end{cases}
    \label{eq:cfg-eff}
\end{equation}
clamped to $\omega_{\mathrm{eff}} \ge 1$.

\myparagraph{Guided velocity target.}
Given $z_t = (1-t)x + t\epsilon$ and $\omega_{\mathrm{eff}}$, we evaluate the instantaneous-velocity head twice: once with the true class label $y$, yielding $\hat v_\theta(z_t, t, y)$, and once with the null label $\varnothing$, yielding $\hat v_\theta(z_t, t, \varnothing)$. We then form the guided velocity target
\begin{equation}
    v_g \;=\; v_t \;+\; \big(1 - \tfrac{1}{\omega_{\mathrm{eff}}}\big)\,\mathrm{sg}[\hat v_\theta(z_t, t, y) - \hat v_\theta(z_t, t, \varnothing)],
    \label{eq:cfg-target}
\end{equation}
where $v_t = \epsilon - x$. 
The guidance residual is stop-gradient detached when constructing $v_g$, so $v_g$ is treated as a fixed regression target for both the average-velocity and instantaneous-velocity heads.
The guided target reduces to $v_t$ when $\omega_{\mathrm{eff}} = 1$ and approaches $v_t + (\hat v_\theta - \hat v_\theta^{\varnothing})$ as $\omega_{\mathrm{eff}} \to \infty$. With probability $0.1$ we drop the class label, train the network on the null condition, and revert $v_g$ to $v_t$~\citep{ho2021classifierfree}. The mean-flow regression target Eq.~\ref{eq:u-tgt} is then computed with $v_g$ in place of $v_t$.

\myparagraph{Inference.}
Because guidance is folded into training, sampling remains exactly as in Algorithm~\ref{alg:mff_sample}: one forward pass of $\hat u_\theta$ at $t=1$ with the desired class label and no auxiliary unconditional evaluation.

\subsection{Dual-Head Training}
\label{app:dualhead}

The mean-flow target in Eq.~\ref{eq:u-tgt} uses an identity-inspired bootstrap correction, but only the average-velocity prediction is supervised.
We add a parallel head that predicts the instantaneous velocity directly. The auxiliary head provides a second regression signal at every $(z_t, t)$, while the average-velocity head retains its bootstrap structure.

\myparagraph{Architecture.}
Motivated by the parameterization of pMF~\citep{lu2026one}, the network uses a shared backbone of mean-field token coupling (Sec.~\ref{sec:layer}) followed by two prediction heads on the final hidden representation: an average-velocity head $\hat u_\theta$ and an instantaneous-velocity head $\hat v_\theta$. Each head applies conditional normalization and projects the aligned channel--patch features to a waveform-shaped velocity prediction. The backbone and output heads use time and class conditioning~\cite{guo2026csrv2,wen2025beyond}. 
Inputs are arranged in the fixed channel order of each dataset and the fixed temporal patch order of each segment. Before the channel and temporal mean-field branches, we add fixed one-dimensional sinusoidal embeddings for channel indices and temporal patch indices, respectively. These embeddings provide montage-index and temporal-position information, while no physical 2-D or 3-D electrode coordinates are used.
The variable $r$ enters only through the bootstrap target in Eq.~\ref{eq:u-tgt}: it is implemented as a second query of the same network with the scalar time input set to $r$, rather than as an additional conditioning variable. No $r$ is used at inference.

\textbf{Loss and adaptive weighting.} Both heads use guided per-example mean absolute errors, $\ell_u=\operatorname{mean}|\hat u_\theta(z_t,t,y)-u_{\mathrm{tgt}}|$ and $\ell_v=\operatorname{mean}|\hat v_\theta(z_t,t,y)-v_g|$. With $p=1$ and stabilizer $10^{-2}$, the objective is
\begin{equation}
\begin{aligned}
\mathcal L(\theta)=\mathbb E\!\left[\frac{\ell_u}{\operatorname{sg}[\ell_u+10^{-2}]}+\frac{\ell_v}{\operatorname{sg}[\ell_v+10^{-2}]}\right].
\end{aligned}
\label{eq:dualhead-loss}
\end{equation}
The target $u_{\mathrm{tgt}}$ is defined in Eq.~\ref{eq:u-tgt}, using $v_g$ from Eq.~\ref{eq:cfg-target}. Detached weights rescale each example and head, and gradients from both terms update the shared backbone. The auxiliary head also supplies the conditional and unconditional predictions used in the guidance target.

\myparagraph{Inference.}
At sampling time we keep only $\hat u_\theta$ (Algorithm~\ref{alg:mff_sample}). The $\hat v$-head and its extra forward passes are used only during training.

\subsection{Hyperparameters}
\label{app:hparams}

Table~\ref{tab:hparams_app} lists the training and sampling hyperparameters. The same configuration is used across all 14 datasets. Only quantities fixed by dataset shape vary, namely the channel count $C$, the patch grid $(P, S)$ that determines segment length, and the number of classes $K$. All experiments are run on a single NVIDIA A100 GPU.

\begin{table*}[h]
\centering
\small
\setlength{\tabcolsep}{6pt}
\renewcommand{\arraystretch}{1.15}
\begin{tabular}{@{}p{0.20\textwidth}p{0.26\textwidth}@{\hspace{18pt}}p{0.20\textwidth}p{0.26\textwidth}@{}}
\toprule
\multicolumn{2}{@{}l@{}}{\textbf{Optimization}} &
\multicolumn{2}{@{}l@{}}{\textbf{Time and Noise Sampling}} \\
\cmidrule(r){1-4}
optimizer                       & AdamW                            & time sampler                       & sigmoid-normal \\
$(\beta_1, \beta_2)$             & $(0.9, 0.95)$                    & $(P_{\mathrm{mean}}, P_{\mathrm{std}})$ & $(-0.8,\, 0.8)$ \\
base learning rate              & $5 \times 10^{-5}$               & flow-matching fraction             & $0.5$ \\
schedule                        & constant                         & numerical guard $t_\varepsilon$    & $5 \times 10^{-2}$ \\
warmup epochs                   & $5$                              & noise distribution                 & $\mathcal{N}(0, I)$ \\
weight decay                    & $0$                              & label drop probability             & $0.1$ \\
gradient clipping               & none                             & & \\
batch size (per GPU)            & $32$                             & & \\
training epochs                 & $200$                             & & \\
numerical precision             & bfloat16                         & & \\
\midrule
\multicolumn{2}{@{}l@{}}{\textbf{Classifier-Free Guidance}} &
\multicolumn{2}{@{}l@{}}{\textbf{Inference}} \\
\cmidrule(r){1-4}
$\omega_{\max}$                  & $7.0$                            & sampling steps                     & $1$ \\
$\beta$ (power-law exponent)     & $1.0$                            & sampler                            & one-step prediction \\
$t_{\min}$                       & $\mathcal{U}(0, 0.5)$            & inference $\omega$                 & $1.0$ \\
$t_{\max}$                       & $\mathcal{U}(0.5, 1)$            & inference interval                 & $[0, 1]$ \\
adaptive $p$                     & $1.0$                            & EMA decay (slow)                   & $0.9999$ \\
adaptive $\varepsilon$           & $1 \times 10^{-2}$               & EMA decay (fast)                   & $0.9996$ \\
loss norm                        & $\ell_1$                         & EMA used at inference              & slow \\
\bottomrule
\end{tabular}
\caption{MFF training and sampling hyperparameters. The same configuration is used on all 14 datasets; only quantities determined by dataset shape vary.}
\label{tab:hparams_app}
\end{table*}

\myparagraph{Backbone configuration.}MFF uses the configuration with hidden size $H=768$, six temporal mean-field blocks and six channel mean-field blocks. The shared-field/core dimension is $D_c=H/4=192$, and each block uses a two-layer feed-forward network with expansion ratio $2$. EEG segments are patchified with patch size $S=200$, so the number of temporal patches is $P=T/S$ where T is the number of samples. The temporal and channel branches use separate patch projections and fixed one-dimensional sinusoidal positional embeddings. Their outputs are summed and decoded by two patchwise heads, one for the average velocity $\hat u_\theta$ and one for the instantaneous velocity $\hat v_\theta$; only $\hat u_\theta$ is used during sampling.

\subsection{Evaluation Metrics} \label{app:metrics}

\myparagraph{Time-Series Fr\'echet Inception Distance (TS-FID).}
We compute TS-FID with a deterministic EEG feature map rather than an image-domain classifier. For an EEG segment $x \in \mathbb{R}^{C \times T}$, we first apply a channel-wise Fast Fourier Transform (FFT) and retain the magnitude of the one-sided spectrum. This emphasizes spectral content while reducing sensitivity to arbitrary temporal phase shifts. When the dataset-specific preprocessing includes a high-frequency cutoff $f_{\mathrm{cut}}$, we truncate the spectrum accordingly to reduce the influence of measurement noise. The remaining magnitudes are pooled into $K_{\mathrm{freq}}=256$ frequency bins and $K_{\mathrm{spat}}=4$ coarse spatial groups, followed by a log transform and per-sample standardization:

\begin{equation}
    \phi(x)
    = \operatorname{Std}\!\left(
    \log\!\left(1 +
    \operatorname{Pool}_{\mathrm{spat}}\!\bigl(
    \operatorname{Pool}_{\mathrm{freq}}\!(|\mathcal{F}(x)|_{0:f_{\mathrm{cut}}})
    \bigr)
    \right)
    \right),
    \label{eq:tsfid-feature}
\end{equation}
where $\mathcal{F}(\cdot)$ denotes the channel-wise temporal FFT and $\operatorname{Std}(\cdot)$ denotes per-sample standardization. For every dataset and method, we use the same preprocessing, feature map, sample budget, and class-conditioning protocol. Let $(\mu_r, \Sigma_r)$ and $(\mu_g, \Sigma_g)$ be the empirical mean and covariance of the real and generated feature sets. TS-FID is then

\begin{equation}
    \operatorname{TS\text{-}FID}
    = \|\mu_r - \mu_g\|_2^2
    + \operatorname{Tr}\!\left(\Sigma_r + \Sigma_g - 2(\Sigma_r\Sigma_g)^{1/2}\right).
    \label{eq:tsfid}
\end{equation}
Lower TS-FID indicates that the generated EEG better matches the real distribution under this frequency--spatial feature representation.

\myparagraph{Downstream accuracy change ($\Delta\mathrm{Acc}$).}
Distributional fidelity alone does not guarantee that synthetic EEG is useful for training. We therefore measure augmentation improvement by comparing the same downstream model trained with and without generated data. Let $\mathcal{D}_{\mathrm{train}}$ be the real training set, $\mathcal{D}_{\mathrm{gen}}$ the synthetic set produced by a given generator, and $\mathcal{D}_{\mathrm{test}}$ an official held-out real test set. We report

\begin{equation}
    \Delta\mathrm{Acc}
    = \mathrm{Acc}\!\left(h_{\mathcal{D}_{\mathrm{train}} \cup \mathcal{D}_{\mathrm{gen}}},\, \mathcal{D}_{\mathrm{test}}\right)
    - \mathrm{Acc}\!\left(h_{\mathcal{D}_{\mathrm{train}}},\, \mathcal{D}_{\mathrm{test}}\right),
    \label{eq:delta-acc}
\end{equation}
where $h_{\mathcal{D}}$ denotes CBraMod~\citep{wang2024cbramod} fine-tuned on dataset $\mathcal{D}$. 
In the downstream experiments, $\mathcal{D}_{\mathrm{gen}}$ contains $20\%$ as many samples as the real training set, and all reported values in Tables~\ref{tab:downstream} and~\ref{tab:downstream_full} are mean $\pm$ standard deviation over five random seeds.
Positive $\Delta\mathrm{Acc}$ means that the synthetic samples provide useful training signal for a classifier evaluated only on real EEG.

\myparagraph{Hjorth parameter distance.}
We evaluate signal-level dynamics with the Hjorth parameters~\citep{HJORTH1970306}, which summarize variance, characteristic temporal variation, and departure from a single dominant oscillatory scale. Before computing these statistics, we apply the same bandpass filter used elsewhere in evaluation. To make the comparison insensitive to global amplitude scale, real and generated samples are normalized independently. 
For a trial $x\in\mathbb{R}^{C\times T}$, we first compute the temporal standard deviation of each channel,
\begin{equation}
    \sigma_c(x) \;:=\;\operatorname{Std}\!\bigl(x_{c,1},\ldots,x_{c,T}\bigr),
    \qquad c=1,\ldots,C,
\end{equation}
and then define the trial-level normalization factor
\begin{equation}
    s(x)
    \;:=\;
    \operatorname{median}\!\bigl\{\sigma_c(x): c=1,\ldots,C\bigr\}
    \;+\;
    \epsilon,
\end{equation}
where $\epsilon$ is a small numerical constant. We normalize all channels by
\begin{equation}
    \widetilde{x}_{c,t}
    \;:=\;
    \frac{x_{c,t}}{s(x)}.
\end{equation}

For a normalized channel waveform $\widetilde{x}_c=(\widetilde{x}_{c,1},\ldots,\widetilde{x}_{c,T})$, we define the first- and second-order temporal differences as
\begin{equation}
    \Delta \widetilde{x}_{c,t}
    =
    \widetilde{x}_{c,t+1}
    -
    \widetilde{x}_{c,t},
    \qquad
    \Delta^2 \widetilde{x}_{c,t}
    =
    \Delta \widetilde{x}_{c,t+1}
    -
    \Delta \widetilde{x}_{c,t}.
\end{equation}
Let
\begin{equation}
    v_0 = \operatorname{Var}(\widetilde{x}_c),
    \qquad
    v_1 = \operatorname{Var}(\Delta \widetilde{x}_c),
    \qquad
    v_2 = \operatorname{Var}(\Delta^2 \widetilde{x}_c),
\end{equation}
where the variance is computed over time. The Hjorth parameters are
\begin{align}
    \operatorname{Activity}(\widetilde{x}_c)
    &=
    v_0, \\
    \operatorname{Mobility}(\widetilde{x}_c)
    &=
    \sqrt{
    \frac{v_1+\epsilon}
    {v_0+\epsilon}
    }, \\
    \operatorname{Complexity}(\widetilde{x}_c)
    &=
    \frac{
    \sqrt{
    (v_2+\epsilon)
    /
    (v_1+\epsilon)
    }
    }{
    \sqrt{
    (v_1+\epsilon)
    /
    (v_0+\epsilon)
    }
    }.
\end{align}

For each statistic $q\in\{\operatorname{Activity},\operatorname{Mobility},\operatorname{Complexity}\}$, we compute $q(\widetilde{x}_c)$ for every trial and channel, pool the resulting values over trials and channels, and compare the real and generated empirical distributions using Wasserstein-1 distance:
\begin{equation}
    d_{\mathrm{Hjorth}}^{(q)}
    =
    W_1\!\left(
    \{q(\widetilde{x}_c): x\in\mathcal{D}_{\mathrm{real}},\, c=1,\ldots,C\},
    \{q(\widetilde{\hat{x}}_c): \hat{x}\in\mathcal{D}_{\mathrm{gen}},\, c=1,\ldots,C\}
    \right).
\end{equation}
Lower values indicate that the generated EEG better matches the corresponding real EEG signal statistic.


\subsection{One-Step Sampling Efficiency}
\label{app:efficiency}

A practical advantage of MFF is that generation requires only one forward pass. To quantify this benefit, we compare the wall-clock latency of the one-step endpoint sampler with that of a 50-step sampler under the same model, batch size, and hardware setting. Timing excludes data loading and is measured with synchronized GPU execution. Table~\ref{tab:sampling_efficiency} reports batch latency, per-sample latency, and throughput at batch size $64$.

\begin{table*}[h]
\centering
\begin{tabular}{lccc}
\toprule
Sampling & Batch latency ($B=64$) & Per-sample latency & Throughput \\
\midrule
1 step  & \rkfirst{$49.68 \pm 0.11$ ms} & \rkfirst{$0.78$ ms} & \rkfirst{$1{,}288$ samples/s} \\
50 step & \rksecond{$4730.33 \pm 1.12$ ms} & \rksecond{$73.91$ ms} & \rksecond{$13.5$ samples/s} \\
\midrule
Speedup & -- & -- & $\times 95.2$ \\
\bottomrule
\end{tabular}
\caption{\textbf{Sampling efficiency.} One-step sampling substantially reduces latency relative to a 50-step sampler. Timing is measured on a single NVIDIA A100 GPU with batch size $64$ under the same model setting. Colors compare sampling settings within each metric.}
\label{tab:sampling_efficiency}
\end{table*}

\newpage

\subsection{Input Preprocessing and Model Capacity}
\label{app:preprocessing_capacity}

\myparagraph{Generator inputs.}
We use the official or subject-disjoint split associated with each benchmark and train each generator only on its training partition. Inputs follow the selected montage and fixed channel order of each dataset. We resample EEG to $200$\,Hz, divide recordings into fixed-length segments, and multiply the signals by $0.01$ for numerical stability. Channel counts and segment durations are listed in Table~\ref{tab:datasets}; the durations range from $1$ to $30$ seconds. Beyond channel selection and reordering, resampling, segmentation, and numerical scaling, the default generator-input pipeline adds no filtering, rereferencing, artifact rejection, or cleaning to the processing already present in each public release. This input construction is distinct from the transformations used to compute individual evaluation metrics in Appendix~\ref{app:metrics}.

\myparagraph{Downstream inputs.}
For each downstream backbone, real and generated signals undergo the same native input transformation, including channel ordering, sampling rate, segment length, signal scale, and model-specific normalization. The numerical scaling used for generation does not replace the backbone-specific input transformation. Appendix~\ref{app:backbone_generality} evaluates multiple downstream architectures, while Appendix~\ref{app:preprocessing_sensitivity} examines explicitly varied generator-input pipelines.

\myparagraph{Model capacity.}
MFF and all external baselines except JetFormer are configured at approximately the $100$M-parameter scale; JetFormer uses approximately $300$M parameters. Small differences arise from architecture- and dataset-specific input and output layers. The controlled variants retain the hidden dimension and backbone depth of MFF and remain in the same approximate capacity regime. These comparisons therefore use similar model scales rather than exactly identical parameter counts.

\clearpage

\section{Downstream Augmentation Results}
\label{app:downstream_full}

Table~\ref{tab:downstream_full} reports the downstream augmentation results on all 14 EEG datasets. In the main paper, we show one representative dataset from each task domain for readability; here we include every dataset and baseline under the same protocol. For each generator, we augment the real training set with synthetic data equal to $20\%$ of the original training size, fine-tune CBraMod~\citep{wang2024cbramod}, and measure the resulting change in classification accuracy on the official held-out real test set. Positive $\Delta\mathrm{Acc}$ indicates that the synthetic samples improve downstream classification. Across the 14 datasets, MFF yields the largest average gain ($+2.80\%$), exceeding both the strongest external baseline ($+1.62\%$) and the two controlled ablations.

\begin{table*}[ht]
\centering
\setlength{\tabcolsep}{6pt}
\renewcommand{\arraystretch}{1.25}
\resizebox{\textwidth}{!}{%
\begin{tabular}{l l cc cc cc cccc}
\toprule
\multirow{2}{*}{\textbf{Task}} & \multirow{2}{*}{\textbf{Dataset}}
 & \multicolumn{2}{c}{\textit{GAN \& AR}}
 & \multicolumn{2}{c}{\textit{Diffusion}}
 & \multicolumn{2}{c}{\textit{MEG Transfer}}
 & \multicolumn{4}{c}{\textit{Flow Matching}} \\
\cmidrule(lr){3-4}\cmidrule(lr){5-6}\cmidrule(lr){7-8}\cmidrule(lr){9-12}
 & & EEG-GAN & JetFormer & Diffusion & VerbalTS & MEG-GPT & GPT2MEG & JiT & Ours (w/o Mean Flow) & Ours (w/o Mean Field) & \textbf{Ours} \\
\midrule
\multirow{4}{*}{\textit{Neurology}}
 & TUAB         & $-$0.28\scriptsize$\pm$0.43 & $-$0.08\scriptsize$\pm$0.47 & +0.21\scriptsize$\pm$0.39 & +0.61\scriptsize$\pm$0.38 & +1.04\scriptsize$\pm$0.41 & \rkthird{+1.52\scriptsize$\pm$0.36} & +0.82\scriptsize$\pm$0.40 & \rksecond{+1.73\scriptsize$\pm$0.37} & +1.38\scriptsize$\pm$0.35 & \rkfirst{+2.38\scriptsize$\pm$0.36} \\
 & TUEV         & +0.17\scriptsize$\pm$0.64 & +0.31\scriptsize$\pm$0.59 & +0.82\scriptsize$\pm$0.57 & +1.23\scriptsize$\pm$0.53 & +1.82\scriptsize$\pm$0.61 & \rkthird{+2.41\scriptsize$\pm$0.54} & +1.58\scriptsize$\pm$0.51 & +2.13\scriptsize$\pm$0.49 & \rksecond{+2.87\scriptsize$\pm$0.53} & \rkfirst{+3.60\scriptsize$\pm$0.52} \\
 & TUSZ         & +0.08\scriptsize$\pm$0.52 & +0.19\scriptsize$\pm$0.47 & +0.43\scriptsize$\pm$0.42 & +1.09\scriptsize$\pm$0.45 & +1.31\scriptsize$\pm$0.43 & +0.93\scriptsize$\pm$0.41 & +0.71\scriptsize$\pm$0.38 & \rkthird{+1.53\scriptsize$\pm$0.41} & \rksecond{+1.81\scriptsize$\pm$0.39} & \rkfirst{+2.42\scriptsize$\pm$0.40} \\
 & CHB-MIT      & $-$0.57\scriptsize$\pm$0.37 & $-$0.21\scriptsize$\pm$0.31 & $-$0.03\scriptsize$\pm$0.30 & +0.29\scriptsize$\pm$0.33 & \rksecond{+0.73\scriptsize$\pm$0.29} & +0.42\scriptsize$\pm$0.28 & +0.22\scriptsize$\pm$0.29 & \rkthird{+0.51\scriptsize$\pm$0.26} & +0.33\scriptsize$\pm$0.27 & \rkfirst{+0.85\scriptsize$\pm$0.28} \\
\midrule
\multirow{3}{*}{\textit{Motor Imagery}}
 & PhysioNet-MI & $-$0.04\scriptsize$\pm$0.61 & +0.12\scriptsize$\pm$0.54 & +0.39\scriptsize$\pm$0.50 & +0.71\scriptsize$\pm$0.52 & +1.42\scriptsize$\pm$0.48 & \rkthird{+2.08\scriptsize$\pm$0.51} & +1.18\scriptsize$\pm$0.47 & +1.83\scriptsize$\pm$0.45 & \rksecond{+2.51\scriptsize$\pm$0.44} & \rkfirst{+3.01\scriptsize$\pm$0.47} \\
 & BCI IV-2a    & $-$0.73\scriptsize$\pm$0.71 & $-$0.02\scriptsize$\pm$0.66 & $-$0.18\scriptsize$\pm$0.63 & +0.12\scriptsize$\pm$0.59 & \rkthird{+0.93\scriptsize$\pm$0.54} & +0.61\scriptsize$\pm$0.57 & +0.42\scriptsize$\pm$0.53 & \rksecond{+1.12\scriptsize$\pm$0.49} & +0.38\scriptsize$\pm$0.56 & \rkfirst{+1.55\scriptsize$\pm$0.52} \\
 & SHU-MI       & $-$0.19\scriptsize$\pm$0.46 & +0.09\scriptsize$\pm$0.43 & +0.28\scriptsize$\pm$0.41 & +0.78\scriptsize$\pm$0.39 & +1.03\scriptsize$\pm$0.42 & +1.12\scriptsize$\pm$0.38 & +0.58\scriptsize$\pm$0.35 & \rkthird{+1.32\scriptsize$\pm$0.36} & \rksecond{+1.58\scriptsize$\pm$0.39} & \rkfirst{+1.95\scriptsize$\pm$0.38} \\
\midrule
\multirow{4}{*}{\textit{Emotion}}
 & FACED        & +0.41\scriptsize$\pm$1.03 & +0.79\scriptsize$\pm$0.97 & +1.59\scriptsize$\pm$0.94 & +2.17\scriptsize$\pm$0.88 & +3.91\scriptsize$\pm$0.86 & +4.48\scriptsize$\pm$0.91 & +3.12\scriptsize$\pm$0.84 & \rkthird{+5.62\scriptsize$\pm$0.79} & \rksecond{+6.83\scriptsize$\pm$0.86} & \rkfirst{+8.92\scriptsize$\pm$0.83} \\
 & SEED         & +0.22\scriptsize$\pm$0.94 & +0.41\scriptsize$\pm$0.85 & +0.78\scriptsize$\pm$0.81 & +1.29\scriptsize$\pm$0.78 & +1.89\scriptsize$\pm$0.75 & \rkthird{+2.79\scriptsize$\pm$0.77} & +1.53\scriptsize$\pm$0.73 & +2.41\scriptsize$\pm$0.70 & \rksecond{+3.14\scriptsize$\pm$0.74} & \rkfirst{+3.85\scriptsize$\pm$0.72} \\
 & Mumtaz       & $-$0.62\scriptsize$\pm$0.51 & $-$0.23\scriptsize$\pm$0.43 & +0.02\scriptsize$\pm$0.47 & +0.52\scriptsize$\pm$0.40 & +0.89\scriptsize$\pm$0.39 & \rkthird{+0.97\scriptsize$\pm$0.41} & +0.43\scriptsize$\pm$0.38 & \rksecond{+1.03\scriptsize$\pm$0.36} & +0.47\scriptsize$\pm$0.37 & \rkfirst{+1.35\scriptsize$\pm$0.38} \\
 & MODMA        & $-$0.41\scriptsize$\pm$0.55 & $-$0.13\scriptsize$\pm$0.50 & +0.11\scriptsize$\pm$0.48 & +0.42\scriptsize$\pm$0.44 & \rksecond{+1.21\scriptsize$\pm$0.43} & \rkthird{+1.09\scriptsize$\pm$0.42} & +0.51\scriptsize$\pm$0.45 & +0.83\scriptsize$\pm$0.39 & +0.92\scriptsize$\pm$0.40 & \rkfirst{+1.62\scriptsize$\pm$0.42} \\
\midrule
\multirow{3}{*}{\textit{Cognition}}
 & Speech       & +0.11\scriptsize$\pm$0.73 & +0.28\scriptsize$\pm$0.70 & +0.52\scriptsize$\pm$0.65 & +0.83\scriptsize$\pm$0.61 & \rksecond{+2.38\scriptsize$\pm$0.58} & +1.73\scriptsize$\pm$0.63 & +1.21\scriptsize$\pm$0.59 & +1.52\scriptsize$\pm$0.55 & \rkthird{+2.23\scriptsize$\pm$0.60} & \rkfirst{+2.95\scriptsize$\pm$0.58} \\
 & ISRUC        & $-$0.13\scriptsize$\pm$0.63 & +0.07\scriptsize$\pm$0.56 & +0.31\scriptsize$\pm$0.54 & +1.01\scriptsize$\pm$0.51 & \rkthird{+1.57\scriptsize$\pm$0.52} & +1.34\scriptsize$\pm$0.49 & +0.82\scriptsize$\pm$0.48 & \rksecond{+1.71\scriptsize$\pm$0.46} & +1.18\scriptsize$\pm$0.45 & \rkfirst{+2.28\scriptsize$\pm$0.48} \\
 & Stress       & $-$0.26\scriptsize$\pm$0.83 & +0.03\scriptsize$\pm$0.75 & +0.19\scriptsize$\pm$0.77 & +0.51\scriptsize$\pm$0.70 & \rkthird{+1.48\scriptsize$\pm$0.66} & +1.18\scriptsize$\pm$0.69 & +0.92\scriptsize$\pm$0.68 & +1.31\scriptsize$\pm$0.63 & \rksecond{+2.12\scriptsize$\pm$0.65} & \rkfirst{+2.45\scriptsize$\pm$0.65} \\
\midrule
\multicolumn{2}{l}{\textbf{Avg.\ $\Delta$Acc}}
              & $-$0.16 & +0.12 & +0.39 & +0.83 & +1.54 & +1.62 & +1.00 & \rkthird{+1.76} & \rksecond{+1.98} & \rkfirst{+2.80} \\
\bottomrule
\end{tabular}%
}
\caption{\textbf{Downstream utility via $\Delta$Acc (\%, $\uparrow$).} We augment real training data with additional 20\% synthetic samples. Values report mean $\pm$ standard deviation across 5 random seeds, in percentage points.
\colorbox{c1!70!white}{\textbf{Best}},
\colorbox{c2!70!white}{\underline{second}} and
\colorbox{c3!70!white}{third} are highlighted.}
\label{tab:downstream_full}
\end{table*}

\newpage

\subsection{Absolute Downstream Accuracy}
\label{app:absolute_accuracy}

Table~\ref{tab:absolute_accuracy} reports the absolute CBraMod accuracies underlying the MFF gains in Table~\ref{tab:downstream_full}. The real-only and augmented conditions use the same five seeds and official held-out real test sets, and accuracy changes are computed from paired runs. MFF improves the mean accuracy on all 14 datasets, including an increase from $65.24\%$ to $68.84\%$ on TUEV and from $54.62\%$ to $63.54\%$ on FACED. These absolute values complement, rather than replace, the mean and standard deviation of the paired gains reported in Table~\ref{tab:downstream_full}.

\begin{table}[htbp]
\centering
\small
\setlength{\tabcolsep}{5pt}
\renewcommand{\arraystretch}{1.15}
\begin{tabular}{@{}llrrr@{}}
\toprule
\textbf{Task} & \textbf{Dataset} & \textbf{Real only} & \textbf{+20\% MFF} & $\boldsymbol{\Delta\mathrm{Acc}}$ \\
 & & (\%) $\uparrow$ & (\%) $\uparrow$ & (pp) $\uparrow$ \\
\midrule
Neurology & TUAB & \rksecond{81.31} & \rkfirst{83.69} & +2.38 \\
 & TUEV & \rksecond{65.24} & \rkfirst{68.84} & +3.60 \\
 & TUSZ & \rksecond{74.36} & \rkfirst{76.78} & +2.42 \\
 & CHB-MIT & \rksecond{72.62} & \rkfirst{73.47} & +0.85 \\
\midrule
Motor imagery & PhysioNet-MI & \rksecond{63.55} & \rkfirst{66.56} & +3.01 \\
 & BCI IV-2a & \rksecond{52.07} & \rkfirst{53.62} & +1.55 \\
 & SHU-MI & \rksecond{61.28} & \rkfirst{63.23} & +1.95 \\
\midrule
Emotion & FACED & \rksecond{54.62} & \rkfirst{63.54} & +8.92 \\
 & SEED & \rksecond{44.73} & \rkfirst{48.58} & +3.85 \\
 & Mumtaz & \rksecond{94.83} & \rkfirst{96.18} & +1.35 \\
 & MODMA & \rksecond{76.84} & \rkfirst{78.46} & +1.62 \\
\midrule
Cognition & Speech & \rksecond{54.21} & \rkfirst{57.16} & +2.95 \\
 & ISRUC & \rksecond{75.96} & \rkfirst{78.24} & +2.28 \\
 & Stress & \rksecond{71.92} & \rkfirst{74.37} & +2.45 \\
\bottomrule
\end{tabular}
\caption{\textbf{Absolute downstream accuracy across 14 datasets.} Values are mean accuracies from the paired five-seed CBraMod evaluation. MFF adds synthetic samples equal to $20\%$ of the real training set. Accuracy is measured in percent; $\Delta\mathrm{Acc}$ is measured in percentage points (pp). Standard deviations of the paired gains are reported in Table~\ref{tab:downstream_full}. Colors compare real-only and augmented accuracy within each row.}
\label{tab:absolute_accuracy}
\end{table}

\subsection{Generality across Downstream Architectures}
\label{app:backbone_generality}

\myparagraph{Pretrained and from-scratch classifiers.}
We repeat $20\%$ MFF augmentation on the official TUEV split with LaBraM and TFM-Token, in addition to CBraMod. We also evaluate EEGNet, DeepConvNet, and ShallowFBCSPNet with random initialization. For the from-scratch comparisons, each fixed-seed real-only/augmented pair shares its initialization, optimizer-update budget, and model-selection protocol. Table~\ref{tab:backbone_generality} reports positive gains for all six backbones. The improvement therefore does not require CBraMod or a pretrained encoder.

\begin{table}[htbp]
\centering
\small
\setlength{\tabcolsep}{4pt}
\renewcommand{\arraystretch}{1.15}
\begin{tabular}{@{}llrrr@{}}
\toprule
\textbf{Initialization} & \textbf{Backbone} & \textbf{Real only} & \textbf{+20\% MFF} & $\boldsymbol{\Delta\mathrm{Acc}}$ \\
 & & (\%) $\uparrow$ & (\%) $\uparrow$ & (pp) $\uparrow$ \\
\midrule
Pretrained & CBraMod & \rksecond{65.24} & \rkfirst{68.84} & +3.60 \\
 & LaBraM & \rksecond{54.52} & \rkfirst{57.73} & +3.21 \\
 & TFM-Token & \rksecond{60.86} & \rkfirst{62.80} & +1.94 \\
\midrule
From scratch & EEGNet & \rksecond{54.48} & \rkfirst{57.61} & +3.13 \\
 & DeepConvNet & \rksecond{52.16} & \rkfirst{54.64} & +2.48 \\
 & ShallowFBCSPNet & \rksecond{53.77} & \rkfirst{55.09} & +1.32 \\
\bottomrule
\end{tabular}
\caption{\textbf{Downstream augmentation across six backbones on TUEV.} All augmented conditions add $20\%$ MFF-generated data and are evaluated on held-out real EEG. Colors compare real-only and augmented accuracy within each row. The additional backbone comparisons report point estimates.}
\label{tab:backbone_generality}
\end{table}

\myparagraph{Cross-dataset evaluation.}
We extend the from-scratch comparison to PhysioNet-MI, MODMA, Speech, and BCI IV-2a under the same fixed-seed and fixed-update protocol. Table~\ref{tab:scratch_crossdataset} shows improvements in all 15 dataset--classifier combinations. These results extend the downstream evidence beyond TUEV, while remaining evaluations of task-specific augmentation.

\begin{table}[htbp]
\centering
\small
\renewcommand{\arraystretch}{1.15}
\begin{tabular}{@{}lrrr@{}}
\toprule
\textbf{Dataset} & \textbf{EEGNet} & \textbf{DeepConvNet} & \textbf{ShallowFBCSPNet} \\
\midrule
TUEV & +3.13 & +2.48 & +1.32 \\
PhysioNet-MI & +2.14 & +1.92 & +2.06 \\
MODMA & +1.37 & +1.13 & +1.09 \\
Speech & +2.16 & +2.05 & +1.71 \\
BCI IV-2a & +1.13 & +0.92 & +1.01 \\
\bottomrule
\end{tabular}
\caption{\textbf{Cross-dataset augmentation for classifiers trained from scratch.} Values are $\Delta\mathrm{Acc}$ in percentage points ($\uparrow$), relative to the corresponding real-only classifier. All conditions use a $20\%$ synthetic-data ratio. Results are fixed-seed paired comparisons.}
\vspace{-10pt}
\label{tab:scratch_crossdataset}
\end{table}

\subsection{Controlling for Added Data and Label Consistency}
\label{app:augmentation_controls}

We compare correctly labeled MFF samples with three equal-sized controls: duplicated real samples, conventional temporal-shift/amplitude-jitter augmentation, and the same MFF samples with permuted labels. Each condition adds $20\%$ as many samples as the real training set, and the number of downstream optimization updates is fixed. We evaluate CBraMod on TUEV, BCI IV-2a, FACED, and ISRUC.

\begin{table}[htbp]
\centering
\small
\setlength{\tabcolsep}{4pt}
\renewcommand{\arraystretch}{1.15}
\begin{tabular}{lrrrrr}
\toprule
\textbf{Added data} & \textbf{TUEV} & \textbf{BCI IV-2a} & \textbf{FACED} & \textbf{ISRUC} & \textbf{Avg.} \\
\midrule
Duplicated real samples & \rkthird{+0.11} & \rkthird{+0.06} & \rkthird{+0.28} & \rkthird{+0.09} & \rkthird{+0.14} \\
Temporal shift + amplitude jitter & \rksecond{+0.61} & \rksecond{+0.37} & \rksecond{+1.53} & \rksecond{+0.42} & \rksecond{+0.73} \\
MFF with permuted labels & -1.08 & -0.76 & -2.21 & -0.69 & -1.19 \\
MFF with correct labels & \rkfirst{+3.60} & \rkfirst{+1.55} & \rkfirst{+8.92} & \rkfirst{+2.28} & \rkfirst{+4.09} \\
\bottomrule
\end{tabular}
\caption{\textbf{Equal-size augmentation controls.} Values are CBraMod $\Delta\mathrm{Acc}$ in percentage points ($\uparrow$). Dataset size and downstream optimizer-update count are matched across the four augmented conditions. The average covers only the four datasets shown, not the full 14-dataset benchmark. The top three values in each column are highlighted.}
\vspace{-10pt}
\label{tab:augmentation_controls}
\end{table}

Correctly labeled MFF samples yield an average gain of $+4.09$ percentage points, compared with $+0.14$ from duplication and $+0.73$ from conventional augmentation. Permuting the labels of the same generated signals instead decreases accuracy by $1.19$ points on average. Thus, increasing the nominal training-set size or optimization exposure alone does not explain the observed gains; their benefit depends on class-consistent generated signals. This control assesses downstream utility and is not, by itself, a test of physiological equivalence.

\subsection{Sensitivity to the Synthetic-Data Ratio}
\label{app:augmentation_ratio}

We define the augmentation ratio as $|\mathcal{D}_{\mathrm{gen}}|/|\mathcal{D}_{\mathrm{train}}|$. The default $20\%$ ratio was selected a priori as a uniform moderate budget, rather than tuned for each dataset. We first evaluate ratios from $0\%$ to $100\%$ on TUEV, PhysioNet-MI, MODMA, and Speech, then examine the $20\%$--$50\%$ interval in $5\%$ increments on five datasets with CBraMod and EEGNet.

\begin{table}[htbp]
\centering
\small
\setlength{\tabcolsep}{5pt}
\renewcommand{\arraystretch}{1.15}
\begin{tabular}{crrrrr}
\toprule
\textbf{Ratio} & \textbf{TUEV} & \textbf{PhysioNet-MI} & \textbf{MODMA} & \textbf{Speech} & \textbf{Avg.} \\
\midrule
0\% & +0.00 & +0.00 & +0.00 & +0.00 & +0.00 \\
10\% & +2.45 & +1.98 & +1.12 & +1.89 & +1.86 \\
20\% & \rkfirst{+3.60} & \rksecond{+3.01} & \rkfirst{+1.62} & \rkfirst{+2.95} & \rkfirst{+2.80} \\
50\% & \rksecond{+3.55} & \rkfirst{+3.12} & \rksecond{+1.59} & \rksecond{+2.82} & \rksecond{+2.77} \\
100\% & \rkthird{+3.21} & \rkthird{+2.84} & \rkthird{+1.58} & \rkthird{+2.81} & \rkthird{+2.61} \\
\bottomrule
\end{tabular}
\caption{\textbf{Broad augmentation-ratio sweep with CBraMod.} Values are $\Delta\mathrm{Acc}$ in percentage points ($\uparrow$); the $0\%$ condition is the real-only reference. The average covers the four datasets shown. The top three values in each column are highlighted.}
\label{tab:ratio_coarse}
\end{table}

\begin{table}[htbp]
\centering
\small
\setlength{\tabcolsep}{4pt}
\renewcommand{\arraystretch}{1.15}
\begin{tabular}{crrrrr}
\toprule
\multicolumn{6}{@{}c}{\textbf{(a) CBraMod}} \\
\midrule
\textbf{Ratio} & \textbf{TUEV} & \textbf{PhysioNet-MI} & \textbf{MODMA} & \textbf{Speech} & \textbf{BCI IV-2a} \\
\midrule
20\% & \rkfirst{+3.60} & +3.01 & \rkfirst{+1.62} & \rkfirst{+2.95} & \rkfirst{+1.55} \\
25\% & +3.51 & +2.99 & \rksecond{+1.61} & \rkthird{+2.89} & \rkthird{+1.53} \\
30\% & +3.49 & +3.03 & +1.58 & \rksecond{+2.91} & \rksecond{+1.54} \\
35\% & \rksecond{+3.57} & +3.00 & +1.58 & \rksecond{+2.91} & +1.50 \\
40\% & +3.52 & \rkthird{+3.05} & \rkthird{+1.60} & +2.84 & +1.08 \\
45\% & \rkthird{+3.55} & \rksecond{+3.11} & \rksecond{+1.61} & +2.85 & +1.11 \\
50\% & \rkthird{+3.55} & \rkfirst{+3.12} & +1.59 & +2.82 & +0.95 \\
\midrule
\multicolumn{6}{@{}c}{\textbf{(b) EEGNet}} \\
\midrule
\textbf{Ratio} & \textbf{TUEV} & \textbf{PhysioNet-MI} & \textbf{MODMA} & \textbf{Speech} & \textbf{BCI IV-2a} \\
\midrule
20\% & \rkfirst{+3.13} & \rkfirst{+2.14} & \rkfirst{+1.37} & \rkfirst{+2.16} & \rkfirst{+1.13} \\
25\% & \rkthird{+2.94} & +2.01 & \rkthird{+1.31} & \rkthird{+2.12} & \rksecond{+1.11} \\
30\% & \rksecond{+3.01} & +2.07 & +1.22 & +2.04 & \rkthird{+1.06} \\
35\% & +2.91 & \rkthird{+2.10} & +1.09 & \rksecond{+2.14} & +0.93 \\
40\% & +2.73 & +1.98 & +1.28 & +2.08 & +0.72 \\
45\% & +2.88 & \rksecond{+2.11} & \rksecond{+1.33} & +2.11 & +0.76 \\
50\% & +2.52 & +2.03 & +1.29 & +2.05 & +0.59 \\
\bottomrule
\end{tabular}
\caption{\textbf{Fine-grained augmentation-ratio sweeps.} Values are $\Delta\mathrm{Acc}$ in percentage points ($\uparrow$) from fixed-seed, fixed-update comparisons. Both backbones are evaluated on the same five datasets. The top three distinct reported values within each dataset and backbone are highlighted; ties share a color.}
\label{tab:ratio_fine}
\end{table}

\myparagraph{Results.}
In the four-dataset sweep, the average gain is $+2.80$ points at $20\%$, $+2.77$ at $50\%$, and $+2.61$ at $100\%$ (Table~\ref{tab:ratio_coarse}). The finer CBraMod sweep shows a plateau: the five-dataset average is $+2.55$ at $20\%$ and approximately $+2.51$ from $25\%$ to $35\%$ (Table~\ref{tab:ratio_fine}). Dataset-level behavior is not identical: PhysioNet-MI is numerically highest at $50\%$, whereas BCI IV-2a decreases from $+1.55$ at $20\%$ to $+0.95$ at $50\%$. With EEGNet, every tested ratio remains beneficial on every dataset, and $20\%$ gives the largest reported gain in each of the five columns. We retain $20\%$ as an efficiency-oriented default: moving to $50\%$ requires $2.5\times$ as many generated samples without a consistent utility gain. These sweeps do not establish a statistically optimal or universally transferable augmentation ratio.

\clearpage

\section{Loss Function Ablation}
\label{app:loss}

\subsection{Loss Shape under Detached Adaptive Weighting}
\label{app:loss_gradient_revision}
We compare regression losses while retaining the MFF architecture, bootstrap targets, training schedule, and adaptive-weighting rule. For residual $e_j$ at coordinate $j$ and $D$ signal coordinates, let $\ell_\rho=D^{-1}\sum_j\rho(e_j)$. The per-example, per-head weighted loss has derivative
\begin{equation}
\begin{aligned}
\frac{\partial\mathcal L_\rho}{\partial e_j}=\frac{\rho^{\prime}(e_j)}{D\,\operatorname{sg}[\ell_\rho+10^{-2}]}.
\end{aligned}
\label{eq:loss_gradient_revision}
\end{equation}
For Huber loss with $\delta=1$, the base derivative is $e$ for $|e|\leq1$ and $\operatorname{sign}(e)$ outside this region. Exact $\ell_1$ uses $\operatorname{sign}(e)$ for every nonzero residual. Within an example and head, residual magnitudes $0.01$ and $1$ therefore receive derivative magnitudes in a $1{:}100$ ratio under Huber and a $1{:}1$ ratio under $\ell_1$. The detached sample weight preserves these coordinatewise ratios. This distinction motivates examining sensitivity to small residuals alongside robustness to large errors.
\subsection{Matched Cross-Task and Threshold Controls}
\label{app:loss_controls_revision}
\begin{table}[htbp]
\centering
\small
\setlength{\tabcolsep}{4pt}
\renewcommand{\arraystretch}{1.12}
\begingroup
\begin{tabular}{llrr}
\toprule
Dataset & Loss & TS-FID $\downarrow$ & Hjorth comp. $\downarrow$ \\
\midrule
TUEV & Huber ($\delta$ = 1) & 223.24 & 1.738 \\
TUEV & Exact L1 & 80.28 & 0.806 \\
BCI IV-2a & Huber ($\delta$ = 1) & 1108.46 & 1.993 \\
BCI IV-2a & Exact L1 & 993.22 & 0.579 \\
ISRUC & Huber ($\delta$ = 1) & 835.61 & 2.004 \\
ISRUC & Exact L1 & 639.45 & 0.884 \\
\bottomrule
\end{tabular}
\endgroup
\caption{Huber and exact $\ell_1$ under matched MFF settings. Hjorth comp. denotes the Wasserstein-1 distance of Hjorth complexity. Residuals and thresholds use the scaled training space.}
\label{tab:loss_cross_task_revision}
\end{table}
Exact $\ell_1$ gives lower TS-FID and Hjorth-complexity distances than Huber with $\delta=1$ on TUEV, BCI IV-2a, and ISRUC. On TUEV, we additionally use normalized Huber $H_{0.1}(e)/0.1$, which narrows the quadratic region tenfold while keeping the tail derivative magnitude equal to one.
\begin{table}[htbp]
\centering
\small
\setlength{\tabcolsep}{4pt}
\renewcommand{\arraystretch}{1.12}
\begingroup
\begin{tabular}{lrr}
\toprule
Loss on TUEV & TS-FID $\downarrow$ & Hjorth comp. $\downarrow$ \\
\midrule
Squared L2 & 358.49 & 2.918 \\
Huber ($\delta$ = 1) & 223.24 & 1.738 \\
Norm. Huber ($\delta$ = 0.1) & 284.35 & 1.883 \\
Exact L1 & 80.28 & 0.806 \\
\bottomrule
\end{tabular}
\endgroup
\caption{Loss-shape controls with the MFF bootstrap objective fixed. The squared-$\ell_2$ row replaces the regression loss in MFF. Original MeanFlow with both endpoint inputs is compared separately in Appendix~\ref{app:endpoint_revision}.}
\label{tab:loss_ablation}
\end{table}
Exact $\ell_1$ achieves TS-FID $80.28$, followed by Huber with $\delta=1$ ($223.24$) and normalized Huber with $\delta=0.1$ ($284.35$). Changing $\delta$ changes both the coordinate derivatives and the sample weights through $\ell_\rho+10^{-2}$. Thus, reducing the quadratic region alone does not improve the reported result; exact $\ell_1$ retains a constant base derivative magnitude for every nonzero residual. TUEV skewness KS is $0.412$, $0.248$, and $0.110$ for squared $\ell_2$, Huber with $\delta=1$, and exact $\ell_1$, respectively. Together, the gradient comparison and matched controls explain the distinct optimization behavior of the tested losses and establish the utility of exact $\ell_1$ in MFF.

\clearpage

\section{Class-Conditional Scalp Topographies Across 14 Datasets}
\label{app:topo_full}

\begin{figure*}[h]
  \centering
  \captionsetup[subfigure]{font=footnotesize, labelfont=bf,
                           justification=centering, singlelinecheck=false}

  \subcaptionbox{FACED\label{fig:topo-faced}}[\textwidth]
    {\includegraphics[width=\linewidth]{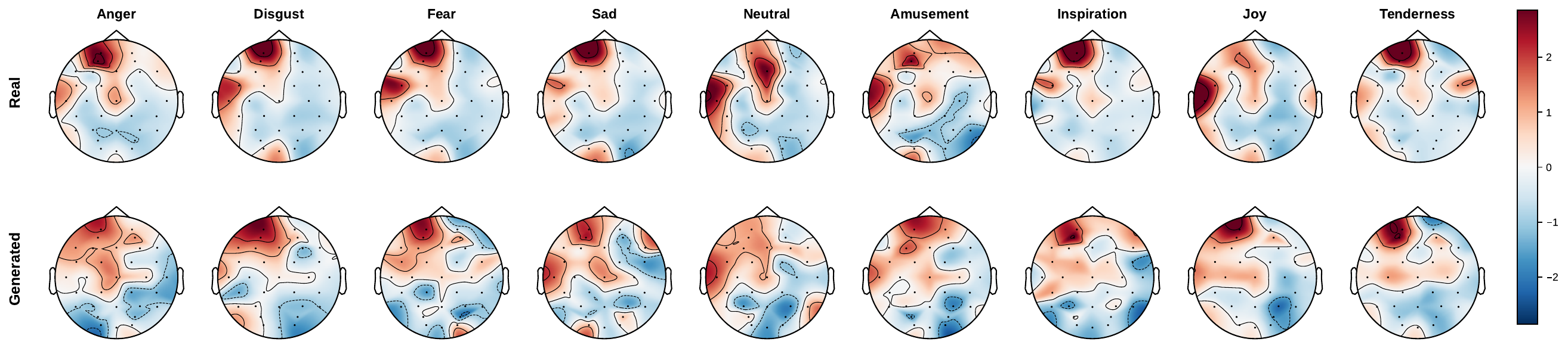}}\\[3pt]

  \subcaptionbox{TUEV\label{fig:topo-tuev}}[0.535\textwidth]
    {\includegraphics[width=\linewidth]{fig/topo/topo_TUEV.pdf}}\hfill
  \subcaptionbox{Speech\label{fig:topo-speech}}[0.455\textwidth]
    {\includegraphics[width=\linewidth]{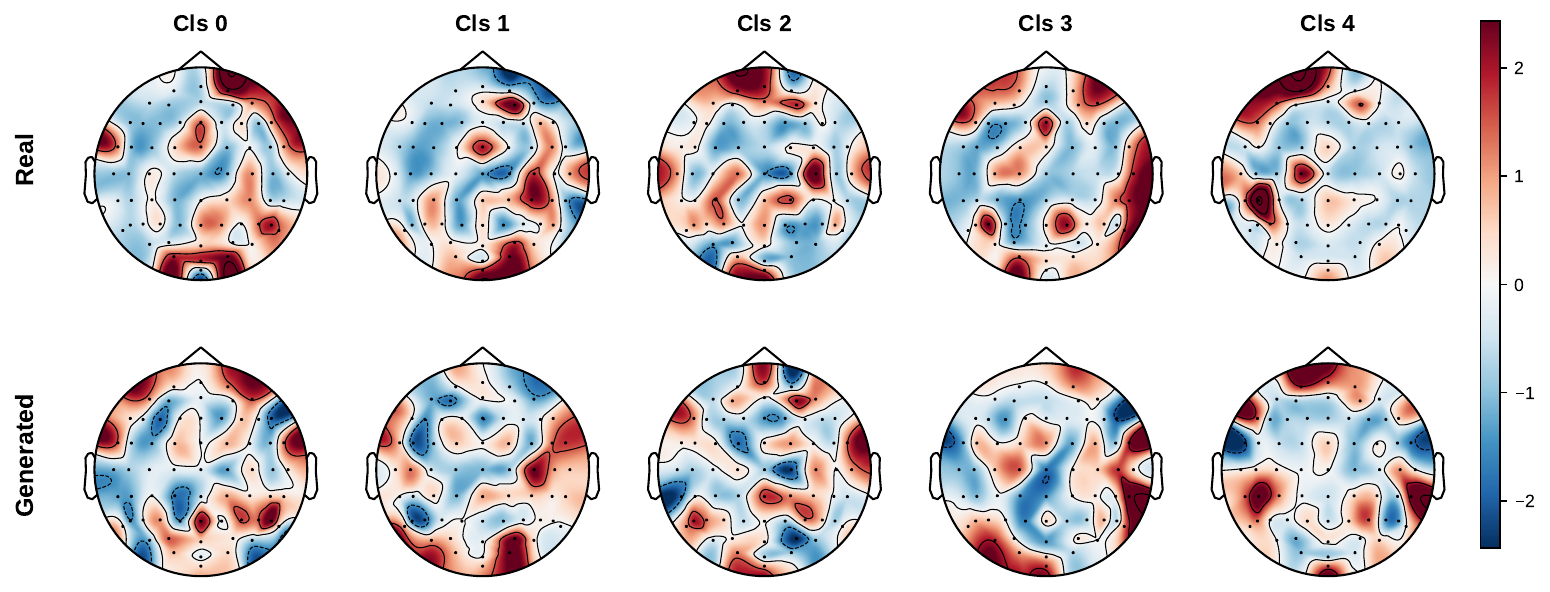}}\\[3pt]

  \subcaptionbox{PhysioNet-MI\label{fig:topo-physio}}[0.355\textwidth]
    {\includegraphics[width=\linewidth]{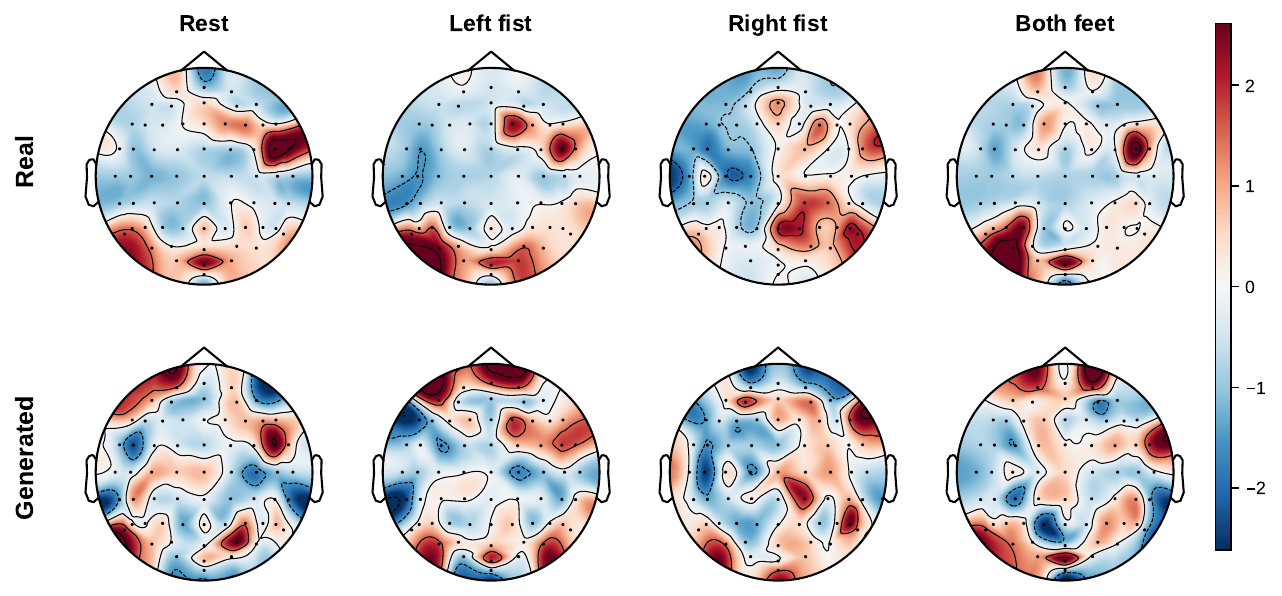}}\hfill
  \subcaptionbox{BCI IV-2a\label{fig:topo-bci}}[0.355\textwidth]
    {\includegraphics[width=\linewidth]{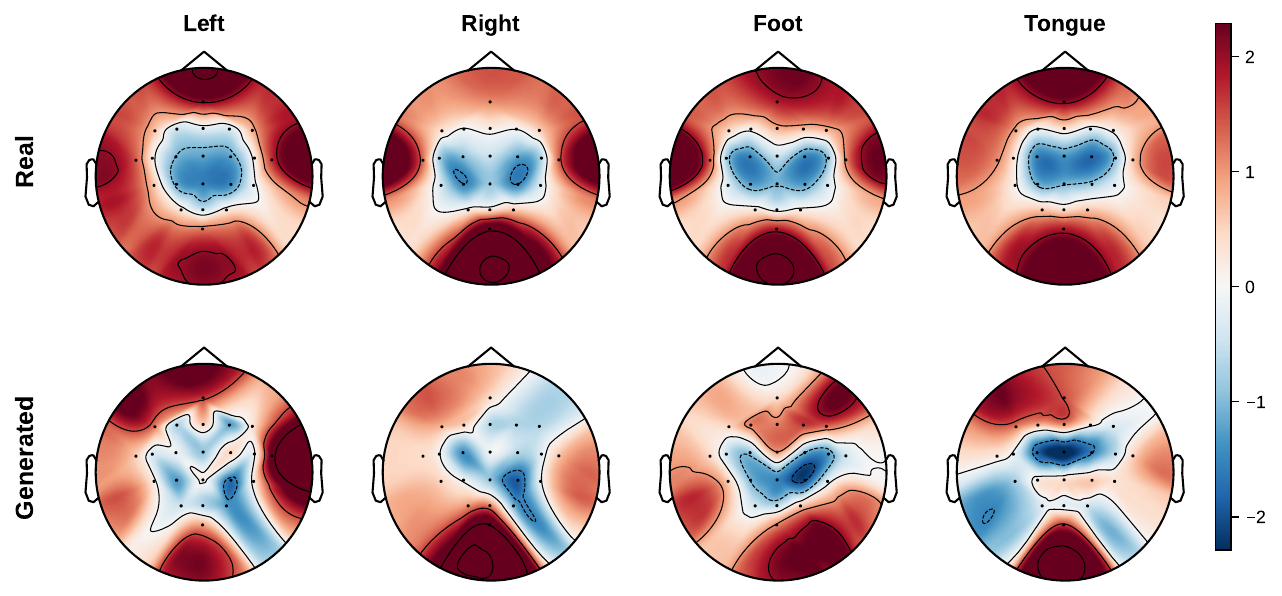}}\hfill
  \subcaptionbox{SEED\label{fig:topo-seed}}[0.275\textwidth]
    {\includegraphics[width=\linewidth]{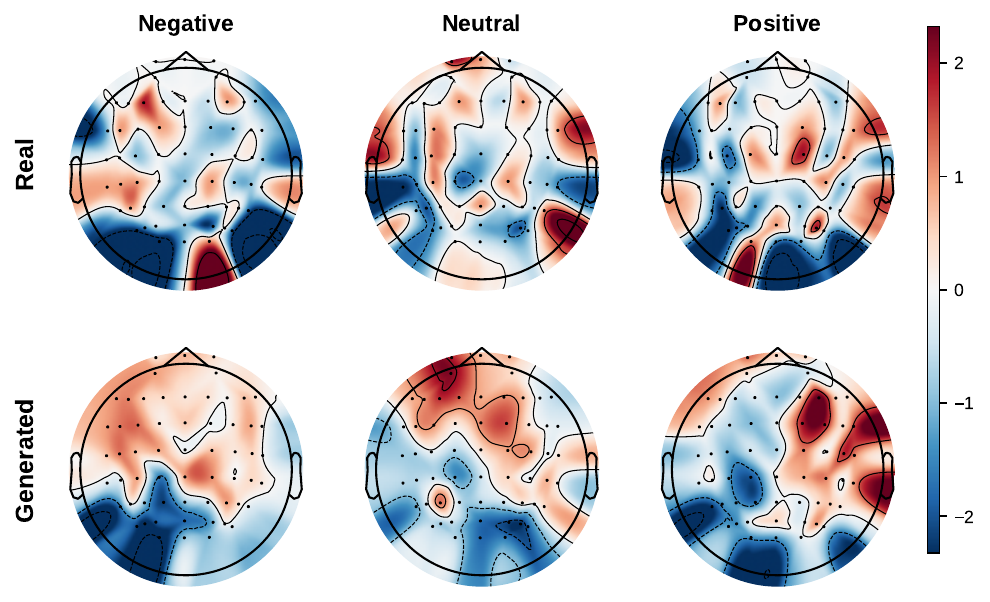}}

  \caption{\textbf{Real vs.\ generated EEG scalp topography on multi-class datasets.}
Each panel shows class-averaged topographies from real test samples (top row) and generated samples (bottom row), with one column per class.}
  \label{fig:topo-multiclass}
\end{figure*}

\begin{figure*}[!ht]
  \centering
  \captionsetup[subfigure]{font=footnotesize, labelfont=bf,
                           justification=centering, singlelinecheck=false}

  \subcaptionbox{TUSZ\label{fig:topo-tusz}}[0.245\textwidth]
    {\includegraphics[width=\linewidth]{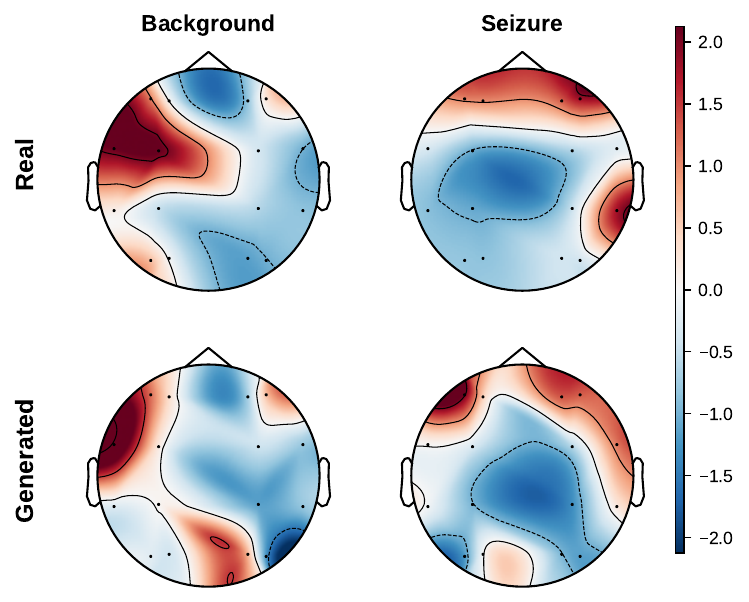}}\hfill
  \subcaptionbox{TUAB\label{fig:topo-tuab}}[0.245\textwidth]
    {\includegraphics[width=\linewidth]{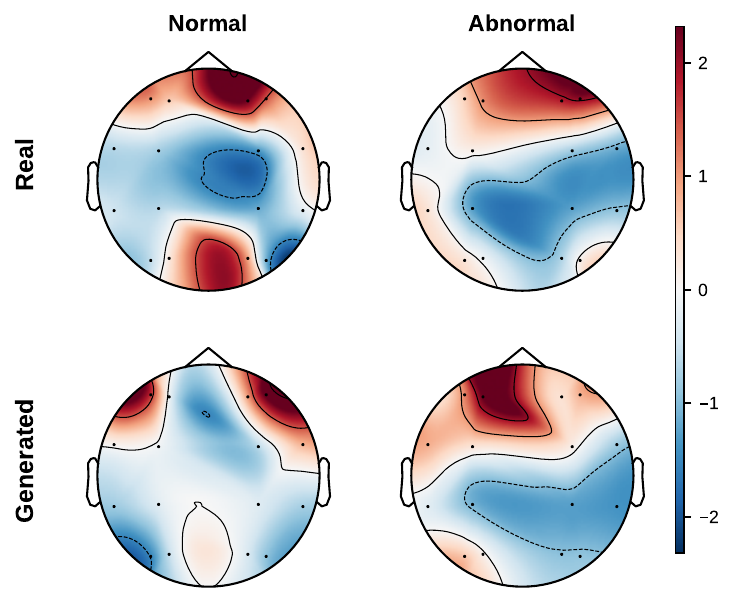}}\hfill
  \subcaptionbox{CHB-MIT\label{fig:topo-chbmit}}[0.245\textwidth]
    {\includegraphics[width=\linewidth]{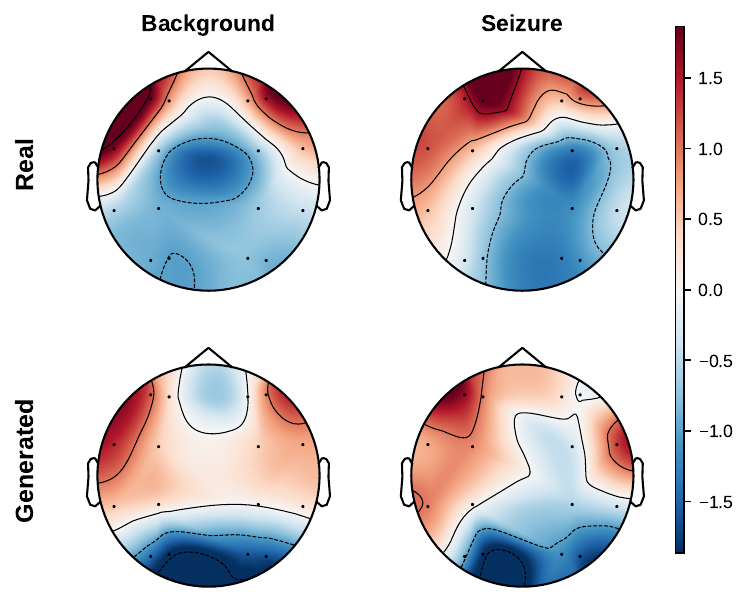}}\hfill
  \subcaptionbox{SHU-MI\label{fig:topo-shu}}[0.245\textwidth]
    {\includegraphics[width=\linewidth]{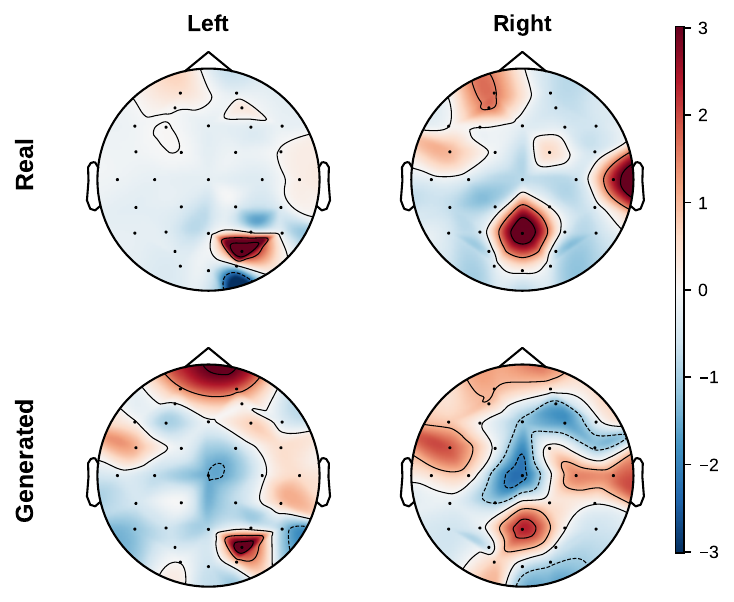}}\\[3pt]

  \subcaptionbox{Mumtaz\label{fig:topo-mumtaz}}[0.245\textwidth]
    {\includegraphics[width=\linewidth]{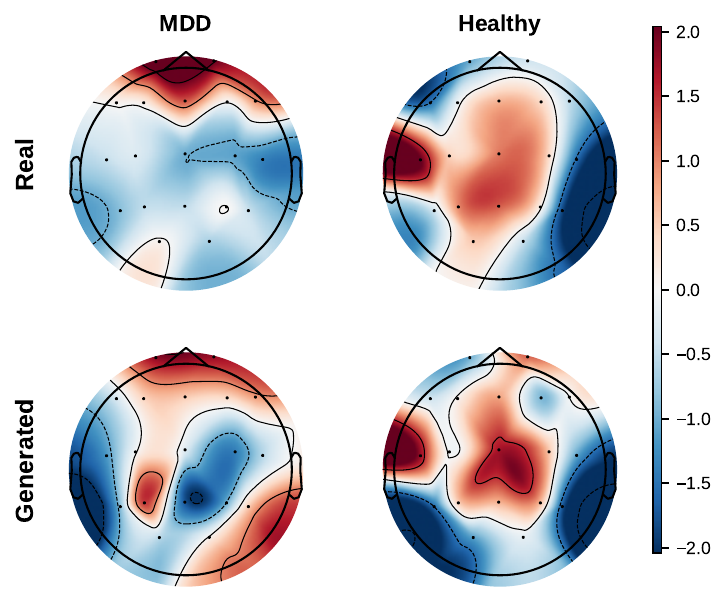}}\hfill
  \subcaptionbox{ISRUC\label{fig:topo-isruc}}[0.245\textwidth]
    {\includegraphics[width=\linewidth]{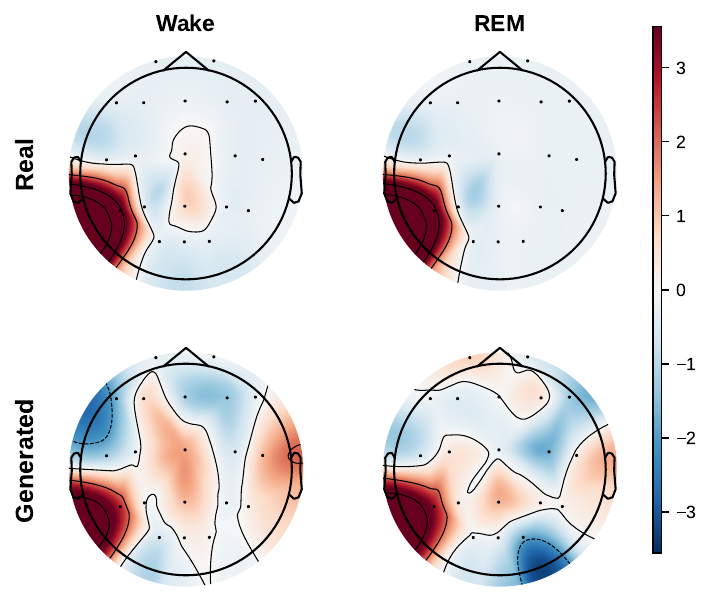}}\hfill
  \subcaptionbox{MODMA\label{fig:topo-modma}}[0.245\textwidth]
    {\includegraphics[width=\linewidth]{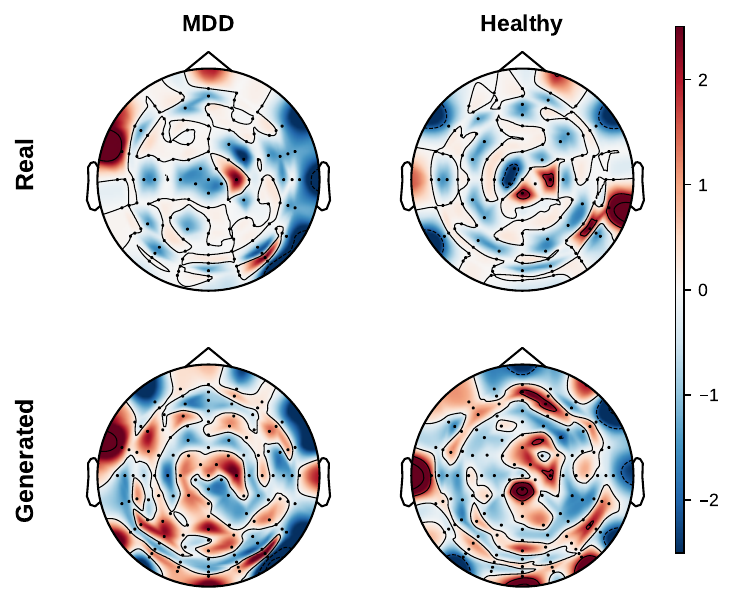}}\hfill
  \subcaptionbox{Stress\label{fig:topo-stress}}[0.245\textwidth]
    {\includegraphics[width=\linewidth]{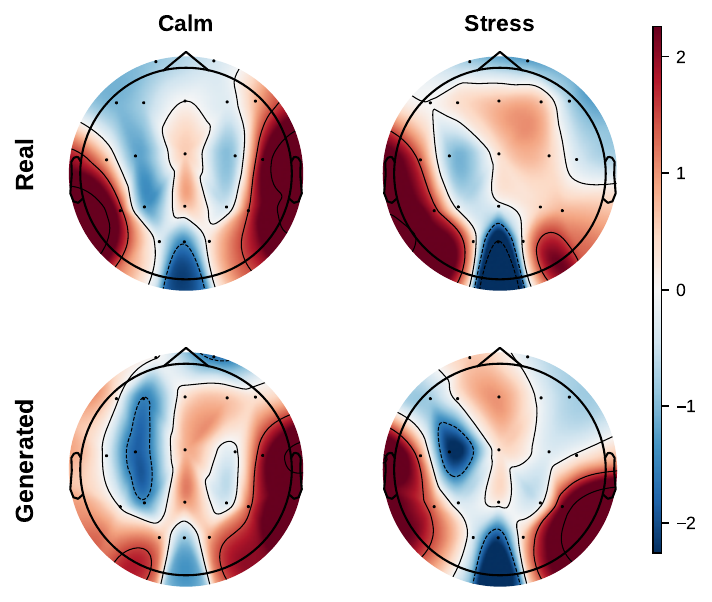}}

  \caption{\textbf{Real vs.\ generated EEG scalp topography on additional datasets.}
Each panel shows class-averaged topographies from real test samples (top row) and generated samples (bottom row), with one column per displayed class. ISRUC shows Wake and REM.}
  \label{fig:topo-binary}
\end{figure*}

Figures~\ref{fig:topo-multiclass} and~\ref{fig:topo-binary} show class-conditional scalp topographies across all 14 datasets.
In each panel, the top row shows class-averaged topographies from real test samples, and the bottom row shows the corresponding averages from MFF-generated samples. 
For each dataset, we train the same MFF configuration separately, using class labels as the only conditioning signal. 
The model does not receive physical electrode coordinates as input; it produces signals in the fixed channel order of each dataset, with channel-index positional embeddings used by the channel branch, and the resulting channels are projected to the corresponding montage only at evaluation time.

Across datasets, MFF recovers the coarse class-distinguishing spatial structure of real EEG. Examples include the central focus of SPSW and the frontal arc of EYEM in TUEV, the anterior--posterior gradient of the abnormal class in TUAB, the lateralized focus of seizure segments in TUSZ, the bilateral frontal positivity in CHB-MIT, and the broadly distributed activity in MODMA. The consistency of these patterns indicates that MFF learns montage-specific channel organization from the training distribution through its global channel-communication mechanism, even without explicit 2-D electrode coordinates.

Two trends are visible across datasets. Datasets whose labels depend mainly on coarse spatial contrasts, such as the binary neurology datasets and the MDD-versus-healthy comparisons, are reproduced most cleanly: the dominant class signature is largely preserved with little visible distortion. Datasets whose labels depend on subtler within-region differences, such as the four-class motor imagery datasets and the multi-class emotion datasets, retain the overall spatial envelope but with lower fidelity in finer focal structure. 
These topographic comparisons reveal dataset-specific differences in spatial fidelity and complement the downstream utility results in Sec.~\ref{sec:downstream}.
The same model configuration handles channel counts ranging from 6 (ISRUC) to 128 (MODMA), with only the dataset-specific output shape changing. Quantitative fidelity of the corresponding correlation matrices and log-PSD representations is reported in Appendix~\ref{app:topo_quant}.

\clearpage
\newpage

\section{Quantitative Topographic and Spectral Fidelity}
\label{app:topo_quant}

We complement the class-conditional scalp topographies in Appendix~\ref{app:topo_full} with dataset-level quantitative comparisons. Table~\ref{tab:topo_quant} reports three metrics computed between MFF-generated and official held-out real EEG on each dataset: two metrics on the channel correlation matrix, which measure cross-channel structure, and one metric on the per-channel log-PSD matrix, which measures spectral structure.

\myparagraph{Metrics.}
For each class, we compute the class-mean channel correlation matrix $R \in \mathbb{R}^{C \times C}$ and the class-mean per-channel log-PSD matrix $P \in \mathbb{R}^{C \times F}$ (Welch estimator) from real and generated samples separately. We then report: (1) \textbf{Corr-Cos} and \textbf{Corr-r}, the cosine similarity and Pearson correlation between the flattened off-diagonal entries of $R^{\text{real}}$ and $R^{\text{gen}}$. Removing the diagonal isolates inter-channel coupling and avoids the trivial unit entries. (2) \textbf{PSD-Cos}, the cosine similarity between $P^{\text{real}}$ and $P^{\text{gen}}$, which measures how well channel-wise spectral profiles match across frequencies. For each dataset, we average these metrics over classes using the official held-out real samples and a matched number of generated samples.

\begin{table*}[h]
\centering
\small
\begin{tabular}{lccc}
\toprule
Dataset & Corr-Cos $\uparrow$ & Corr-r $\uparrow$ & PSD-Cos $\uparrow$ \\
\midrule
TUAB         & 0.880 & 0.894 & 0.986 \\
TUEV         & 0.988 & 0.979 & 0.975 \\
TUSZ         & 0.990 & 0.983 & 0.975 \\
CHB-MIT      & 0.819 & 0.834 & 0.953 \\
PhysioNet-MI & 0.205 & 0.323 & 0.860 \\
BCI IV-2a    & 0.239 & 0.440 & 0.883 \\
SHU-MI       & 0.684 & 0.592 & 0.998 \\
FACED        & 0.356 & 0.465 & 0.876 \\
SEED         & 0.929 & 0.891 & 0.990 \\
Mumtaz       & 0.882 & 0.515 & 0.902 \\
MODMA        & 0.876 & 0.266 & 0.987 \\
Speech       & 0.751 & 0.271 & 0.989 \\
ISRUC        & 0.773 & 0.748 & 0.975 \\
Stress       & 0.836 & 0.459 & 0.907 \\
\midrule
Average      & 0.729 & 0.619 & 0.947 \\
\bottomrule
\end{tabular}
\caption{\textbf{Correlation-matrix and spectral fidelity across 14 datasets.} For each dataset, we compute class-mean channel correlation matrices and per-channel log-PSD matrices from held-out real samples and an equal number of generated samples. Corr-Cos and Corr-r are computed on the off-diagonal entries of the correlation matrix; PSD-Cos is computed on the class-mean log-PSD matrix.}
\label{tab:topo_quant}
\end{table*}

Table~\ref{tab:topo_quant} shows that spectral fidelity is uniformly strong. PSD-Cos is at least $0.86$ on every dataset and $0.95$ on 9 of the 14 datasets, with an average of $0.947$. This indicates that MFF matches the channel-wise spectral profile of real EEG not only on clinical corpora but also on motor imagery, emotion, and cognition datasets.

Correlation-matrix fidelity depends more strongly on the granularity of spatial structure. The highest values appear on datasets whose class structure is governed by coarse spatial organization: the four neurology datasets all achieve Corr-Cos $\ge 0.819$, and SEED, Mumtaz, MODMA, Stress, and ISRUC also remain high. TUEV and TUSZ are especially close to real EEG under this metric, with Corr-Cos near $0.99$. By contrast, PhysioNet-MI ($0.205$), BCI IV-2a ($0.239$), and FACED ($0.356$) are substantially lower, while SHU-MI is intermediate at $0.684$. 
On these datasets, the gap between spectral and correlation fidelity identifies inter-channel dependence as a remaining challenge for accurate EEG generation.
Even in these cases, PSD-Cos remains high, suggesting that the remaining gap lies primarily in fine inter-channel coupling rather than in overall spectral shape.

\newpage

\subsection{Physiologically Relevant Signal Structure}
\label{app:physiological_metrics}

We complement correlation-matrix and PSD fidelity with three measurements: relative band-power distance over the delta, theta, alpha, beta, and gamma bands; correlation between real and generated class-conditional phase-locking-value (PLV) matrices; and spatial correlation between class-conditional mu/beta event-related desynchronization (ERD) maps. Band-power and PLV results are averaged over TUEV, BCI IV-2a, ISRUC, and MODMA. ERD is evaluated on BCI IV-2a relative to its pre-cue baseline. Each comparison uses equally sized generated and held-out real sets. A real--real reference is obtained by averaging five random equal splits of the held-out data.

\begin{table}[htbp]
\centering
\small
\setlength{\tabcolsep}{6pt}
\renewcommand{\arraystretch}{1.15}
\begin{tabular}{lrrr}
\toprule
\textbf{Method} & \shortstack{\textbf{Band-power}\\\textbf{distance} $\downarrow$} & \shortstack{\textbf{PLV-matrix}\\\textbf{correlation} $\uparrow$} & \shortstack{\textbf{Mu/beta ERD}\\\textbf{correlation} $\uparrow$} \\
\midrule
EEG-GAN & \rkthird{0.156} & \rkthird{0.427} & \rkthird{0.378} \\
GPT2MEG & \rksecond{0.102} & \rksecond{0.626} & \rksecond{0.514} \\
MFF & \rkfirst{0.032} & \rkfirst{0.829} & \rkfirst{0.798} \\
\midrule
Real split vs. real split & 0.021 & 0.913 & 0.887 \\
\bottomrule
\end{tabular}
\caption{\textbf{Physiologically relevant structure in generated EEG.} Band-power and PLV results are four-dataset averages; ERD is evaluated only on BCI IV-2a. The real--real row is a finite-sample reference, not another generator or a formal bound. Ranking highlights compare only the three evaluated generators.}
\label{tab:physiological_metrics}
\end{table}

MFF gives the lowest band-power distance ($0.032$) and the highest PLV-matrix and ERD-map correlations ($0.829$ and $0.798$) among the evaluated generators. The real--real reference remains closer under all three measurements ($0.021$, $0.913$, and $0.887$). These results support preservation of the measured spectral, phase, and event-related spatial structure beyond the statistics in Sec.~\ref{sec:stat}. They do not establish full physiological equivalence or preservation of neural properties not tested by these metrics.

\clearpage

\section{Waveform Visualization on TUEV}
\label{app:tuev_waveform}

\begin{figure}[ht]
    \centering
    \includegraphics[width=\linewidth]{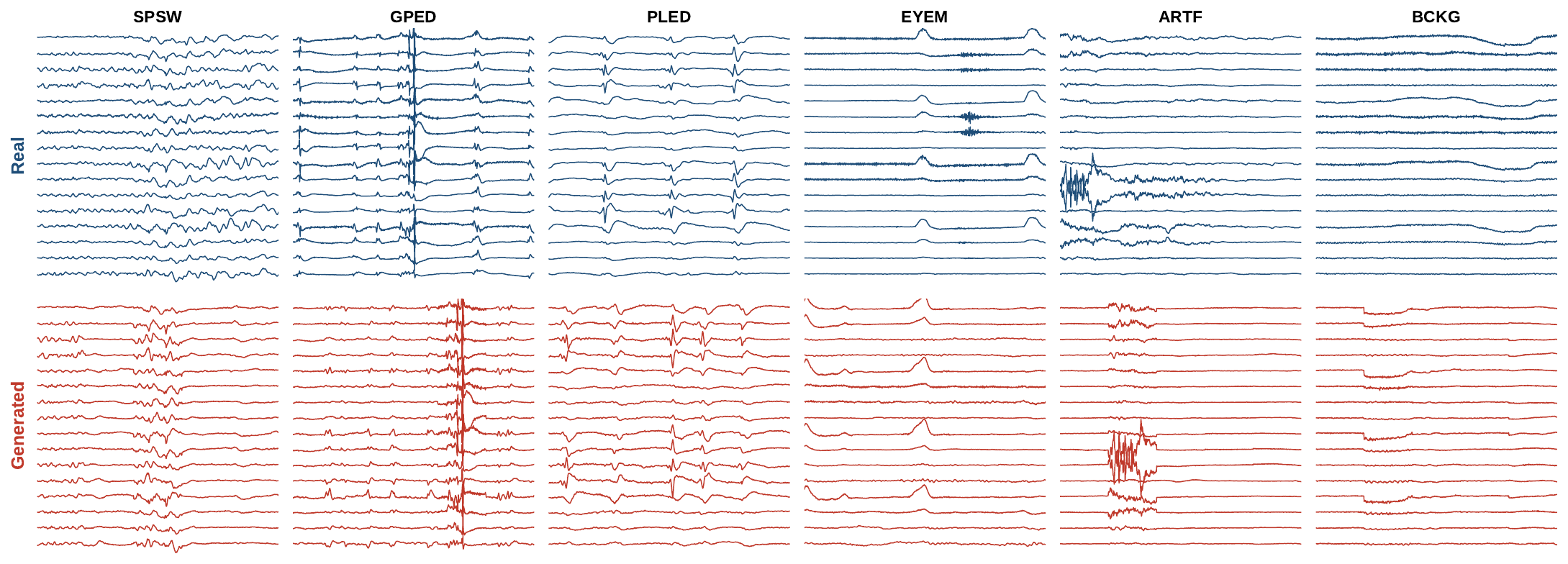}
    \caption{
    \textbf{Single-trial waveform examples on TUEV.}
    For each TUEV event class, we show stacked multi-channel waveforms from a real sample and an MFF-generated sample under the same preprocessing used in evaluation. Channels are vertically offset for visualization. The generated traces reproduce characteristic single-trial temporal morphology, including sharp-wave activity in SPSW, periodic discharge patterns in GPED and PLED, eye-movement deflections in EYEM, artifact-like transients in ARTF, and lower-amplitude background activity in BCKG. These examples complement the class-averaged scalp topographies by visualizing individual raw EEG morphology.
    }
    \label{fig:tuev_waveform}
\end{figure}

The class-averaged topographies in Appendix~\ref{app:topo_full} evaluate coarse spatial
organization, but they do not show the morphology of individual generated trials. We therefore visualize representative single-trial waveforms on TUEV in Fig.~\ref{fig:tuev_waveform}. We choose TUEV because it is a multi-class neurology dataset whose labels correspond to clinically interpretable event morphologies, making raw trace visualization meaningful at the single-trial level. 

\newpage

\section{Per-Channel Skewness Across 14 Datasets}
\label{app:skewness_full}

\begin{figure*}[htbp]
\centering

\begin{subfigure}{0.46\textwidth}
  \includegraphics[width=\linewidth]{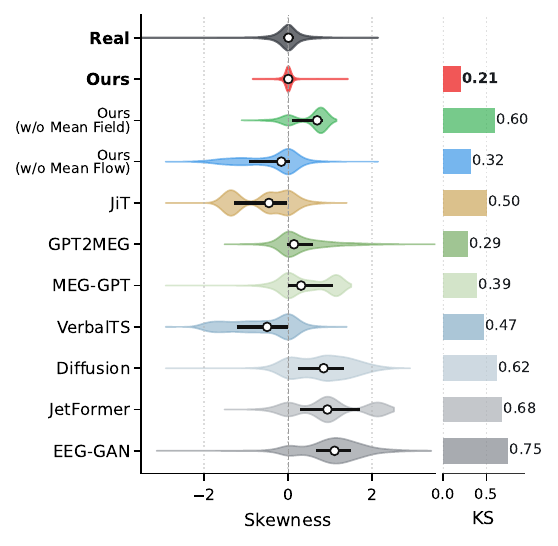}
  \caption{TUAB}
  \label{fig:skew_tuab}
\end{subfigure}\hfill
\begin{subfigure}{0.46\textwidth}
  \includegraphics[width=\linewidth]{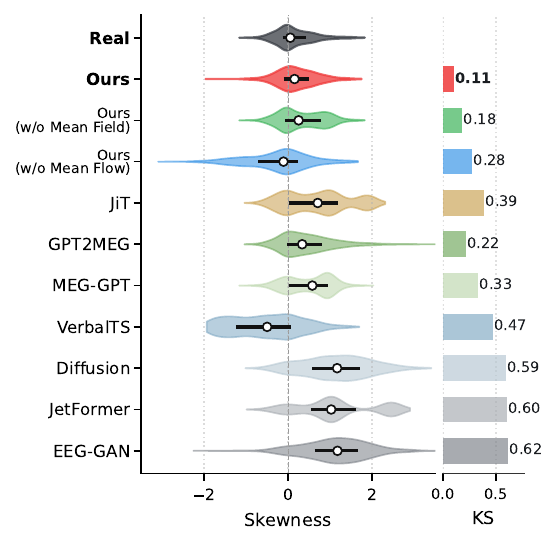}
  \caption{TUEV}
  \label{fig:skew_tuev}
\end{subfigure}
\vspace{2pt}

\begin{subfigure}{0.46\textwidth}
  \includegraphics[width=\linewidth]{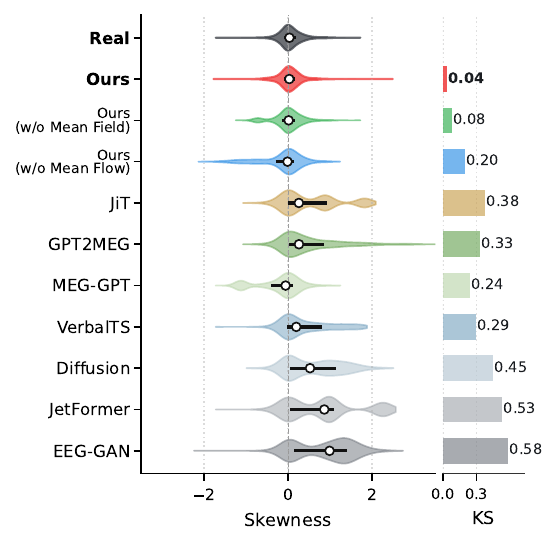}
  \caption{TUSZ}
  \label{fig:skew_tusz}
\end{subfigure}\hfill
\begin{subfigure}{0.46\textwidth}
  \includegraphics[width=\linewidth]{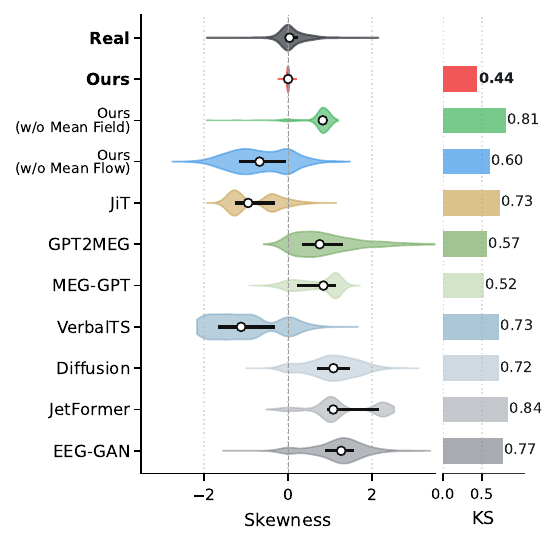}
  \caption{CHB-MIT}
  \label{fig:skew_chbmit}
\end{subfigure}
\vspace{2pt}

\begin{subfigure}{0.46\textwidth}
  \includegraphics[width=\linewidth]{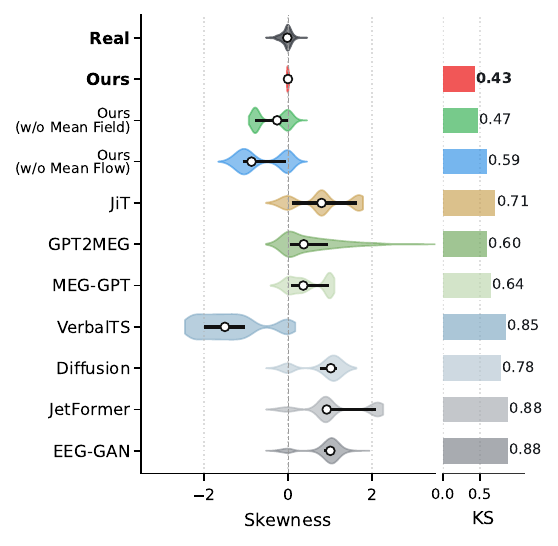}
  \caption{PhysioNet-MI}
  \label{fig:skew_physionet}
\end{subfigure}\hfill
\begin{subfigure}{0.46\textwidth}
  \includegraphics[width=\linewidth]{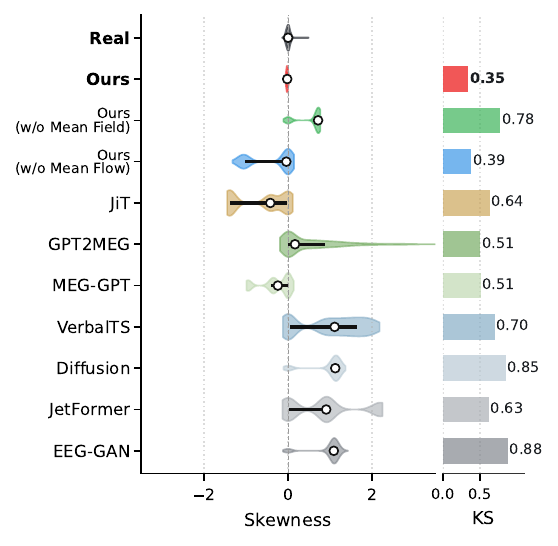}
  \caption{BCI IV-2a}
  \label{fig:skew_bciiv2a}
\end{subfigure}

\caption{Per-channel skewness distributions on Neurology and Motor Imagery datasets (part 1/3). Each panel shows skewness of generated signals from all methods alongside Real data (top), with the KS distance to Real annotated on the right. Lower KS indicates a closer match to the real distribution. 
\textbf{Ours} achieves the lowest KS on every dataset.
}
\label{fig:skewness_part1}
\end{figure*}

\begin{figure*}[htbp]
\centering

\begin{subfigure}{0.48\textwidth}
  \includegraphics[width=\linewidth]{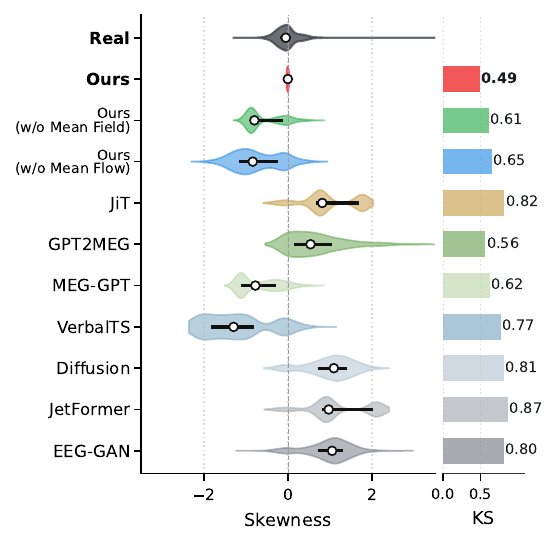}
  \caption{SHU-MI}
  \label{fig:skew_shumi}
\end{subfigure}\hfill
\begin{subfigure}{0.48\textwidth}
  \includegraphics[width=\linewidth]{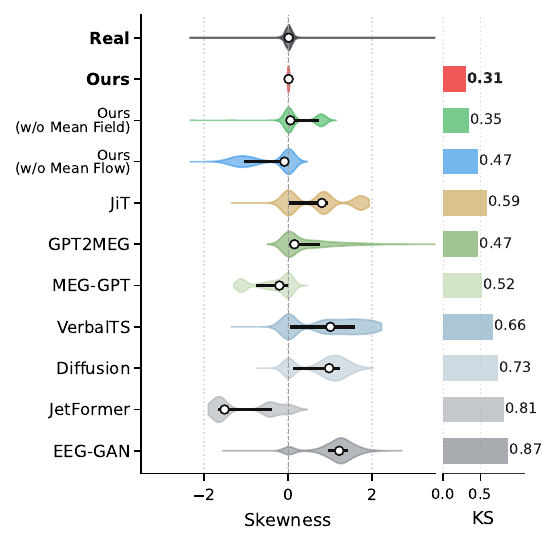}
  \caption{FACED}
  \label{fig:skew_faced}
\end{subfigure}
\vspace{2pt}

\begin{subfigure}{0.48\textwidth}
  \includegraphics[width=\linewidth]{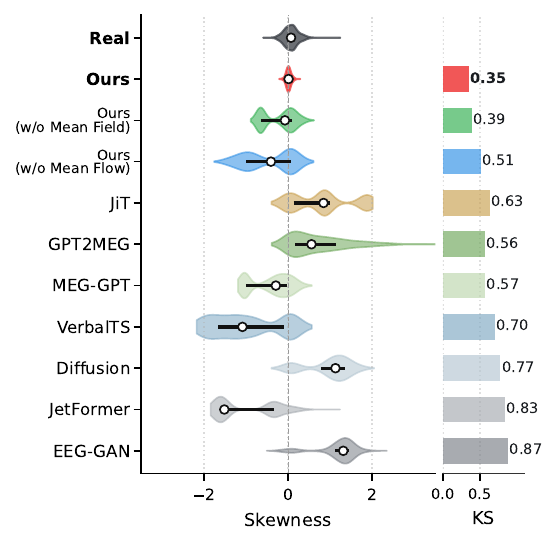}
  \caption{SEED}
  \label{fig:skew_seed}
\end{subfigure}\hfill
\begin{subfigure}{0.48\textwidth}
  \includegraphics[width=\linewidth]{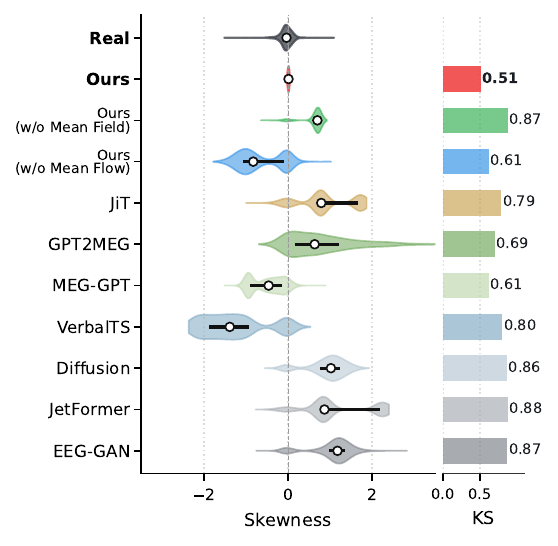}
  \caption{Mumtaz}
  \label{fig:skew_mumtaz}
\end{subfigure}

\caption{Per-channel skewness distributions on Motor Imagery and Emotion datasets (part 2/3). Each panel shows skewness of generated signals from all methods alongside Real data (top), with the KS distance to Real annotated on the right. Lower KS indicates a closer match to the real distribution. \textbf{Ours} achieves the lowest KS on every dataset.}
\label{fig:skewness_part2}
\end{figure*}

\begin{figure*}[htbp]
\centering

\begin{subfigure}{0.48\textwidth}
  \includegraphics[width=\linewidth]{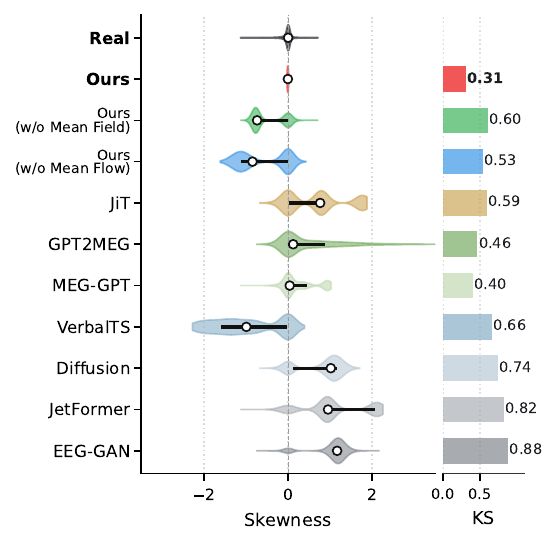}
  \caption{MODMA}
  \label{fig:skew_modma}
\end{subfigure}\hfill
\begin{subfigure}{0.48\textwidth}
  \includegraphics[width=\linewidth]{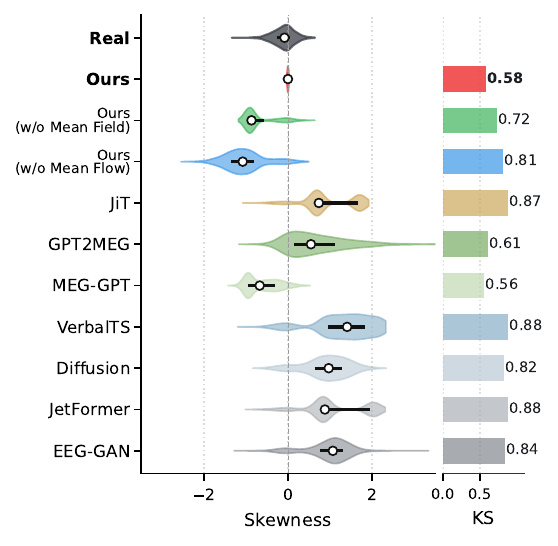}
  \caption{Speech}
  \label{fig:skew_speech}
\end{subfigure}
\vspace{2pt}

\begin{subfigure}{0.48\textwidth}
  \includegraphics[width=\linewidth]{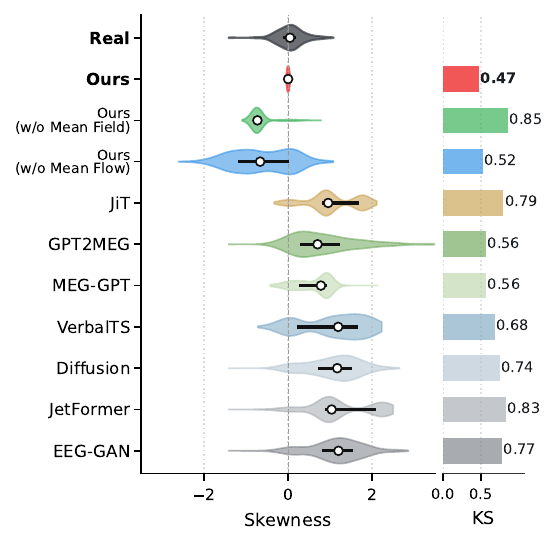}
  \caption{ISRUC}
  \label{fig:skew_isruc}
\end{subfigure}\hfill
\begin{subfigure}{0.48\textwidth}
  \includegraphics[width=\linewidth]{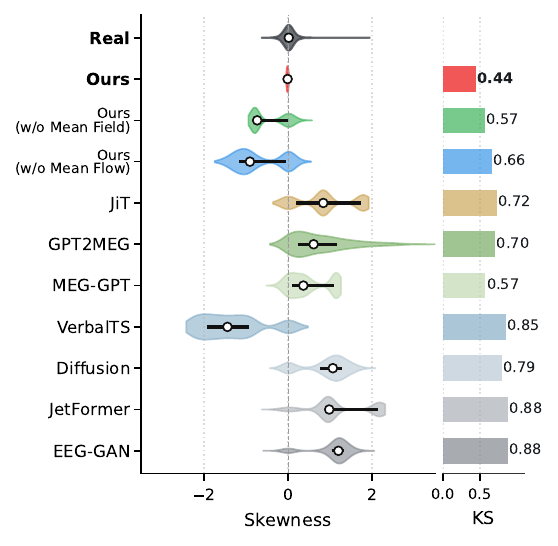}
  \caption{Stress}
  \label{fig:skew_stress}
\end{subfigure}

\caption{Per-channel skewness distributions on Emotion and Cognition datasets (part 3/3). Each panel shows skewness of generated signals from all methods alongside Real data (top), with the KS distance to Real annotated on the right. Lower KS indicates a closer match to the real distribution. \textbf{Ours} achieves the lowest KS on three of the four datasets shown and ranks second on Speech.}
\label{fig:skewness_part3}
\end{figure*}

Figures~\ref{fig:skewness_part1}, \ref{fig:skewness_part2} and \ref{fig:skewness_part3} show per-channel skewness distributions across all 14 datasets. Each panel compares real and generated EEG with violin plots and reports, in the rightmost column, the Kolmogorov--Smirnov distance from each method to the real skewness distribution. All values are computed under the same protocol as in the main text: skewness is measured channel-wise on bandpass-filtered single trials, with real and generated samples normalized independently by the median per-trial channel standard deviation.
Across the 14 datasets, MFF attains the lowest KS distance on 13 datasets, with values ranging from $0.04$ on TUSZ to $0.58$ on Speech. On Speech, MFF ranks second ($0.58$), behind MEG-GPT ($0.56$).

The baseline failure modes are also consistent across datasets and mirror the pattern highlighted on TUEV in the main text. 
Methods such as VerbalTS and MEG-GPT tend to produce overly narrow per-channel skewness distributions concentrated near zero or mildly negative values~\cite{you2020contextualized,you2020towards,you2022end,you2021knowledge,chen2021self,liu2021aligning,you2021mrd}.
Methods such as Diffusion, JetFormer, and EEG-GAN under-represent the negative tail and shift the distribution toward positive skew. MFF comes closest to the real distribution in support, center, and spread. The two ablations retain part of this shape, but with broader or shifted distributions, consistent with the complementary roles of mean-field token coupling and the average-velocity objective discussed in Sec.~\ref{sec:ablation}.

\newpage

\section{Hjorth Parameters Across 14 Datasets}
\label{app:hjorth_full}

Table~\ref{tab:hjorth_appendix} extends the representative four-dataset comparison in Table~\ref{tab:hjorth_main} to all 14 datasets. For each method, we report Wasserstein-1 distance to real EEG for the three Hjorth parameters under the same protocol used in the main text: Hjorth statistics are computed channel-wise on bandpass-filtered signals after real and generated trials are normalized independently by the median channel-wise temporal standard deviation, and the resulting values are pooled across trials and channels.

Across all 14 datasets and all three Hjorth parameters, MFF achieves the lowest distance to real EEG in every case. The two controlled ablations account for most of the second- and third-best results, and no external baseline matches MFF on any dataset--parameter pair. The conclusion from the main text therefore holds across task families and channel counts: under these signal-level summaries of temporal dynamics, MFF is consistently the closest to real EEG.

The margin over the strongest external baseline also depends on dataset structure, echoing the TS-FID pattern in Sec.~\ref{sec:fid}. On lower-variability settings such as TUAB, BCI~IV-2a, and MODMA, the gap is modest because strong baselines already capture much of the Hjorth structure. On datasets whose labels track global brain states or nonstationary events, such as TUEV, SEED, and FACED, the gap becomes much larger. On SEED, for example, MFF reduces the complexity distance to $1.037$, compared with $8.561$ for MEG-GPT, the strongest external baseline.

\begin{table*}[ht]
\centering
\setlength{\tabcolsep}{4pt}
\renewcommand{\arraystretch}{1.1}
\resizebox{\textwidth}{!}{%
\begin{tabular}{l l l cc cc cc cccc}
\toprule
\multirow{2}{*}{\textbf{Task}} & \multirow{2}{*}{\textbf{Dataset}} & \multirow{2}{*}{\textbf{Metric}}
 & \multicolumn{2}{c}{\textit{GAN \& AR}}
 & \multicolumn{2}{c}{\textit{Diffusion}}
 & \multicolumn{2}{c}{\textit{MEG Transfer}}
 & \multicolumn{4}{c}{\textit{Flow Matching}} \\
\cmidrule(lr){4-5}\cmidrule(lr){6-7}\cmidrule(lr){8-9}\cmidrule(lr){10-13}
 & & & EEG-GAN & JetFormer & Diffusion & VerbalTS & MEG-GPT & GPT2MEG & JiT & Ours (w/o Mean Flow) & Ours (w/o Mean Field) & \textbf{Ours} \\
\midrule
 \multirow{12}{*}{\textit{Neurology}}     & \multirow{3}{*}{TUAB}          & Act & 0.352 & 0.344 & 0.361 & 0.285 & \rkthird{0.264} & \rksecond{0.249} & 0.280 & 0.267 & 0.298 & \rkfirst{0.217} \\
                                          &                                & Mob & 0.440 & 0.467 & 0.433 & 0.346 & 0.345 & \rksecond{0.335} & 0.376 & \rkthird{0.339} & 0.361 & \rkfirst{0.288} \\
                                          &                                & Com & 3.259 & 3.343 & 3.278 & 2.630 & 2.520 & \rksecond{2.396} & 2.766 & \rkthird{2.435} & 2.739 & \rkfirst{2.064} \\
\cmidrule(lr){2-13}
                                          & \multirow{3}{*}{TUEV}          & Act & 1.113 & 1.175 & 1.169 & 1.091 & 0.950 & 0.935 & \rkthird{0.888} & 0.923 & \rksecond{0.443} & \rkfirst{0.134} \\
                                          &                                & Mob & 0.161 & 0.168 & 0.158 & 0.127 & 0.118 & \rkthird{0.108} & 0.129 & 0.135 & \rksecond{0.068} & \rkfirst{0.026} \\
                                          &                                & Com & 4.832 & 4.928 & 4.350 & 4.008 & 3.757 & \rkthird{3.390} & 3.960 & 3.671 & \rksecond{2.112} & \rkfirst{0.806} \\
\cmidrule(lr){2-13}
                                          & \multirow{3}{*}{TUSZ}          & Act & 0.780 & 0.800 & 0.693 & 0.627 & 0.554 & 0.699 & \rkthird{0.543} & 0.559 & \rksecond{0.441} & \rkfirst{0.193} \\
                                          &                                & Mob & 0.230 & 0.216 & 0.195 & \rkthird{0.156} & 0.164 & 0.182 & 0.159 & 0.162 & \rksecond{0.130} & \rkfirst{0.053} \\
                                          &                                & Com & 0.865 & 0.818 & 0.737 & \rkthird{0.618} & 0.665 & 0.713 & 0.691 & 0.633 & \rksecond{0.529} & \rkfirst{0.236} \\
\cmidrule(lr){2-13}
                                          & \multirow{3}{*}{CHB-MIT}       & Act & 0.653 & 0.643 & 0.640 & \rksecond{0.556} & 0.585 & 0.579 & 0.586 & \rkthird{0.572} & 0.592 & \rkfirst{0.536} \\
                                          &                                & Mob & 0.487 & 0.506 & 0.502 & 0.405 & \rksecond{0.383} & 0.424 & 0.436 & \rkthird{0.393} & 0.459 & \rkfirst{0.370} \\
                                          &                                & Com & 2.194 & 2.435 & 2.173 & 1.960 & \rksecond{1.898} & 2.012 & 2.022 & \rkthird{1.907} & 2.286 & \rkfirst{1.816} \\
\midrule
 \multirow{9}{*}{\textit{Motor Imagery}}  & \multirow{3}{*}{PhysioNet-MI}  & Act & 0.977 & 1.040 & 0.996 & 0.983 & 0.802 & 0.770 & 0.744 & \rkthird{0.742} & \rksecond{0.695} & \rkfirst{0.502} \\
                                          &                                & Mob & 0.695 & 0.715 & 0.653 & 0.593 & 0.524 & 0.503 & 0.539 & \rkthird{0.483} & \rksecond{0.419} & \rkfirst{0.288} \\
                                          &                                & Com & 2.707 & 2.626 & 2.677 & 2.415 & 2.042 & \rkthird{1.999} & 2.145 & 2.041 & \rksecond{1.879} & \rkfirst{1.379} \\
\cmidrule(lr){2-13}
                                          & \multirow{3}{*}{BCI IV-2a}     & Act & 0.217 & 0.219 & 0.236 & 0.216 & 0.218 & \rksecond{0.212} & 0.224 & 0.222 & \rkthird{0.214} & \rkfirst{0.202} \\
                                          &                                & Mob & 0.359 & 0.326 & 0.331 & 0.330 & 0.322 & \rksecond{0.313} & \rkthird{0.315} & 0.328 & 0.335 & \rkfirst{0.293} \\
                                          &                                & Com & 0.640 & 0.626 & 0.646 & 0.656 & 0.622 & \rkthird{0.615} & 0.620 & 0.630 & \rksecond{0.608} & \rkfirst{0.579} \\
\cmidrule(lr){2-13}
                                          & \multirow{3}{*}{SHU-MI}        & Act & 2.432 & 2.503 & 2.525 & 2.016 & \rkthird{1.838} & 1.953 & 1.852 & 2.095 & \rksecond{0.991} & \rkfirst{0.701} \\
                                          &                                & Mob & 0.953 & 0.940 & 0.856 & \rkthird{0.679} & 0.750 & 0.702 & 0.737 & 0.695 & \rksecond{0.358} & \rkfirst{0.259} \\
                                          &                                & Com & 7.420 & 6.547 & 6.727 & \rkthird{5.262} & 5.275 & 6.177 & 5.985 & 5.567 & \rksecond{3.067} & \rkfirst{2.385} \\
\midrule
 \multirow{12}{*}{\textit{Emotion}}       & \multirow{3}{*}{FACED}         & Act & 0.992 & 1.030 & 1.035 & 1.015 & 0.801 & 0.933 & \rkthird{0.779} & 0.824 & \rksecond{0.430} & \rkfirst{0.335} \\
                                          &                                & Mob & 0.806 & 0.883 & 0.823 & 0.721 & 0.642 & \rkthird{0.637} & 0.641 & 0.651 & \rksecond{0.267} & \rkfirst{0.188} \\
                                          &                                & Com & 3.359 & 3.333 & 3.281 & 3.130 & 2.706 & 2.809 & 2.965 & \rkthird{2.540} & \rksecond{1.346} & \rkfirst{1.111} \\
\cmidrule(lr){2-13}
                                          & \multirow{3}{*}{SEED}          & Act & 0.632 & 0.662 & 0.668 & 0.638 & 0.518 & 0.628 & \rkthird{0.494} & 0.531 & \rksecond{0.109} & \rkfirst{0.068} \\
                                          &                                & Mob & 1.860 & 1.881 & 1.812 & 1.516 & 1.312 & \rkthird{1.289} & 1.464 & 1.526 & \rksecond{0.267} & \rkfirst{0.161} \\
                                          &                                & Com & 10.826 & 10.577 & 9.441 & 9.721 & \rkthird{8.561} & 9.378 & 8.653 & 8.857 & \rksecond{1.678} & \rkfirst{1.037} \\
\cmidrule(lr){2-13}
                                          & \multirow{3}{*}{Mumtaz}        & Act & 0.449 & 0.422 & 0.418 & 0.327 & 0.339 & \rkthird{0.322} & 0.355 & \rksecond{0.319} & 0.359 & \rkfirst{0.304} \\
                                          &                                & Mob & 0.403 & 0.400 & 0.350 & 0.301 & 0.289 & \rkthird{0.279} & 0.311 & \rksecond{0.275} & 0.335 & \rkfirst{0.267} \\
                                          &                                & Com & 1.060 & 0.998 & 0.994 & 0.825 & 0.818 & \rkthird{0.786} & 0.815 & \rksecond{0.780} & 0.943 & \rkfirst{0.752} \\
\cmidrule(lr){2-13}
                                          & \multirow{3}{*}{MODMA}         & Act & 0.167 & 0.166 & 0.146 & 0.147 & \rksecond{0.103} & 0.113 & 0.122 & \rkthird{0.108} & 0.115 & \rkfirst{0.096} \\
                                          &                                & Mob & 0.398 & 0.440 & 0.394 & 0.405 & \rksecond{0.303} & \rkthird{0.305} & 0.328 & 0.312 & 0.323 & \rkfirst{0.280} \\
                                          &                                & Com & 2.036 & 2.117 & 1.954 & 1.899 & \rksecond{1.495} & \rkthird{1.540} & 1.653 & 1.591 & 1.708 & \rkfirst{1.427} \\
\midrule
 \multirow{9}{*}{\textit{Cognition}}      & \multirow{3}{*}{Speech}        & Act & 0.784 & 0.837 & 0.812 & 0.768 & 0.641 & 0.665 & \rkthird{0.618} & 0.633 & \rksecond{0.564} & \rkfirst{0.513} \\
                                          &                                & Mob & 0.800 & 0.827 & 0.783 & 0.636 & \rkthird{0.537} & \rksecond{0.529} & 0.608 & 0.573 & 0.555 & \rkfirst{0.430} \\
                                          &                                & Com & 7.439 & 7.635 & 7.082 & 5.662 & 5.202 & \rkthird{5.189} & 5.955 & \rksecond{5.084} & 5.236 & \rkfirst{4.214} \\
\cmidrule(lr){2-13}
                                          & \multirow{3}{*}{ISRUC}         & Act & 4.500 & 4.493 & 4.085 & 3.449 & 3.411 & \rkthird{3.270} & 3.338 & \rksecond{3.246} & 3.787 & \rkfirst{3.148} \\
                                          &                                & Mob & 0.462 & 0.446 & 0.411 & 0.339 & \rkthird{0.336} & \rksecond{0.333} & 0.353 & 0.346 & 0.360 & \rkfirst{0.315} \\
                                          &                                & Com & 1.190 & 1.177 & 1.115 & 0.943 & 0.957 & \rksecond{0.920} & 0.990 & \rkthird{0.942} & 1.046 & \rkfirst{0.884} \\
\cmidrule(lr){2-13}
                                          & \multirow{3}{*}{Stress}        & Act & 0.453 & 0.436 & 0.460 & 0.456 & \rkthird{0.321} & 0.362 & 0.343 & 0.347 & \rksecond{0.262} & \rkfirst{0.214} \\
                                          &                                & Mob & 0.643 & 0.647 & 0.652 & 0.562 & \rkthird{0.410} & 0.464 & 0.513 & 0.479 & \rksecond{0.334} & \rkfirst{0.275} \\
                                          &                                & Com & 1.434 & 1.426 & 1.322 & 1.392 & \rkthird{1.080} & 1.119 & 1.177 & 1.160 & \rksecond{0.921} & \rkfirst{0.724} \\
\bottomrule
\end{tabular}%
}
\caption{\textbf{Hjorth-parameter Wasserstein-1 distance ($\downarrow$) across 14 datasets.} All results are computed under the same evaluation protocol. \colorbox{c1!70!white}{\textbf{Best}}, \colorbox{c2!70!white}{\underline{second}}, and \colorbox{c3!70!white}{third} are highlighted.}
\label{tab:hjorth_appendix}
\end{table*}

\clearpage

\section{Additional Architecture and Objective Controls}
\label{app:extended_controls}

We extend the component ablations in Sec.~\ref{sec:ablation} with token-interaction replacements, directional controls, a field-width sweep, comparisons with other sampling formulations, and a controlled perturbation diagnostic. Unless a setting is explicitly varied, each comparison retains the corresponding dataset split and evaluation protocol. We report point estimates for the additional controlled experiments.

\subsection{Token Interaction and Spatial--Temporal Coupling}
\label{app:token_controls}

\myparagraph{Scope and controls.}
The temporal field is recomputed independently for each segment and network block. It couples temporal patches within one channel and one segment; the spatial field couples channels within one temporal patch. The temporal field is therefore shared over the current $1$--$30$-second segment, not an entire recording. To isolate the two directions, we replace the temporal or spatial mean-field sublayer with self-attention while retaining the other mean-field branch. The dual-axis layout, hidden dimension, depth, mean-flow objective, and training schedule remain unchanged. Replacing both directions gives Ours (w/o Mean Field).

We additionally replace the mean-field sublayers with MLP-Mixer-style token mixing on TUEV, keeping the dual-axis layout, hidden size, depth, objective, and training protocol fixed. Channel-only and time-only token-MLP variants provide additional axis-restricted controls. Table~\ref{tab:token_controls} combines these alternatives with the directional mean-field ablations.

\begin{table}[htbp]
\centering
\small
\setlength{\tabcolsep}{6pt}
\renewcommand{\arraystretch}{1.15}
\begin{tabular}{lrrr}
\toprule
\textbf{Variant} & \textbf{TS-FID} $\downarrow$ & \textbf{Hjorth Com.} $\downarrow$ & $\boldsymbol{\Delta\mathrm{Acc}}$ $\uparrow$ \\
\midrule
\multicolumn{4}{@{}l}{\textit{TUEV: 5-second segments}} \\
\midrule
Self-attention (w/o Mean Field) & 205.52 & 2.112 & +2.87 \\
MLP-Mixer replacement & 246.47 & 2.384 & +2.18 \\
Channel-only token MLP & 321.93 & 3.018 & +1.16 \\
Time-only token MLP & 277.61 & 2.897 & +1.29 \\
Spatial mean field only & \rksecond{132.41} & \rksecond{1.412} & \rksecond{+3.04} \\
Temporal mean field only & \rkthird{146.88} & \rkthird{1.784} & \rkthird{+2.91} \\
MFF (both mean fields) & \rkfirst{80.28} & \rkfirst{0.806} & \rkfirst{+3.60} \\
\midrule
\multicolumn{4}{@{}l}{\textit{ISRUC: 30-second segments}} \\
\midrule
Self-attention (w/o Mean Field) & 713.06 & \rkthird{1.046} & +1.18 \\
Spatial mean field only & \rkthird{701.39} & 1.223 & \rkthird{+1.72} \\
Temporal mean field only & \rksecond{676.85} & \rksecond{0.968} & \rksecond{+1.91} \\
MFF (both mean fields) & \rkfirst{639.45} & \rkfirst{0.884} & \rkfirst{+2.28} \\
\bottomrule
\end{tabular}
\caption{\textbf{Token-interaction and directional controls.} A single-axis mean-field variant uses self-attention in the other branch; it does not remove that branch. Hjorth Com. is Hjorth-complexity Wasserstein-1 distance, and $\Delta\mathrm{Acc}$ is CBraMod accuracy change in percentage points with $20\%$ augmentation. Rankings are computed separately within each dataset.}
\label{tab:token_controls}
\end{table}

\myparagraph{Results.}
On TUEV, MFF reduces TS-FID to $80.28$, compared with $205.52$ for self-attention and $246.47$ for the dual-axis MLP-Mixer replacement. Retaining only the spatial or temporal mean field gives intermediate TS-FID values of $132.41$ and $146.88$. On ISRUC, temporal-only coupling gives lower TS-FID than spatial-only coupling ($676.85$ versus $701.39$), while both fields reduce it further to $639.45$. The directional effects are dataset- and metric-dependent: on ISRUC, spatial-only coupling increases Hjorth-complexity distance from $1.046$ to $1.223$ relative to self-attention. Nevertheless, using both fields gives the best reported TS-FID, Hjorth-complexity distance, and downstream gain on both datasets. The result supports complementary spatial and temporal interactions, not a uniform improvement from every single-axis replacement.

\subsection{Field Dimensionality on High-Density EEG}
\label{app:field_dimension}

We vary the field dimension on $128$-channel MODMA while holding the hidden size, depth, training schedule, and evaluation protocol fixed. The tested dimensions are $D_{\mathrm{c}}\in\{96,192,384\}$, corresponding to $H/8$, $H/4$, and $H/2$ for $H=768$. Corr-Cos and Corr-r use the off-diagonal class-mean channel correlations defined in Appendix~\ref{app:topo_quant}.

\begin{table}[htbp]
\centering
\small
\setlength{\tabcolsep}{5pt}
\renewcommand{\arraystretch}{1.15}
\begin{tabular}{lrrrr}
\toprule
\textbf{Field dimension} & \textbf{TS-FID} $\downarrow$ & \textbf{Corr-Cos} $\uparrow$ & \textbf{Corr-r} $\uparrow$ & $\boldsymbol{\Delta\mathrm{Acc}}$ $\uparrow$ \\
\midrule
$96$ ($H/8$) & \rkthird{701.82} & \rkthird{0.754} & \rkthird{0.202} & \rkthird{+1.19} \\
$192$ ($H/4$, default) & \rkfirst{674.54} & \rkfirst{0.876} & \rkfirst{0.266} & \rkfirst{+1.62} \\
$384$ ($H/2$) & \rksecond{678.91} & \rksecond{0.868} & \rksecond{0.261} & \rksecond{+1.52} \\
\bottomrule
\end{tabular}
\caption{\textbf{Field-width ablation on 128-channel MODMA.} The default $D_{\mathrm{c}}=192$ gives the best point estimate under all four measurements. Accuracy changes are in percentage points with $20\%$ augmentation. Hidden size and depth are fixed; total parameter counts need not be identical when field width changes.}
\label{tab:field_dimension}
\end{table}

Reducing the field dimension to $96$ degrades all four metrics, while increasing it to $384$ does not improve the reported values. Within this dataset and tested width range, simply enlarging the field beyond $192$ does not improve the evaluated fidelity or utility. This is not a controlled scaling study over channel count, nor does it establish that fine-grained inter-channel structure is fully captured on arbitrary high-density EEG.

\subsection{Average-Velocity Training and Other Sampling Formulations}
\label{app:one_step_controls}

We compare MFF with standard flow matching (FM), a consistency model~\citep{song2023consistencymodels}, and EEG-GAN on TUEV. The compared methods use the same split, preprocessing, class conditioning, approximate $100$M-parameter scale, training budget, and evaluation. Standard FM retains mean-field coupling and is evaluated with either a single sampling step or $50$-step Heun integration. The consistency model enforces agreement between adjacent noise levels under a clean-endpoint boundary and generates a sample in one evaluation.

\begin{table}[htbp]
\centering
\small
\setlength{\tabcolsep}{6pt}
\renewcommand{\arraystretch}{1.15}
\begin{tabular}{lcrr}
\toprule
\textbf{Method} & \textbf{Steps} & \textbf{TS-FID} $\downarrow$ & $\boldsymbol{\Delta\mathrm{Acc}}$ $\uparrow$ \\
\midrule
EEG-GAN & 1 & 486.73 & +0.17 \\
Standard FM (one step) & 1 & 706.31 & +0.63 \\
Standard FM (Heun) & 50 & \rkthird{362.84} & \rkthird{+2.13} \\
Consistency model & 1 & \rksecond{227.48} & \rksecond{+2.72} \\
MFF & 1 & \rkfirst{80.28} & \rkfirst{+3.60} \\
\bottomrule
\end{tabular}
\caption{\textbf{Sampling-formulation comparisons on TUEV.} Standard FM retains the mean-field architecture. Steps denote sampling updates, not the number of network evaluations; a Heun update may require more than one evaluation. $\Delta\mathrm{Acc}$ is measured in percentage points using $20\%$ augmentation.}
\label{tab:one_step_controls}
\end{table}

Fifty-step Heun sampling improves standard FM over its one-step use, reducing TS-FID from $706.31$ to $362.84$. The consistency model further reduces it to $227.48$, but remains above MFF at $80.28$; downstream gains follow the same ordering. Since both consistency and EEG-GAN also support one-step generation, one-step sampling alone does not account for MFF's performance in these comparisons. The results support the evaluated MFF configuration, not a claim that flow matching is the only viable framework for one-step EEG generation. The separate loss ablation in Appendix~\ref{app:loss} also shows that the regression objective materially affects performance.

\subsection{Controlled Perturbation Accumulation}
\label{app:error_accumulation}

We test error retention in a valid $50$-step standard-FM sampler on TUEV, rather than recursively applying a model trained for one-step endpoint prediction. For paired random seeds and class labels, we store an unperturbed trajectory and inject the same sequence of zero-mean Gaussian signal-space perturbations after the sampling updates, with a cumulative signal-to-noise ratio of $20$\,dB. Periodic resets to the paired clean state control the maximum number of steps over which perturbations are retained. The model, time grid, number of network evaluations, initial states, and injected perturbations remain fixed.

We measure endpoint deviation from the paired clean sample as
\begin{equation}
    \mathrm{NRMSE}
    = \frac{\|x_{\mathrm{pert}}-x_{\mathrm{clean}}\|_2}
           {\|x_{\mathrm{clean}}\|_2}.
    \label{eq:perturbation_nrmse}
\end{equation}

\begin{table}[htbp]
\centering
\small
\setlength{\tabcolsep}{6pt}
\renewcommand{\arraystretch}{1.15}
\begin{tabular}{lcrr}
\toprule
\textbf{Condition} & \shortstack{\textbf{Retained}\\\textbf{horizon}} & \textbf{TS-FID} $\downarrow$ & \textbf{NRMSE} $\downarrow$ \\
\midrule
Clean standard FM & 0 & 362.84 & 0.000 \\
\midrule
Reset every step & 1 & \rkfirst{374.90} & \rkfirst{0.018} \\
Reset every 5 steps & 5 & \rksecond{401.37} & \rksecond{0.043} \\
Reset every 10 steps & 10 & \rkthird{432.85} & \rkthird{0.067} \\
No reset & 50 & 487.26 & 0.112 \\
\bottomrule
\end{tabular}
\caption{\textbf{Controlled perturbation accumulation in 50-step standard FM.} Horizon is measured in sampling steps. All perturbed conditions receive the same injected perturbation sequence; resetting changes how long perturbations remain in the evolving state. The clean condition is a reference without injected perturbations. Colors rank only the perturbed conditions within each metric.}
\label{tab:error_accumulation}
\end{table}

As the maximum retained horizon increases from $1$ to $50$ steps, TS-FID rises from $374.90$ to $487.26$ and endpoint NRMSE from $0.018$ to $0.112$. This behavior is consistent with cumulative perturbation retention during iterative sampling. It does not establish that acquisition noise is injected during ordinary generation, that errors are amplified rather than accumulated, or that this mechanism alone explains the clean-performance gap between standard FM and MFF.

\clearpage

\section{Sensitivity to Preprocessing}
\label{app:preprocessing_sensitivity}

\myparagraph{Matched-pipeline evaluation.}
We retrain MFF, EEG-GAN, Diffusion, and GPT2MEG independently under alternative preprocessing pipelines. On TUEV, we evaluate the default pipeline, $1$--$40$\,Hz band-pass filtering, common-average referencing (CAR), and band-pass filtering with CAR. On ISRUC and $128$-channel MODMA, we evaluate the default, band-pass, and band-pass-plus-CAR pipelines. For every dataset and setting, generated and held-out real EEG are compared under identical preprocessing. The data split, conditioning, training and generated-sample budgets, and evaluation protocol are otherwise held fixed.

For TUEV, we also evaluate $20\%$ MFF augmentation with pretrained CBraMod and randomly initialized EEGNet. Each real-only/augmented pair uses the same fixed seed, initialization, optimizer-update budget, and model-selection protocol. These are within-pipeline comparisons after retraining, not tests of a single fixed generator under an unseen preprocessing transformation.

\begin{table}[htbp]
\centering
\small
\setlength{\tabcolsep}{4pt}
\renewcommand{\arraystretch}{1.15}
\begin{tabular}{llrrrr}
\toprule
\multicolumn{6}{@{}l}{\textbf{(a) Generation fidelity: TS-FID $\downarrow$}} \\
\midrule
\textbf{Dataset} & \textbf{Preprocessing} & \textbf{EEG-GAN} & \textbf{Diffusion} & \textbf{GPT2MEG} & \textbf{MFF} \\
\midrule
TUEV & Default & 486.73 & \rkthird{454.12} & \rksecond{346.09} & \rkfirst{80.28} \\
 & Band-pass & 425.66 & \rkthird{411.03} & \rksecond{304.49} & \rkfirst{74.32} \\
 & CAR & 519.94 & \rkthird{481.29} & \rksecond{391.70} & \rkfirst{91.97} \\
 & Band-pass + CAR & 468.85 & \rkthird{463.12} & \rksecond{339.37} & \rkfirst{77.84} \\
\midrule
ISRUC & Default & 846.14 & \rkthird{791.06} & \rksecond{656.47} & \rkfirst{639.45} \\
 & Band-pass & 793.52 & \rkthird{742.68} & \rksecond{615.31} & \rkfirst{586.72} \\
 & Band-pass + CAR & 759.84 & \rkthird{708.53} & \rksecond{581.94} & \rkfirst{552.17} \\
\midrule
MODMA & Default & 924.73 & \rkthird{879.52} & \rksecond{714.87} & \rkfirst{674.54} \\
 & Band-pass & 861.35 & \rkthird{822.46} & \rksecond{665.72} & \rkfirst{623.81} \\
 & Band-pass + CAR & 812.67 & \rkthird{774.15} & \rksecond{621.08} & \rkfirst{574.36} \\
\bottomrule
\end{tabular}

\medskip
\begin{tabular}{@{}lrr@{}}
\toprule
\multicolumn{3}{@{}l}{\textbf{(b) TUEV downstream utility: $\Delta\mathrm{Acc}$ (pp) $\uparrow$}} \\
\midrule
\textbf{Preprocessing} & \textbf{CBraMod} & \textbf{EEGNet} \\
\midrule
Default & +3.60 & +3.13 \\
Band-pass & +3.66 & +2.97 \\
CAR & +3.05 & +2.56 \\
Band-pass + CAR & +3.59 & +3.32 \\
\bottomrule
\end{tabular}
\caption{\textbf{Sensitivity to matched preprocessing pipelines.} Band-pass denotes $1$--$40$\,Hz filtering. Panel (a) compares generators within each dataset--pipeline setting; ranking colors apply within rows. Panel (b) reports augmentation gains over the matching real-only classifier on TUEV. CAR-only and downstream comparisons are evaluated only on TUEV.}
\label{tab:preprocessing_sensitivity}
\end{table}

\myparagraph{Results.}
MFF gives the lowest TS-FID in all ten reported dataset--pipeline settings. On TUEV, its augmentation gains remain positive across all four pipelines, ranging from $+3.05$ to $+3.66$ points for CBraMod and from $+2.56$ to $+3.32$ points for EEGNet. Absolute TS-FID values should not be compared across preprocessing pipelines as if they measured an unchanged target distribution: filtering and rereferencing alter that distribution. The supported conclusion is that MFF retains its advantage over the evaluated generators within the tested matched settings, not that MFF is invariant to arbitrary preprocessing.

\clearpage
\section{Objective, Architecture, and Evaluation Clarifications}
\label{app:method_revision}
\subsection{Fixed-State Bootstrap and Endpoint Displacement}
\label{app:endpoint_revision}
MFF deploys $G_\theta(\epsilon,y)=\epsilon-\hat u_\theta(\epsilon,1,y)$ over the full interval $(1,0)$. Its training target is $u_{\mathrm{tgt}}=v_g-\operatorname{sg}[u_t-u_r]$, where $u_s=\hat u_\theta(z_t,s,y)$ queries the same state at scalar time $s$. Equation~\ref{eq:material-identity} characterizes ideal trajectory-average velocity and motivates this bootstrap. The sampled $r$ and guidance variables construct the target distribution fitted by the adaptively weighted $\ell_1$ objective in Eq.~\ref{eq:mff-loss}.
Half of the examples use $r=t$ and half use $r<t$. Guidance scales are log-uniform on $[1,7]$; $t_{\min}\sim\mathcal U(0,0.5)$ and $t_{\max}\sim\mathcal U(0.5,1)$. The effective scale is the sampled value inside the active interval and $1$ outside; the $r=t$ branch uses $[0,1]$. Label dropout with probability $0.1$ uses $y=\varnothing$ and $v_g=\epsilon-x$. The deployment scale is $1$, so no extra CFG is applied and the inference interval is inactive.
To examine the endpoint interpretation, we numerically integrate the auxiliary velocity head from the same initial noise at $t=1$ to $z_0^v$ at $t=0$. Define $d^v=\epsilon-z_0^v$, the numerical average velocity over this unit interval. Then
\begin{equation}
\begin{aligned}
G_\theta(\epsilon,y)-z_0^v=d^v-\hat u_\theta(\epsilon,1,y),\\ E_q=\frac{\mathbb E\|\hat q_\theta(\epsilon,1,y)-d^v\|_2}{\mathbb E\|d^v\|_2},\qquad q\in\{u,v\}.
\end{aligned}
\label{eq:displacement_revision}
\end{equation}
\begin{table}[htbp]
\centering
\small
\setlength{\tabcolsep}{4pt}
\renewcommand{\arraystretch}{1.12}
\begingroup
\begin{tabular}{lrr}
\toprule
Dataset & $u$-head error $\downarrow$ & $v$-head error $\downarrow$ \\
\midrule
TUEV & 0.13 & 0.34 \\
BCI IV-2a & 0.18 & 0.47 \\
ISRUC & 0.11 & 0.29 \\
\bottomrule
\end{tabular}
\endgroup
\caption{Displacement agreement with the integrated auxiliary-velocity reference. Both heads use the same initial noise and labels.}
\label{tab:displacement_revision}
\end{table}
The $u$-head gives lower displacement error on all three datasets than a single Euler step using the instantaneous $v$-head. The endpoint-error identity connects this diagnostic directly to the one-step sample.
We also evaluate original MeanFlow~\citep{geng2025meanflowsonestepgenerative} with both endpoint inputs, the full state/time Jacobian--vector product at fixed $r$, and adaptive MSE. Its $\ell_1$ variant changes only the regression loss. All rows use the corresponding dataset evaluation protocol and $20\%$ synthetic augmentation.
\begin{table}[htbp]
\centering
\small
\setlength{\tabcolsep}{4pt}
\renewcommand{\arraystretch}{1.12}
\begingroup
\resizebox{.5\linewidth}{!}{%
\begin{tabular}{lclll}
\toprule
Method & Steps & TUEV & BCI IV-2a & ISRUC \\
\midrule
Standard FM & 1 & 706.31 / +0.63 & 1534.88 / +0.56 & 782.19 / +1.28 \\
Standard FM & 50 & 362.84 / +2.13 & 1006.92 / +1.12 & 641.41 / +1.71 \\
MeanFlow & 1 & 348.94 / +2.28 & 1065.73 / +1.08 & 688.46 / +1.43 \\
MeanFlow + L1 & 1 & 123.46 / +3.02 & 1002.11 / +1.24 & 654.17 / +1.59 \\
MFF & 1 & 80.28 / +3.60 & 993.22 / +1.55 & 639.45 / +2.28 \\
\bottomrule
\end{tabular}%
}
\endgroup
\caption{Objective comparisons. Each dataset cell reports TS-FID $\downarrow$ / balanced-accuracy gain in percentage points $\uparrow$. Standard FM uses one-step sampling or 50-step Heun integration; steps count sampling updates. The MeanFlow rows use both endpoint inputs and the full material derivative.}
\label{tab:meanflow_revision}
\end{table}
Exact $\ell_1$ improves original MeanFlow on all three datasets. With the same loss, MFF retains lower TS-FID and larger augmentation gains. The objective comparison and displacement diagnostic jointly support the evaluated full-interval predictor.
\subsection{Conditional Dual-Axis Architecture and CoTAR}
\label{app:conditional_coupling_revision}
CoTAR~\citep{yu2026decentralized} supplies the aggregation--redistribution operator in Eqs.~\ref{eq:mfa-proj}--\ref{eq:mfa-coupling}. MFF organizes this operator over a full $C\times P$ grid, conditions field formation on noise time and class, and decodes dense waveform velocities. For condition $q=e_t(t)+e_y(y)$, define
\begin{equation}
\begin{aligned}
M_{j,q}(h)=(1+s_j(q))\odot\operatorname{LN}(h)+b_j(q),\qquad j\in\{s,t\},\\ m_p^s=\rho_s\!\left((M_{s,q}(h^s_{c,p}))_{c=1}^C\right),\qquad m_c^t=\rho_t\!\left((M_{t,q}(h^t_{c,p}))_{p=1}^P\right).
\end{aligned}
\label{eq:conditional_fields_revision}
\end{equation}
Here $\rho$ applies the projection and coordinatewise softmax-weighted pooling of Eqs.~\ref{eq:mfa-proj}--\ref{eq:mfa-field}. Each spatial block forms $P$ patch-specific fields over channels; each temporal block forms $C$ channel-specific fields over patches. Conditioning precedes pooling, making field content depend on the noise level and requested class.
\begin{equation}
\begin{aligned}
h^{s,+}_{c,p}=g_s(h^s_{c,p},m_p^s;q),\qquad h^{t,+}_{c,p}=g_t(h^t_{c,p},m_c^t;q),\\ g_j(h,m;q)=\mathcal F_{j,q}\!\left(h+\gamma_j(q)\odot\psi_j([M_{j,q}(h),m])\right).
\end{aligned}
\label{eq:conditional_update_revision}
\end{equation}
The map $\psi_j$ redistributes the field, while $\mathcal F_{j,q}$ applies a feed-forward residual with conditional normalization and gating. Aligned spatial and temporal outputs satisfy $F_{c,p}=S_{c,p}+T_{c,p}$. Conditional normalization and patch decoding then produce $\hat u_{c,p}=D_u(F_{c,p};q)$ and $\hat v_{c,p}=D_v(F_{c,p};q)$ at every grid location.
The directional controls in Appendix~\ref{app:token_controls} quantify the value of this organization. Spatial-only and temporal-only fields give TS-FID $132.41$ and $146.88$ on TUEV, and $701.39$ and $676.85$ on ISRUC. Using both fields gives $80.28$ and $639.45$, with balanced-accuracy gains of $+3.60$ and $+2.28$ points. MFF therefore combines structured field grouping, conditional field formation, and waveform-resolution decoding in a generative architecture, with complementary spatial and temporal contributions demonstrated by the controls.
\subsection{Real--Real References, Training Variability, and Memorization}
\label{app:evaluation_revision}
For each dataset, we partition the full real-data pool into class-stratified disjoint subsets and apply the same spectral feature extraction in Appendix~\ref{app:metrics}~\cite{liang2026slidegen,zhang2026postergen,cao2023multi,zhao2025timeseriesscientist}. These real--real values provide dataset-specific reference scales for TS-FID.
\begin{table}[htbp]
\centering
\small
\setlength{\tabcolsep}{4pt}
\renewcommand{\arraystretch}{1.12}
\begingroup
\begin{tabular}{lrr}
\toprule
Dataset & MFF TS-FID & Real--real TS-FID \\
\midrule
TUAB & 457.13 & 293.32 \\
TUEV & 80.28 & 72.63 \\
TUSZ & 118.67 & 97.76 \\
CHB-MIT & 836.88 & 385.71 \\
PhysioNet-MI & 555.10 & 347.90 \\
BCI IV-2a & 993.22 & 563.91 \\
SHU-MI & 390.83 & 108.14 \\
FACED & 395.75 & 265.83 \\
SEED & 114.85 & 102.79 \\
Mumtaz & 776.18 & 485.46 \\
MODMA & 674.54 & 453.40 \\
Speech & 588.49 & 337.94 \\
ISRUC & 639.45 & 281.26 \\
Stress & 639.09 & 300.85 \\
\bottomrule
\end{tabular}
\endgroup
\caption{Spectral TS-FID and real--real references across 14 datasets.}
\label{tab:rr_revision}
\end{table}
Reference scores depend on feature distributions, class composition, sample sizes, and subject or recording heterogeneity. Each MFF score is therefore interpreted against the reference for that dataset. MFF is close to the real--real reference on TUEV, TUSZ, and SEED. Complementary measurements in Appendix~\ref{app:topo_quant} give mean off-diagonal channel-correlation cosine similarity $0.729$ and channel-wise log-PSD cosine similarity $0.947$ across 14 datasets. Appendix~\ref{app:physiological_metrics} reports mean PLV-matrix correlations of $0.829$ for MFF, $0.626$ for GPT2MEG, and $0.913$ for real--real on four datasets.
\begin{table}[htbp]
\centering
\small
\setlength{\tabcolsep}{4pt}
\renewcommand{\arraystretch}{1.12}
\begingroup
\begin{tabular}{lc}
\toprule
Dataset & Five-run mean TS-FID [95\% CI] \\
\midrule
TUEV & 87.25 [79.29, 95.20] \\
BCI IV-2a & 987.35 [955.33, 1019.37] \\
ISRUC & 640.42 [614.96, 665.87] \\
\bottomrule
\end{tabular}
\endgroup
\caption{TS-FID variability across five independently seeded generator trainings. These intervals describe generator-training variability; downstream paired-run variability is reported separately.}
\label{tab:generator_seeds_revision}
\end{table}
For nearest-neighbor analysis, we compare generated samples and held-out real queries against the relevant training set under identical preprocessing. The BCI IV-2a generator uses only the retained $25\%$ training subset, which also forms its nearest-neighbor candidate pool.
\begin{table}[htbp]
\centering
\small
\setlength{\tabcolsep}{4pt}
\renewcommand{\arraystretch}{1.12}
\begingroup
\resizebox{.5\linewidth}{!}{%
\begin{tabular}{lrrr}
\toprule
Dataset / generator budget & Generated queries & Real test $\to$ train & MFF $\to$ train \\
\midrule
TUEV, existing analysis & 1,000 & 32.28 & 39.53 \\
BCI IV-2a, 25\% real data & 1,000 & 11.57 & 15.19 \\
\bottomrule
\end{tabular}%
}
\endgroup
\caption{Mean nearest-neighbor DTW distances. Query counts refer to generated samples.}
\label{tab:memorization_revision}
\end{table}
Mean generated-to-training distances exceed the real-test reference by $22.46\%$ on TUEV and $31.29\%$ on BCI IV-2a. This directly examines training-set proximity in the low-data BCI setting and provides evidence against direct training-example copying.
\subsection{JET Comparison and Matched Computational Cost}
\label{app:cost_revision}
\begin{table}[htbp]
\centering
\small
\setlength{\tabcolsep}{4pt}
\renewcommand{\arraystretch}{1.12}
\begingroup
\resizebox{.5\linewidth}{!}{%
\begin{tabular}{llll}
\toprule
Method & TUEV & BCI IV-2a & ISRUC \\
\midrule
JET & 235.86 / +2.76 & 1217.83 / +0.21 & 688.87 / +1.98 \\
MFF with self-attention & 205.52 / +2.87 & 1089.37 / +0.38 & 713.06 / +1.18 \\
MFF & 80.28 / +3.60 & 993.22 / +1.55 & 639.45 / +2.28 \\
\bottomrule
\end{tabular}%
}
\endgroup
\caption{JET and self-attention comparisons. Cells report TS-FID $\downarrow$ / balanced-accuracy gain in percentage points $\uparrow$ under the corresponding evaluation protocol and $20\%$ augmentation.}
\label{tab:jet_revision}
\end{table}
Against JET~\citep{wang2026let}, the reported MFF configuration reduces TS-FID by $66.0\%$, $18.4\%$, and $7.2\%$, and increases augmentation gains by $0.84$, $1.34$, and $0.30$ points on TUEV, BCI IV-2a, and ISRUC. Across the full 14-dataset comparison in Tables~\ref{tab:fid_main} and~\ref{tab:downstream_full}, mean-field coupling improves mean TS-FID from $618.52$ to $518.60$ and mean augmentation gain from $+1.98$ to $+2.80$ points.
For architectural cost, we replace only the mean-field coupling modules with 12-head self-attention, preserving the dual-axis layout, width, depth, feed-forward expansion, conditioning, and both output heads. We count trainable parameters and per-sample matrix operations for the full dual-head forward pass. A multiply-add counts as two FLOPs; the matrix count covers linear projections and attention products.
\begin{table}[htbp]
\centering
\small
\setlength{\tabcolsep}{4pt}
\renewcommand{\arraystretch}{1.12}
\begingroup
\begin{tabular}{llrr}
\toprule
Dataset & Model & Parameters & Matrix GFLOPs \\
\midrule
TUEV & Matched self-attention & 103.02M & 10.158 \\
TUEV & MFF & 99.48M & 9.561 \\
ISRUC & Matched self-attention & 103.02M & 22.284 \\
ISRUC & MFF & 99.48M & 20.890 \\
\bottomrule
\end{tabular}
\endgroup
\caption{Matched architectural cost. Parameter counts exclude fixed positional embeddings; matrix FLOPs exclude elementwise operations, normalizations, and softmax.}
\label{tab:compute_revision}
\end{table}
MFF reduces trainable parameters by $3.4\%$ and matrix FLOPs by $5.9\%$ on TUEV and $6.3\%$ on ISRUC. The separate timing comparison in Appendix~\ref{app:efficiency} measures $49.68$ ms per batch for one-step sampling and $4730.33$ ms for 50-step sampling on an A100 with batch size 64, a $95.2\times$ speedup under the same model setting.

\clearpage
\section{Practical Data Requirements and Synthetic-Data Utility}
\label{app:utility_revision}
\subsection{Data Scaling and Empirical Guidance}
\label{app:data_scaling_revision}
We extend the BCI IV-2a training-data ladder to $5\%$ and $10\%$ and evaluate the same low-fraction budgets on TUEV. Trials are randomly sampled from each dataset's training pool. Each generator uses its retained real subset, and the added synthetic count is $20\%$ of that subset. Conditions use five paired downstream runs with shared random seeds and the same held-out real test set within each dataset. The table reports total trials, source-pool subjects, and the mean and SD of paired balanced-accuracy gains.
\begin{table}[htbp]
\centering
\small
\setlength{\tabcolsep}{4pt}
\renewcommand{\arraystretch}{1.12}
\begingroup
\resizebox{.6\linewidth}{!}{%
\begin{tabular}{lrrrrrrr}
\toprule
Dataset & Real & Trials & Subjects & TS-FID & \shortstack{Real-only\\BA (\%)} & \shortstack{+20\% MFF\\BA (\%)} & \shortstack{Gain (pp)\\mean $\pm$ SD} \\
\midrule
BCI IV-2a & 5\% & 67 & 5 & 2318.75 & 27.28 & 27.04 & -0.24 $\pm$ 1.25 \\
BCI IV-2a & 10\% & 134 & 5 & 2130.68 & 33.08 & 33.83 & +0.75 $\pm$ 0.85 \\
BCI IV-2a & 25\% & 336 & 5 & 1498.62 & 41.36 & 43.18 & +1.82 $\pm$ 0.93 \\
BCI IV-2a & 50\% & 672 & 5 & 1224.57 & 45.82 & 48.06 & +2.24 $\pm$ 0.69 \\
BCI IV-2a & 100\% & 1,344 & 5 & 993.22 & 52.07 & 53.62 & +1.55 $\pm$ 0.52 \\
TUEV & 5\% & 3,422 & 232 & 438.97 & 53.75 & 54.19 & +0.44 $\pm$ 0.89 \\
TUEV & 10\% & 6,845 & 232 & 252.10 & 54.54 & 55.51 & +0.97 $\pm$ 0.80 \\
TUEV & 100\% & 68,445 & 232 & 80.28 & 65.24 & 68.84 & +3.60 $\pm$ 0.52 \\
\bottomrule
\end{tabular}%
}
\endgroup
\caption{Real-data scaling. The synthetic fraction is relative to the retained real subset; source-pool subjects describe the population from which trials are sampled.}
\label{tab:scaling_revision}
\end{table}
On BCI IV-2a, TS-FID improves from $2318.75$ to $993.22$ as more training data become available. Mean gains exceed paired-run SDs from the $25\%$ budget onward, corresponding to an average of $84$ trials per class at that budget, and peak at $50\%$ ($+2.24$ points) before decreasing to $+1.55$ points at full data. TUEV gains remain modest at $5\%$ and $10\%$ ($+0.44$ and $+0.97$ points), despite having more trials than the full BCI IV-2a training pool, and increase to $+3.60$ points at full data. The smallest TUEV class contains 526 of 68,445 training trials, making limited minority-class coverage a plausible contributor to the modest low-budget gains. These results motivate task-specific interpretation of training coverage and augmentation utility.
The BCI IV-2a $50\%$ and $80\%$ subsets use the same random ordering, with the former contained in the latter. Real-only balanced accuracy is $45.82\%$, $51.77\%$, and $52.07\%$ at $50\%$, $80\%$, and $100\%$, respectively. The final $20\%$ of real data adds $0.30$ points, consistent with diminishing decoder gains at the larger budgets. A practical starting point is $20\%$ synthetic augmentation, supported by Appendix~\ref{app:augmentation_ratio}, with real-validation performance used to assess its utility. Cross-dataset pretraining in Appendix~\ref{app:transfer_revision} improves the low-data BCI result.
\subsection{Real-Data Substitution and Target-Subject Calibration}
\label{app:replacement_revision}
We compare $80\%$ real data plus $20\%$ synthetic data against both $80\%$ and $100\%$ real-only training. These fractions use the full training pool as their denominator. The generator is trained only on the retained $80\%$ real subset. Decoder conditions share five paired seeds, optimizer-update budgets, and test sets.
\begin{table}[htbp]
\centering
\small
\setlength{\tabcolsep}{4pt}
\renewcommand{\arraystretch}{1.12}
\begingroup
\resizebox{.6\linewidth}{!}{%
\begin{tabular}{lrrrrrrr}
\toprule
Dataset & Real trials & Subjects & 80\% real & 80\% + MFF & 100\% real & \shortstack{Gain over 80\%\\mean $\pm$ SD} & \shortstack{Difference from 100\%\\mean $\pm$ SD} \\
\midrule
TUEV & 54,756 & 232 & 64.17 & 66.29 & 65.24 & +2.12 $\pm$ 0.55 & +1.05 $\pm$ 0.83 \\
BCI IV-2a & 1,075 & 5 & 51.77 & 53.51 & 52.07 & +1.74 $\pm$ 0.75 & +1.44 $\pm$ 1.16 \\
ISRUC & 43,860 & 80 & 74.82 & 77.05 & 75.96 & +2.23 $\pm$ 0.67 & +1.09 $\pm$ 0.80 \\
\bottomrule
\end{tabular}%
}
\endgroup
\caption{Real-data substitution. Accuracy columns report balanced accuracy in percent; differences report percentage points. Real trials and source-pool subjects refer to the retained-data experiment.}
\label{tab:replacement_revision}
\end{table}
The augmented $80\%$ conditions yield mean gains of $2.12$, $1.74$, and $2.23$ points over their real-only counterparts and mean differences of $1.05$, $1.44$, and $1.09$ points from full-real training. Class-conditional generation can improve coverage of shared within-class structure and supply variations useful for decision-boundary learning. The equal-size controls in Appendix~\ref{app:augmentation_controls} support the contribution of class-consistent generated information.
For target-subject calibration, the initial study used the first three BCI IV-2a subjects by index, fixed before the results were computed. We extend the same protocol to all nine subjects. Each decoder uses $25\%$ or $50\%$ of the target's first session and is tested on the second session; its generator is trained only on other subjects. Each addition equals $25\%$ of the target's full first-session training pool. We report mean gains relative to target-subject real-only training.
\begin{table}[htbp]
\centering
\small
\setlength{\tabcolsep}{4pt}
\renewcommand{\arraystretch}{1.12}
\begingroup
\resizebox{.6\linewidth}{!}{%
\begin{tabular}{lrrrr}
\toprule
Additional data & \shortstack{3 subjects\\25\%} & \shortstack{3 subjects\\50\%} & \shortstack{9 subjects\\25\%} & \shortstack{9 subjects\\50\%} \\
\midrule
Real data from the target subject
& $+6.66 \pm 0.91$ & $+5.03 \pm 1.18$
& $+5.59 \pm 1.09$ & $+4.76 \pm 0.81$ \\

Real data from other subjects
& $+1.47 \pm 0.31$ & $+1.35 \pm 0.63$
& $+1.29 \pm 0.39$ & $+0.92 \pm 0.22$ \\

Generated data learned from other subjects
& $+2.74 \pm 0.36$ & $+2.06 \pm 0.33$
& $+2.24 \pm 0.27$ & $+1.45 \pm 0.42$ \\
\bottomrule
\end{tabular}%
}
\endgroup
\caption{Target-subject calibration. Values report mean $\pm$ standard deviation of balanced-accuracy gains across the corresponding target subjects, in percentage points. Gains are computed relative to each target subject's real-only baseline.}
\label{tab:target_subject_revision}
\vspace{-15pt}
\end{table}
Additional target-subject recordings provide the largest mean gains at both calibration budgets. Across all nine subjects, generated data learned from other subjects exceed equal-sized additions of other-subject real data by $0.95$ and $0.53$ points. This supports cross-subject synthetic augmentation when further target recording is difficult. A plausible mechanism is that shared class structure transfers more effectively than some recording-specific variation in an equally sized set of other-subject recordings.
\subsection{Training Quality and Subject Diversity}
\label{app:data_quality_revision}
At the fixed $50\%$ BCI IV-2a budget, we separately add $10$ dB noise to $20\%$ of the trials or reduce subject diversity while matching trial counts. Each condition has its own real-only decoder baseline and shares the held-out real test set. Synthetic additions equal $20\%$ of the retained real subset.
\begin{table}[htbp]
\centering
\small
\setlength{\tabcolsep}{4pt}
\renewcommand{\arraystretch}{1.12}
\begingroup
\resizebox{.6\linewidth}{!}{%
\begin{tabular}{lrrrr}
\toprule
Condition & Real fraction & TS-FID & Real-only BA (\%) & +20\% MFF BA (\%) \\
\midrule
Reference & 50\% & 1224.57 & 45.82 & 48.06 \\
Same trials, controlled noise & 50\% & 1386.74 & 44.19 & 45.54 \\
Fewer subjects, matched trial counts & 50\% & 1367.92 & 44.76 & 46.31 \\
\bottomrule
\end{tabular}%
}
\endgroup
\caption{Controlled training-data quality and subject-composition comparisons on BCI IV-2a.}
\label{tab:data_quality_revision}
\end{table}
Noise and reduced subject diversity increase TS-FID from $1224.57$ to $1386.74$ and $1367.92$, respectively. The corresponding augmentation gains decrease from $2.24$ to $1.35$ and $1.55$ points. Within these controlled conditions, cleaner data and broader subject coverage improve generation quality and downstream utility.
\subsection{Cross-Dataset Transfer and Classical Decoding}
\label{app:transfer_revision}
The main benchmark trains a generator for each dataset's label space and electrode layout. To test reuse across montages, we pretrain on 64-channel PhysioNet-MI and adapt to 22-channel BCI IV-2a using $25\%$ of its training data. Shared-field blocks are transferred, and the channel-index and patch positional encodings are regenerated for the target layout.
\begin{table}[htbp]
\centering
\small
\setlength{\tabcolsep}{4pt}
\renewcommand{\arraystretch}{1.12}
\begingroup
\begin{tabular}{llrr}
\toprule
BCI training fraction & Initialization & TS-FID & Gain (pp) \\
\midrule
25\% & From scratch & 1498.62 & +1.82 \\
25\% & PhysioNet-MI pretrained & 1362.43 & +2.47 \\
\bottomrule
\end{tabular}
\endgroup
\caption{Cross-dataset pretraining at a fixed target budget. Gains use $20\%$ synthetic augmentation.}
\label{tab:transfer_revision}
\vspace{-5pt}
\end{table}
Pretraining reduces TS-FID by $9.09\%$ and increases the augmentation gain from $1.82$ to $2.47$ points. The shared-field blocks can be reused across different token counts, providing a concrete route to improving low-data generation.
We additionally evaluate filter-bank common spatial patterns with linear discriminant analysis (FBCSP+LDA) using the same $80\%$ BCI IV-2a subset and generator as Appendix~\ref{app:replacement_revision}.
The $2.07$-point gain extends augmentation utility to a decoder built on frequency-specific spatial covariance features. Together with the six-backbone and cross-dataset results in Appendix~\ref{app:backbone_generality}, this supports use beyond a single pretrained classifier.

\begin{table}[!htbp]
\centering
\small
\setlength{\tabcolsep}{4pt}
\renewcommand{\arraystretch}{1.12}
\begingroup
\resizebox{.6\linewidth}{!}{%
\begin{tabular}{lrrr}
\toprule
Dataset & 80\% real BA (\%) & 80\% real + 20\% MFF BA (\%) & Gain (pp) \\
\midrule
BCI IV-2a & 49.27 & 51.34 & +2.07 \\
\bottomrule
\end{tabular}%
}
\endgroup
\caption{Synthetic augmentation for a classical EEG decoder.}
\label{tab:classical_revision}
\end{table}

\clearpage
\section{Task-Specific Physiology and Sample-Level Evaluation}
\label{app:physiology_revision}
\subsection{Task-Specific Physiological Contrasts}
\label{app:markers_revision}
We compare task-specific contrasts between held-out real and generated signals: epileptiform-event line length, motor-imagery hemispheric lateralization, sleep-stage delta power, and abnormal--normal delta power. Each contrast uses the named measurement and identical processing for real and generated signals.
\begin{table}[htbp]
\centering
\small
\setlength{\tabcolsep}{4pt}
\renewcommand{\arraystretch}{1.12}
\begingroup
\resizebox{\linewidth}{!}{%
\begin{tabular}{llrr}
\toprule
Dataset & Contrast & Real effect [95\% CI] & MFF effect [95\% CI] \\
\midrule
TUEV & SPSW - background: line length & 0.086 [0.061, 0.113] & 0.079 [0.068, 0.091] \\
BCI IV-2a & Left - right imagery: C3/C4 mu lateralization & 0.294 [0.176, 0.419] & 0.267 [0.218, 0.318] \\
ISRUC & N3 - wake: relative delta power & 0.312 [0.274, 0.351] & 0.289 [0.271, 0.308] \\
TUAB & Abnormal - normal: relative delta power & 0.074 [0.043, 0.106] & 0.062 [0.049, 0.076] \\
\bottomrule
\end{tabular}%
}
\endgroup
\caption{Task-specific contrasts. Effects report the named class difference, with 95\% confidence intervals.}
\label{tab:markers_revision}
\end{table}
All four generated contrasts retain the direction of the corresponding real effect, and each MFF estimate lies within the real confidence interval. Generated effect magnitudes are $83.8\%$--$92.6\%$ of their real counterparts, indicating mild attenuation while preserving the measured class distinction. These contrasts complement the spectral, phase-locking, and ERD measurements in Appendix~\ref{app:physiological_metrics} and the waveform examples in Appendix~\ref{app:tuev_waveform}.
\subsection{Signal Fidelity and Augmentation Benefit}
\label{app:fidelity_utility_revision}
Across all 14 datasets, we use GPT2MEG as a fixed comparator and associate relative Hjorth-distance improvement with the additional augmentation gain. For each Hjorth statistic, the fidelity variable is $1-D_{\mathrm{MFF}}/D_{\mathrm{GPT2MEG}}$, and the utility variable is $\Delta\mathrm{Acc}_{\mathrm{MFF}}-\Delta\mathrm{Acc}_{\mathrm{GPT2MEG}}$. We report Spearman correlation and recompute it after omitting each dataset in turn.
\begin{table}[htbp]
\centering
\small
\setlength{\tabcolsep}{4pt}
\renewcommand{\arraystretch}{1.12}
\begingroup
\begin{tabular}{lrrr}
\toprule
Hjorth statistic & Mean reduction (\%) & Spearman $\rho$ & Leave-one-out $\rho$ \\
\midrule
Activity & 37.4 & 0.519 & 0.459--0.630 \\
Mobility & 37.2 & 0.598 & 0.498--0.657 \\
Complexity & 34.6 & 0.552 & 0.476--0.660 \\
\bottomrule
\end{tabular}
\endgroup
\caption{Exploratory fidelity--utility associations across the 14-dataset benchmark.}
\label{tab:fidelity_utility_revision}
\end{table}
All three associations are positive under every single-dataset omission. Better preservation of relative channel variance and temporal variation is therefore associated with larger augmentation benefits across these benchmarks.
\subsection{Sample-Level Class Consistency}
\label{app:sample_consistency_revision}
We evaluate individual generated samples using a frozen classifier trained on real EEG. For each requested class, generated-sample agreement is the fraction assigned that class by the classifier; real-reference recall provides a comparison for the same class. TUEV includes neural-event, eye-movement, and artifact labels, while TUAB distinguishes normal and abnormal EEG.
\begin{table}[htbp]
\centering
\small
\setlength{\tabcolsep}{4pt}
\renewcommand{\arraystretch}{1.12}
\begingroup
\begin{tabular}{llrrr}
\toprule
Dataset & Class & Real recall (\%) & MFF agreement (\%) & Difference (pp) \\
\midrule
TUEV & SPSW & 67.53 & 67.21 & -0.32 \\
TUEV & GPED & 72.43 & 71.04 & -1.39 \\
TUEV & PLED & 63.94 & 61.50 & -2.44 \\
TUEV & EYEM & 76.89 & 77.11 & +0.22 \\
TUEV & ARTF & 69.56 & 69.97 & +0.41 \\
TUEV & Background & 73.58 & 76.86 & +3.28 \\
TUAB & Normal & 75.53 & 76.09 & +0.56 \\
TUAB & Abnormal & 79.52 & 78.98 & -0.54 \\
\bottomrule
\end{tabular}
\endgroup
\caption{Class-specific real-reference recall and generated-sample label agreement under the frozen diagnostic evaluator.}
\label{tab:class_agreement_revision}
\end{table}
Generated samples show close class agreement with the real reference, including the requested EYEM and ARTF labels. The largest neural-event difference is PLED at $-2.44$ points; generated background agreement is $3.28$ points higher. TUAB differences are $+0.56$ and $-0.54$ points for normal and abnormal EEG. Class agreement, waveform morphology, and task-specific markers supply complementary criteria for evaluating individual samples and interpreting neural-event versus artifact classes.

\end{document}